\documentclass[10pt,journal,compsoc]{IEEEtran}

\ifCLASSOPTIONcompsoc
  \usepackage[nocompress]{cite}
\else
  \usepackage{cite}
\fi

\ifCLASSINFOpdf
\else
\fi
\usepackage{graphicx}
\usepackage{booktabs}  
\usepackage{amsmath}
\usepackage{multirow}
\usepackage{amssymb}
\usepackage{amsfonts} 
\usepackage{xcolor}
\usepackage{comment}
\usepackage{enumitem}

\usepackage{ulem}
\usepackage{bm}

\usepackage[ruled]{algorithm2e}

\newcommand\ourmodel{2D-LInFBP}

\begin{document}

\title{Unified Continuous Filtered Backprojection by 2D Learnable Interpolation Network}

\author{Hui Lin,
        Dong Zeng,
        Qi Xie$^\dagger$,
        Zerui Mao, 
        Jianhua Ma,
        Deyu Meng
\IEEEcompsocitemizethanks{\IEEEcompsocthanksitem Hui Lin, Qi Xie and Deyu Meng are with the School of Mathematics and Statistics at Xi'an Jiaotong University. E-mail: \{linhuixjtu@gmail.com / xie.qi, dymeng@mail.xjtu.edu.cn\}. %
\IEEEcompsocthanksitem {$^\dagger$Corresponding author: Qi Xie.}
}}

\markboth{}{}

\IEEEtitleabstractindextext{%
\begin{abstract}
Filtered Backprojection (FBP) remains the most widely used analytic reconstruction method in computed tomography (CT) due to its computational efficiency and interpretability. However, its discrete implementation inevitably introduces reconstruction errors arising from detector sampling and discrete angular summation, which become particularly severe in sparse-view scenarios. While our previous work, LInFBP, mitigates backprojection interpolation errors through learnable continuous modeling, it still fails to address the angular summation discrepancy that mainly deteriorates the performance of sparse-view reconstructions. In this paper, we propose a unified continuous representation framework for CT reconstruction that systematically addresses both backprojection- and summation-induced discretization errors. First, we theoretically analyze the reconstruction error in traditional FBP due to the discretization. Second, we extend the learnable interpolation of LInFBP from the one-dimensional detector domain to a two-dimensional detector and projection-distance space, enabling a two-dimensional continuous representation that improves interpolation accuracy. Third, we introduce a rotation-consistent convolutional module that refines VVBP tensors with geometric consistency across projection angles. Integrating these components, we develop \ourmodel{}, a unified and interpretable learnable FBP framework that bridges the gap between discrete approximation and continuous Radon inversion. We also give a theoretical analysis of reconstruction error bounds for both the traditional FBP and the new learnable methods. Extensive experiments on sparse-view CT datasets demonstrate that 2D-LInFBP achieves superior reconstruction quality over traditional FBP and existing learnable FBP methods, while maintaining strong theoretical grounding and generalization capability.
\end{abstract}

}

\maketitle

\IEEEdisplaynontitleabstractindextext
\IEEEpeerreviewmaketitle

\section{Introduction}
\label{sec:introduction}

X-ray computed tomography (CT)~\cite{cormack1963representation, hsieh2003computed} has become a crucial imaging method in modern hospitals and clinics as it allows for non-invasive examination of internal structures within objects and patients. However, the heavy reliance on ionizing radiation restricts its widespread application. To mitigate the risks associated with radiation exposure and scanning time, sparse-view CT techniques have gained increasing attention. Yet, reconstructing high-quality images from sparse sinograms remains challenging, as the missing angular information leads to severe artifacts and structural distortions.

The Filtered Backprojection (FBP) algorithm~\cite{shepp1974fourier}, which establishes a direct analytical mapping between the discrete sinogram and the image domain, remains the most widely adopted reconstruction method in clinical practice owing to its computational efficiency and numerical stability. Nevertheless, the performance of the FBP algorithm exhibits a notable deterioration when confronted with inadequate or degraded sinogram data, often resulting in the emergence of undesirable noise and artifacts~\cite{liu2014low,niu2014sparse,zeng2015simple}. This degradation primarily stems from the discretized nature of FBP as an approximation to the continuous Radon inversion, where both detector sampling and angular integration are replaced by discrete operations, inevitably introducing numerical errors that accumulate during reconstruction.

\begin{figure}[t]
  \begin{center}
  \includegraphics[width = 0.95\linewidth]{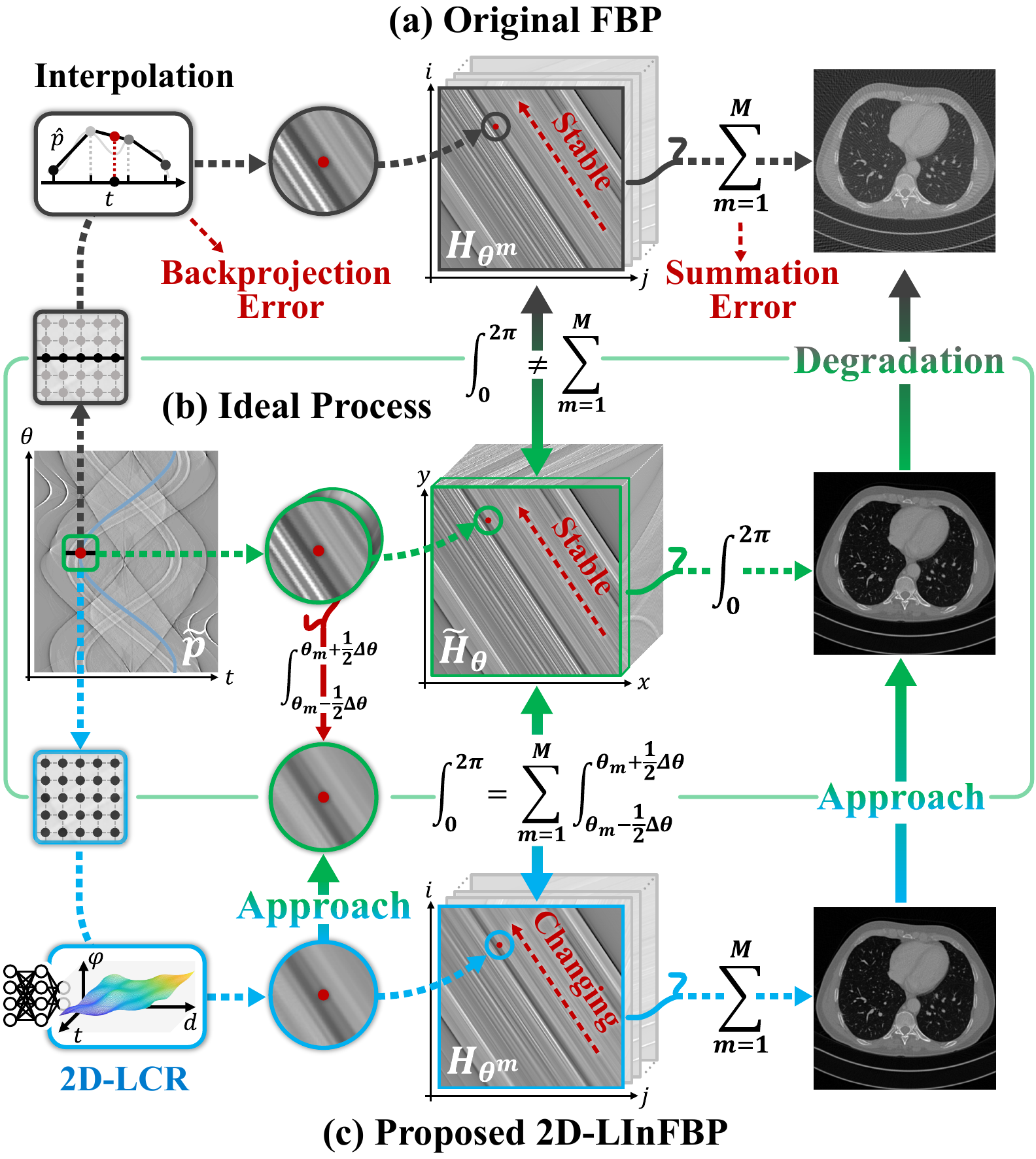}
   \caption{Discretization errors in conventional filtered backprojection (FBP) and the motivation for the proposed 2D-LInFBP. (a) Conventional FBP interpolates discrete detector samples to construct view-by-view backprojection (VVBP) tensors and sums them over sampled projection angles, introducing backprojection and summation errors, respectively. (b) The ideal continuous process reconstructs the image through continuous backprojection and angular integration. (c) The proposed 2D-LInFBP learns a continuous backprojection representation jointly over the detector coordinate $t$ and projection-distance coordinate $d$ to better approximate the contributions integrated over each angular interval. Summing the resulting VVBP tensors mitigates discretization errors and improves reconstruction quality.}
   \label{fig:overview}
   \end{center}
\end{figure}

In recent years, researchers have continuously improved the FBP algorithm, aiming to enhance its reconstruction performance and robustness in the face of such scenarios. Many previous studies have incorporated prior structural knowledge into the FBP process. Theses priors consist of specific assumptions made in the image or projection domain, such as TV prior~\cite{rose2015tv,kudo2016very}, nonlocal self-similarity~\cite{zhang2014statistical}, data sparsity~\cite{liu2016new} and statistical properties of intrinsic noises~\cite{zhu2007practical}. They often take the form of regularization terms and are applied iteratively after the FBP reconstruction, resulting in superior suppression of noise-induced artifacts. 
As deep learning has demonstrated remarkable success in various computer vision tasks ~\cite{liang2015stacked, zhang2017beyond,dong2014learning, ledig2017photo}, recent research has begun leveraging deep neural networks (DNNs) to tackle CT reconstruction problems. Generally, FBP based deep learning methods mainly consist of three categories: projection pre-processing~\cite{lee2017view, lee2018deep, li2019promising, dong2019sinogram, tan2019sharpness}, which aims to restore missing details in the projection domain before reconstruction; image post-processing~\cite{chen2017low, li2020sacnn, han2022dual}, where deep neural networks are developed to improve image quality; and projection-to-image approaches~\cite{shen2019patient, zhang2021clear, he2020radon, ding2021learnable}, which integrate sinogram improvement, reconstruction knowledge, and image restoration into one deep learning framework to enhance reconstruction performance. In recent years, studies have also utilized deep learning to tackle the challenges of FBP under sparse-view conditions~\cite{han2018framing,lee2020sparse,xie2018artifact,zhao2018sparse}. Some of these approaches involve employing DNNs for post-processing FBP-reconstructed images, aiming to preserve fine structures and remove streaking artifacts~\cite{ye2018deep,zhang2018sparse,shi2022dual}. Another set of methods utilizes deep learning-based interpolation to simulate sparse-view sinograms as full-view data before FBP reconstruction~\cite{ding2021learnable,dong2019sinogram,guo2023efficient}. While these methods have improved reconstruction performance, they generally operate as black-box approximations to improve FBP process, neglecting its analytical formulation and thus retaining the inherent discretization errors. As a result, these approaches tend to involve redundant parameters, require large amounts of training data, and exhibit limited generalization capability.

Recently, researchers have sought to integrate deep learning into the analytic FBP pipeline while preserving its theoretical interpretability. For instance, He et al.~\cite{he2020radon} introduced an inverse Radon transform approximation (iRadonMAP) network, utilizing a learned sinusoidal backprojection operation for CT image reconstruction, aimed at enhancing the accuracy of the backprojection component in FBP. Similarly, Tao et al.~\cite{tao2021learning} explored the utilization of critical intermediate components in the FBP implementation, \textit{i.e.,} the view-by-view backprojection (VVBP)-tensor, to reconstruct high-quality CT images across various dose levels. However, these approaches still suffer from substantial parameters and computational burden, and more importantly, they do not fundamentally resolve the inherent discretization errors within the FBP formulation. 

In fact, the key to integrating deep learning with FBP lies in addressing the intrinsic limitations of traditional CT reconstruction while preserving its analytical foundation. Such integration allows deep learning models to complement FBP, combining interpretability and efficiency with data-driven flexibility. Recently, Our work~\cite{lin2025continuous} analyzed the interpolation errors in the view-by-view backprojection process of FBP, and proposed a continuous representation network LInFBP to achieve accurate interpolation of detector bins. 

In this paper, building upon the foundation of LInFBP~\cite{lin2025continuous}, we propose a unified continuous representation framework to further address the summation errors that LInFBP leaves unresolved, particularly under sparse-view conditions. To systematically tackle these challenges, we revisit the FBP algorithm from a theoretical perspective and identify two principal sources of discretization errors:
\begin{enumerate}
\item \textbf{Backprojection error}, which arises from the discrete interpolation of detector sampling during the mapping of sinogram values to the image domain.

\item \textbf{Summation error}, which is caused by approximating the continuous angular integral with limited discrete views.
\end{enumerate}
Figure~\ref{fig:overview}(a) illustrates these two sources of discretization error, while Fig.~\ref{fig:overview}(b) presents the corresponding ideal continuous reconstruction process.

We derive analytical bounds for both error sources, showing that the reconstruction error scales with the detector interval and angular interval, respectively. Building upon this analysis, we propose a unified continuous representation framework that achieves learnable modeling in both areas. Specifically, this paper presents \ourmodel{}, a unified learnable continuous FBP framework that models both detector and projection-distance dimensions in a rotation-consistent manner. The proposed approach is illustrated in Fig.~\ref{fig:overview}(c). Overall, we make the following four contributions:

\begin{enumerate}

\item \textbf{Unified Theoretical Framework}: We establish a unified theoretical formulation of FBP reconstruction errors, decomposing them into \textit{backprojection-induced} and \textit{summation-induced} components, and provide corresponding upper bounds for both conventional and learnable formulations.

\item \textbf{2D Learnable Continuous Interpolation}: We extend the learnable representation in LInFBP from the one-dimensional detector domain to a joint detector and projection-distance domain, forming a two-dimensional continuous representation that improves interpolation accuracy under both normal and sparse-view settings.

\item \textbf{Rotation-Consistent VVBP Refinement}: Based on theoretical analysis and empirical observation, We design a rotation-consistent convolutional module that refines VVBP tensors to maintain geometric consistency across projection angles and mitigate summation-induced discrepancies.

\item \textbf{Unified Learnable FBP Reconstruction}: Combining the above components, we formulate \ourmodel{}, a plug-and-play continuous FBP network that preserves analytic interpretability while significantly enhancing analytical reconstruction quality.
\end{enumerate}

The rest of this paper is organized as follows. Section~\ref{sec:methodology} elaborates the proposed methods. Section~\ref{sec:results} presents the experimental details and the results. And Section~\ref{sec:conclusion} draws the conclusions.

\begin{figure*}[t]
  \begin{center}
  \includegraphics[width = 0.95\textwidth]{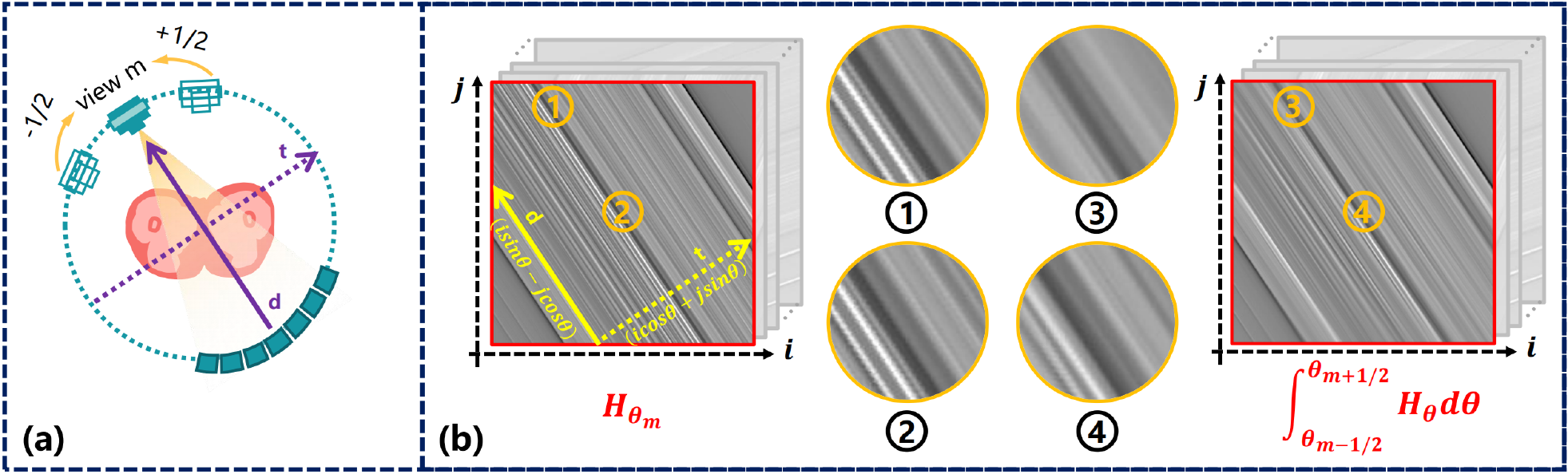}
   \caption{(a) Illustration of two dimensions under CT imaging geometry: the solid line represents the distance dimension to the virtual detectors, while the dashed line indicates the detector dimension which traditional view-by-view backprojection performs interpolation. (b) The differences in reconstructed VVBP tensors between the sparse-view scenario (72 views) and the ground truth scenario (1152 views) demonstrate a noticeable pattern along the the distance from the virtual detectors (indicated by the purple solid line on the left). For positions farther from the virtual detectors ((1) and, (3)), the differences are significant, whereas for positions closer to the virtual detectors ((2) and, (4)), the differences are minimal.}
   \label{fig:motivation}
   \end{center}
\end{figure*}

\section{Related Works}

Many previous studies have incorporated prior structural knowledge into the CT reconstruction models. Theses priors are specific assumptions made in the image or projection domain, such as piece-wise constancy~\cite{sidky2008image}, nonlocal self-similarity~\cite{bao2019convolutional}, data sparsity~\cite{kim2017low} and statistical properties of intrinsic noises~\cite{xie2017robust}. They are often in the form of regularization terms within the objective function, which result in superior noise-induced artifact suppression and have been verified to be useful to reconstruct high-quality CT images. One of the most commonly used regularizations is the Total Variation (TV) prior~\cite{ritschl2011improved, sidky2008image, tian2011low}, which assumes that the images tend to exhibit smoothness and possess lower total gradient values. However, it's worth noting that the performance of these handcrafted priors may be limited in complex clinical situations where the underlying assumptions cannot be met~\cite{tao2021learning}.

Recently, deep learning has demonstrated remarkable success in tasks such as image denoising~\cite{liang2015stacked, zhang2017beyond}, super-resolution~\cite{dong2014learning, ledig2017photo}, recognition~\cite{he2016deep, chen2020simple}, and detection~\cite{ren2015faster, girshick2015fast}. It has also been used in tackling CT reconstruction problems and has already shown promising results training deep neural networks (DNNs) to learn the CT modelling and prior knowledge. Some methods leverage deep learning networks for iterative reconstruction to simplify the computation, resulting in more efficient reconstruction processes. For instance, the work~\cite{wu2017iterative} proposes an iterative CT reconstruction method based on priors learned by a k-sparse autoencoder. AirNet~\cite{chen2020airnet} integrates the deep neural network into iterative reconstruction framework to further improve the reconstruction quality. LEARN~\cite{chen2018learn} unfolds the iterative reconstruction procedure into a recurrent residual network and learns the regularization terms and balancing parameters to improve the image quality. Additionally, there are approaches that directly adopt an end-to-end approach, utilizing deep networks to map projections directly to images. For example, the work~\cite{kida2018cone} applies a DCNN to learn a direct mapping from a low-dose measurement to the corresponding full-dose tomography image. DUG~\cite{kandarpa2020dug} consists of a double U-Net generator which aims to reduce the number of trainable parameters and performs a direct reconstruction from the sinogram to the image domain. The work~\cite{xie2020deep} propose a Deep Efficient End-to-end Reconstruction (DEER) network for low-dose few-view breast CT image reconstruction from raw measurement data, which performs high dose efficiency, excellent image quality, and low model complexity.

These deep learning techniques can also be combined with the FBP algorithm to take full advantage of their learning abilities. Generally, the DL methods based on the FBP process can be categorized into three types, projection pre-processing~\cite{lee2017view, lee2018deep, li2019promising, dong2019sinogram, tan2019sharpness}, image post-processing~\cite{chen2017low, li2020sacnn, han2022dual} and projection-to-image~\cite{shen2019patient, zhang2021clear, he2020radon, ding2021learnable} approaches. The projection pre-processing approaches restore missing details in the projection domain before reconstruction. For example, deep neural networks can be used to correct residual errors after interpolation of sparse-view sinogram~\cite{lee2017view, lee2018deep, dong2019sinogram}, or combined with zero-order and first-order difference based loss function to preserve sharpness in the processed projections~\cite{tan2019sharpness}. However, improper operations on the projection data can lead to secondary artifacts in the reconstructed images, making this approach not widely studied~\cite{yang2018low, zhang2021clear}. The image post-processing algorithms use various image priors to develop deep neural networks. For example, MAP-NN~\cite{shan2019competitive} and DD-Net~\cite{zhang2018sparse} are composed of a stack of denoising modules to improve the image quality step-by-step. The method~\cite{yang2018low} leverages on the Wasserstein distance and perceptual loss to supervise the distance between denoised prediction and reference image. DeACNN~\cite{huang2021learning} introduces an anatomical prior into image denoising for CT reconstruction. However, these methods may suffer from the blurring effect and loss of image details due to the neglect of projection consistency~\cite{zhang2021clear}. Projection-to-image methods integrate sinogram improvement, reconstruction knowledge, and image restoration into one deep learning framework to enhance the reconstruction performance. Some methods~\cite{shen2019patient, zhang2021clear} employ two cascaded networks to process data in the projection domain and image domain simultaneously. IRadonMap~\cite{he2020radon} constructs a neural network containing three deep learning modules to achieve an interpretable integration of the reconstruction process. DREAM-Net~\cite{zhang2022dream} performs constraints using deep neural networks in the projection domain, residual space, and image domain simultaneously.
DSigNet~\cite{he2021downsampled} introduces a down-sampled imaging geometric modeling through an interpretable neural network. All of these methods rely on the FBP process for CT reconstruction. However, intrinsic errors within the FBP process can impact the neural network's performance and the quality of CT reconstruction. Recently, the work~\cite{lin2025continuous} proposes a continuous representation network LInFBP to address interpolation errors in the view-by-view backprojection process, achieving accurate interpolation of detector bins. Nevertheless, they still overlook errors in the summing part of FBP, which can be particularly severe under sparse-view conditions. In this paper, we utilize a deep learning model to learn a 2D continuous representation of the sinogram, addressing both interpolation errors and summing errors. This approach achieves accurate FBP even under sparse-view conditions, significantly enhancing the overall quality of CT reconstruction.

\section{Methodology}\label{sec:methodology}

This section provides a comprehensive description of the proposed framework, which builds upon the one-dimensional learnable interpolation and extends it to a two-dimensional rotation-consistent continuous representation under a unified analytical foundation. We begin by revisiting the mathematical formulation of the FBP algorithm and analyzing the intrinsic reconstruction errors that arise from the discretization of detectors and projection angles. Subsequently, we revisit our previous work, LInFBP~\cite{lin2025continuous}, which introduces learnable interpolation to reduce the backprojection error. We further analyze the generalization error bound to provide a theoretical foundation. Next, to address the residual summation error, we extend the formulation to a two-dimensional continuous representation, which simultaneously parameterizes the detector and projection-distance dimensions as a 2D continuous tensor field. Finally, we present a detailed analysis on summation error to theoretically quantify how the proposed 2D rotation-consistent continuous representation mitigates the integration discrepancy within the analytical framework. 

\subsection{Understanding Discretization Reconstruction Errors}

Here we take the parallel-beam imaging geometry for example. It is worth noting that the fan-beam and cone-beam imaging cases can be deduced similarly.

\subsubsection{Inverse Radon transform in continuous domain}

The forward projection process of CT imaging involves accumulating the human body's structural image along specific directions to form a 1D slice for various angles. Given $\theta$ as the exposure angle, the Radon transform can be formulated as follows~\cite{tao2021learning}:
\begin{equation}\label{eq:fp}
    p_\theta(t) = \iint_{\mathbb{R}^2}  \mu(x,y)\delta(x \cos \theta + y \sin \theta - t) dxdy,
\end{equation}
where $p_\theta(t)$ denotes the projection sinogram with the detector bin at position $t$. $\mu(x,y)$ denotes the image with 2D coordinate $(x,y)$. The goal for CT image reconstruction is to estimate $\mu$ with observed $p$. By exploiting Fourier slice theorem, the exact solution for the problem can be theoretically deduced in the following inverse Radon transform form~\cite{gengsheng2010medical}:
\begin{equation}\label{eq:bp}
  \left\{ \begin{array}{cll}
            \tilde{p}_\theta(t) &=& \int^\infty_{-\infty} |\omega| P_\theta(\omega) e^{-2\pi i  \omega t} d\omega,  \\
             \tilde{H}_\theta(x,y) &=& \tilde{p}_\theta(x \cos \theta + y \sin \theta),\\
           \mu(x,y) &=& \int^\pi_0 \tilde{H}_\theta(x,y) d\theta.
          \end{array}  \right.
\end{equation}
where $P_\theta(\omega)$ is obtained by applying 1D Fourier transform on $p_\theta(t)$. In general, (\ref{eq:bp}) reconstructs the sinogram to the image domain, where each point in the reconstruction integrates the projection along a specific sinusoidal curve. Overall, the reconstruction process can be summarized in three main steps: filtering, view-by-view backprojection, and summing. Fig.~\ref{fig:overview}(b) illustrates the ideal continuous backprojection and integration process, while Fig.~\ref{fig:overview}(a) shows its conventional discrete approximation.

\subsubsection{Discrete approximation of FBP in practice}

In practice, the limited number of views and detectors necessitates the discrete approximation of (\ref{eq:bp}), known as the FBP algorithm.

In filtering step, the calculation of  $\tilde{p}_\theta(t)$ can be effectively approximated by a filtering operation \cite{wurfl2016deep, syben2017precision}, represented as:
\begin{equation}\label{eq:filter}
    \hat{\bm{p}}_\theta =\bm{q}\otimes \bm{p_\theta},
\end{equation}
where $\otimes$ denotes the convolution operation. Here, $\bm{p}_\theta\in \mathbb{R}^N$ represents the detected sinogram at the $\theta$ exposure angle, $\hat{\bm{p}}_\theta\in \mathbb{R}^N$ denotes the corresponding filtered sinogram, and $\bm{q}$ represents the specifically selected filter. 
Since the filtering operation can be viewed as a convolution operation, in recent years, inspired by the success of deep learning methods, researchers have started replacing the filter operator in (\ref{eq:filter}) with neural networks~\cite{he2020radon}, and this approach has been shown to be helpful in improving the performance of FBP.

In the view-by-view backprojection step, the FBP slice $\bm{H}_{\theta}\in \mathbb{R}^{h\times w}$ at each exposure angle must be estimated from  $\hat{\bm{p}}_\theta$, where $h$ and $w$ are the height and width of the to-be-reconstructed CT image, respectively.
Since the index $t = x \cos \theta + y \sin \theta$ for a pixel at position $(x,y)$ is always not an integer, interpolation on the discrete $\hat{\bm{p}}_\theta$ will be necessary. The view-by-view backprojection tensor (VVBP tensor) $\bm{H}_{\theta}$ can be approximated as following:
\begin{equation}\label{eq:H_theta}
    \bm{H}_\theta[{i,j}] = \tilde{\varphi}_\theta(t) = \tilde{\varphi}_\theta(x_i \cos \theta + y_j \sin \theta),
\end{equation}
where $\tilde{\varphi}_\theta(t)$ denotes the interpolation function of $\bm{p}_\theta$, and $(x_i, y_j)$ is the coordinate of the element at $j$-th column and $i$-th in the VVBP tensor, \textit{i.e.}, $\bm{H}_\theta[i,j]$. In conventional implementations, $\tilde{\varphi}_\theta(t)$ is typically represented by linear or nearest-neighbor interpolation. However, due to the rapidly varying nature of the sinogram, such simple interpolation schemes often introduce significant discretization errors and structural distortions, particularly under noisy sampling conditions. 

To alleviate this issue, our previous work LInFBP~\cite{lin2025continuous} proposed a learnable interpolation network to serve as $\tilde{\varphi}_\theta(t)$. This model integrates deep learning with the analytical FBP process by learning a continuous mapping from detector coordinates to sinogram values, thereby enabling accurate estimation even when the sampling index is non-integer. By adaptively capturing local variations in the projection domain, LInFBP effectively reduces interpolation errors during view-by-view backprojection and achieves more accurate CT reconstructions. In this work, we build upon and extend this idea by incorporating LInFBP into our unified framework. Furthermore, we conduct a theoretical analysis comparing the reconstruction errors between traditional interpolation and the proposed learnable formulation, providing new insights into how data-driven continuity improves reconstruction stability and accuracy.

Finally, in the summing step of the FBP process, the continuous angular integration is approximated by a discrete summation over a finite number of projection views, formulated as:
\begin{equation}\label{eq:sum}
    \bm{I} = \frac{2\pi}{M} \sum_{m=1}^M \bm{H}_{\theta_m},\  \theta_m=\frac{2\pi m}{M},
\end{equation}
where $\bm{I}\in \mathbb{R}^{h\times w}$ denotes the to-be-reconstructed CT image and $M$ is the number of projection angles. It is worth noting that this approximation assumes that
\begin{equation}\label{eq:sum2}
    \bm{H}_{\theta_m} \approx \int^{\theta_{m+\frac{1}{2}}}_{\theta_{m-\frac{1}{2}}} \bm{H}_\theta d\theta,
\end{equation}
which holds when the angular interval between $\theta_m$ is sufficiently small, \textit{i.e.}, when the number of views is large.

However, in sparse-view CT, where $M$ is limited and the angular interval $\frac{2\pi}{M}$ becomes large, this assumption no longer holds, i.e., the discrete summation can no longer accurately approximate the continuous integral, as the information between adjacent projection angles is insufficient. Consequently, the reconstruction suffers from summation discretization errors, which results in streak artifacts and structural distortions in reconstructions.

To address this issue, we build upon our previous LInFBP framework~\cite{lin2025continuous}, extending the learnable continuous representation from one-dimensional interpolation along the detector axis to a two-dimensional continuous projection tensor that jointly parameterizes the detector and projection-distance domains. This extension not only enables continuous modeling in the detector dimension but also provides a learnable representation of the Radon integral. By doing so, our method effectively compensates for the summation error under sparse-view conditions and enhances the continuity and stability of the reconstruction process.

\subsection{Revisiting LInFBP: Continuous Filtered Backprojection by Learnable Interpolation Network}

In general, to mitigate the backprojection error, our previous work LInFBP~\cite{lin2025continuous} introduces a learnable interpolation framework that replaces the traditional fixed interpolation with a data-driven continuous representation. Specifically, the interpolation function $\tilde{\varphi}_\theta(t)$ is modeled as a weighted combination of a set of predefined basis functions:
\begin{equation}\label{eq:lcr}
    \tilde{\varphi}_\theta(t) = \sum_{c = 1}^C \bm{z}_\theta\left[c, [ t ]\right] \cdot\varphi_c(t-[t]),
\end{equation}
where $\varphi_c$, $c = 1,2,\cdots, C$ denote $C$ preset basis functions, $[t]$ denotes the nearest integer to the index $t$; $\bm{z}_\theta\in\mathbb{R}^{C\times N}$ represents the learnable combination weights predicted by a lightweight CNN from the filtered sinogram $\hat{\bm{p}}_\theta$. This learnable representation enables the network to approximate the continuous sinogram function, achieving accurate estimation of $\tilde{p}_\theta(t)$ for $t$ lies between the discrete detector elements.

To ensure both efficiency and stability in learnable interpolation, LInFBP proposes a linear basis function set for $\varphi_c$, which is defined as:
\begin{equation}\label{Linear}
\begin{split}
\left\{\varphi_{c}(t) \!=\! \max\!\left(1\!-\! \left|kt \!-\! (c\!-\!k\!-\!1\!)\right|\!, 0\right)\!\big| c\!=\!1,\!\cdots\!,2k\!\!+\!\!1\right\},
\end{split}
\end{equation}
where $k$ controls the number of basis functions ($C = 2k + 1$). This basis serves as a lightweight yet effective choice for continuous modeling, ensuring stability and accuracy during interpolation, while significantly reducing the computational cost, since only two basis functions are active for each queried index.

By replacing the interpolation in the backprojection process with this learnable representation, LInFBP effectively reduces backprojection interpolation error and improves reconstruction quality. In this work, we build upon LInFBP to further analyze its generalization error bound compared to traditional interpolation and to extend the learnable continuous representation from one-dimensional detector modeling to a two-dimensional projection tensor, enabling a unified and rotation-consistent formulation for sparse-view CT reconstruction.

\subsection{Theoretical Analysis of Backprojection-Induced Errors}

To theoretically investigate the advantages of the proposed learnable interpolation over traditional methods, we analyze the backprojection-induced reconstruction error for both conventional FBP and the LInFBP framework.

\subsubsection{Backprojection Error Bound of Traditional FBP}

In the standard FBP framework with linear interpolation, the reconstruction accuracy is influenced by discrete sampling of detector elements and projection angles. Let 
\begin{center}
   $\hat{\varphi}_\theta(t) = \frac{(t-a)\varphi_\theta(a)+(b-t)\varphi_\theta(b)}{b-a}$ 
\end{center}
denote the interpolation function for the sinogram value at coordinate $t$ which locates between detector $a$ and $b$. Let $\varphi_\theta(t)$ represent its ideal continuous counterpart. The reconstruction error for a given pixel can be expressed as:
\begin{equation}
E_F = \int E_F(\theta) d\theta = \int ( \hat{\varphi}_\theta(t) - \varphi_\theta(t) ) dt.
\end{equation}

Following the classical linear interpolation analysis~\cite{suli2003introduction}, the error of linear FBP under discretization interval $d=b-a$ is bounded by:
\begin{equation}
| \hat{\varphi}_\theta(t) - \varphi_\theta(t) | \leq \frac{C}{8}d^2,
\end{equation}
where $C$ is a constant determined by the second-order derivative of $\varphi_\theta$. Integrating over all projection angles, the reconstruction error of FBP can be formulated as:
\begin{equation}\label{eq:ef}
E_F \leq \sum_{\theta=1}^{N} \left( \frac{C}{8}d^2\Delta\theta + E_S(\theta) \right),
\end{equation}
where $\Delta\theta$ denotes the angular sampling interval and $E_S(\theta)$ denotes the error caused by angular discretization, which will be analyzed later. This bound reveals that the reconstruction accuracy of FBP is quadratically limited by the detector spacing, indicating its intrinsic error due to the discretization.

\subsubsection{Backprojection and Generalization Error Bound of LInFBP}

To address the discretization-induced backprojection error, our previous framework LInFBP replaces the fixed interpolation function with a learnable continuous representation $\tilde{\varphi}_\theta(t; w)$. According to the machine learning theory~\cite{shalev2014understanding}, the expected generalization error of the deep learning network $\mathcal{L}_S(w)$ can be upper bounded as:
\begin{equation}\label{eq:generalization}
\mathcal{L}_D(w) \leq \mathcal{L}_S(w) + \frac{2\rho B R }{\sqrt{m}} + c\sqrt{\frac{2\ln(\frac{2}{\delta})}{m}},
\end{equation}
where $\mathcal{L}_S(w)$ is the empirical training loss, $\rho$ is the Lipschitz constant of the function, $R$ bounds the norm of the network parameters where $||w||_2 \leq R$, $B$ bounds the hypothesis space where $||x||_2 \leq B$, $m$ is the number of training samples, $c$ is a constant, and $\delta$ is the confidence level.

When adopting the linear basis function set, assume $k=5$, which means the anchor points are now spaced at intervals of $\frac{d}{5}$. In this case, the linear basis performs interpolation between these finer anchor points, thereby reducing the interpolation error from $\frac{C}{8}d^2$ to $\frac{C}{8 \times 25}d^2$. Consequently, the total reconstruction error of LInFBP consists of two parts: the generalization error of the learnable network and the residual interpolation error of the linear basis. Substituting both components into the reconstruction formulation, the overall reconstruction error of LInFBP can be expressed as:
\begin{equation}\label{eq:ed}
\begin{aligned}
E_D \leq \sum_{\theta=1}^{N}
\Biggl\{
&\Biggl[
\mathcal{L}_S(w)
+ \frac{2\rho B R}{\sqrt{m}}
+ c\sqrt{\frac{2\ln(2/\delta)}{m}}
\\
&\quad
+ \frac{C}{8 \times 25}d^2
\Biggr]\Delta\theta
+ E_S(\theta)
\Biggr\}.
\end{aligned}
\end{equation}

\subsubsection{Comparative Discussion}

Comparing (\ref{eq:ef}) and (\ref{eq:ed}), it can be observed that when the following condition holds:
\begin{equation}
\mathcal{L}_S(w) + \frac{2\rho B R }{\sqrt{m}} + c\sqrt{\frac{2\ln(\frac{2}{\delta})}{m}} \leq \frac{24C}{8 \times 25} d^2,
\end{equation}
the proposed LInFBP theoretically achieves a lower upper-bound on the reconstruction error than the traditional linear interpolation. This indicates that with sufficient data $m$, appropriate model capacity $B$, and limited support space $R$, the learnable interpolation can effectively bridge the discretization gap between discrete and continuous backprojection.

It is worth noting that, apart from the interpolation error, there still exists a significant summation error $E_S(\theta)$ causeed by angular discretization. As $\Delta\theta$ increases (e.g., in sparse-view CT), this error becomes dominant and leads to visible streak artifacts and geometric distortions. In the next section, we aim to address it by further extending the concept of learnable interpolation to a two-dimensional continuous projection tensor representation, which enables simultaneous modeling along detector and projection-distance dimensions, giving a unified solution to discretization-induced reconstruction errors.

\begin{figure}[t]
  \begin{center}
  \includegraphics[width = 0.48\textwidth]{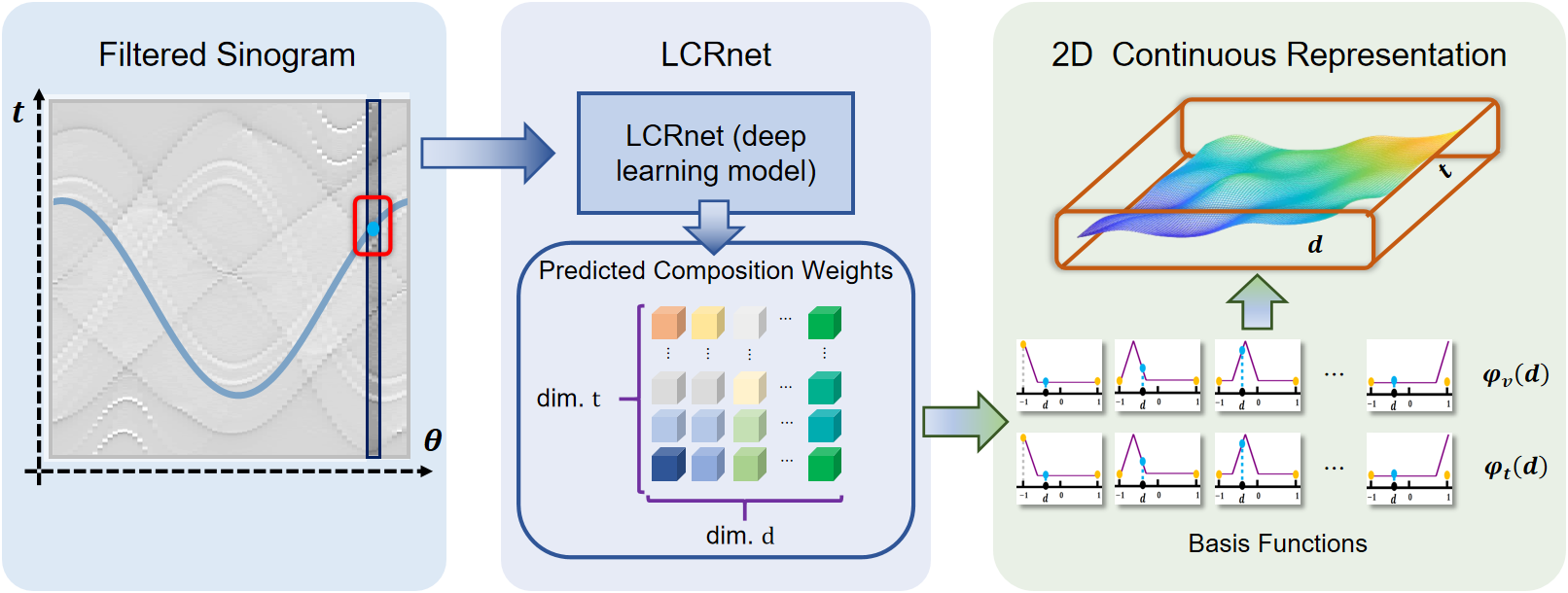}
   \caption{The total framework of LCRNet, which utilizes a trained deep learning model to predict composition weights, achieving a 2D continuous representation of the sinogram. By combining two-dimensional series of basis functions, this approach addresses both interpolation errors and summing errors.}
   \label{fig:lcr}
   \end{center}
\end{figure}

\subsection{Unified Continuous FBP with 2D Learnable Interpolation}

\subsubsection{Visualizing errors in VVBP tensors}
As shown in (\ref{eq:sum2}), the summation step in FBP relies on an approximation that assumes the integration over continuous projection angles can be replaced by a discrete summation across limited views. However, this assumption no longer holds under sparse-view conditions. To further verify this, we visualize the differences in view-by-view backprojection (VVBP) tensors between the sparse-view case (72 views, corresponding to the left term of the equation) and the ground-truth case (constructed by accumulating 16 adjacent views from 1152-view data, corresponding to the right term) in Fig.~\ref{fig:motivation} (b).

As illustrated, for spatial positions \textcircled{2} and \textcircled{4}, the difference between the VVBP tensors reconstructed from sparse and ideal conditions is relatively minor, whereas at positions \textcircled{1} and \textcircled{3}, the discrepancy becomes notably significant. Interestingly, these discrepancies exhibit a structured variation along the dimension perpendicular to the detector array, which corresponds to the distance from the virtual detector plane in the context of forward projection. In this paper, we refer to this axis as the projection-distance dimension.

This phenomenon can be intuitively explained: under ideal conditions, projections from adjacent rotation angles are aggregated. For regions closer to the virtual detector, X-ray beams from neighboring angles traverse highly overlapping or adjacent pixels, leading to small variations in their projection values. Consequently, these regions can still be well approximated using a single sparse-view projection (as observed in positions \textcircled{2} and \textcircled{4}). In contrast, for regions farther from the virtual detector, the X-ray beams diverge in a fan-like manner and pass through considerably different pixel areas. Integrating their projections produces a visible blurring pattern along the fan direction, making it difficult for a single sparse-view to accurately represent the underlying structure (as observed in positions \textcircled{1} and \textcircled{3}).

\subsubsection{2D Learnable Continuous Backprojection Interpolation}

Therefore, building upon the observation above, we propose a two-dimensional (2D) continuous learnable backprojection representation, which extends the continuous interpolation to projection-distance dimension, enabling the network to bridge the gap between the VVBP tensors obtained under sparse-view conditions and those in the ideal scenario.

Specifically, the projection-distance dimension (i.e., the perpendicular distance from each pixel to the virtual detector) can be computed as
\begin{center}
    $d = x \sin \theta - y \cos \theta$.
\end{center}
While (\ref{eq:H_theta}) only models the detector coordinate $t$, it neglects variations along $d$, which becomes inaccurate under sparse-view settings. To address this, we extend the view-by-view backprojection tensor to incorporate both $t$ and $d$ dimensions:
\begin{center}
\begin{equation}\label{eq:H_theta2}
    \bar{\bm{H}}_\theta[{i,j}] = \tilde{\varphi}_\theta(t,d) = \tilde{\varphi}_\theta \left(\begin{aligned}&x_i \cos \theta + y_j \sin \theta, \\
    &x_i \sin \theta - y_j \cos \theta \end{aligned}\right),
\end{equation}
\end{center}
where $\tilde{\varphi}_\theta$ denotes the new proposed 2D continuous representation that jointly encodes spatial and angular information. By explicitly representing projection-distance discrepancies, the network learns an integral representation over this 2D continuous field, effectively compensating for discretization and interpolation errors inherent in sparse-view reconstructions. Following LInFBP~\cite{lin2025continuous}, we represent $\tilde{\varphi}_\theta(t,d)$ as a weighted combination of basis functions along both axes:
\begin{equation}\label{eq:LCRpredict}
    \hat{\varphi}_\theta(t,d) = \sum_{c = 1}^C \sum_{v = 1}^V z_\theta\left[c , [t], v \right] \cdot \varphi_c(t-[t]) \cdot \varphi_v(d),
\end{equation}
where $\varphi_c$ and $\varphi_v$ denote the preset basis functions for the detector and projection-distance dimensions, respectively. The learnable coefficients $z_\theta\in\mathbb{R}^{C\times N\times V}$ are obtained from a lightweight convolutional network:
\begin{equation}\label{eq:LCRnetwork}
  z = \operatorname{net}(\hat{\bm{p}}),
\end{equation}
where $\hat{\bm{p}} \in \mathbb{R}^{M\times N}$ is the filtered sinogram and $\operatorname{net}$ extracts local information from the sinogram to predict adaptive interpolation weights. To ensure stability and computational efficiency, both $\varphi_c$ and $\varphi_v$ adopt the linear basis function set:
\begin{equation}\label{eq:linear}
\begin{aligned}
\begin{split}
&\left\{\varphi_{c}(t) \!=\! \max\!\left(1\!-\! \left|kt \!-\! (c\!-\!k\!-\!1\!)\right|\!, 0\right)\!\big| c\!=\!1,\!\cdots\!,2k\!\!+\!\!1\right\},\\
&\left\{\varphi_{v}(d) \!=\! \max\!\left(1\!-\! \left|\hat{k}v \!-\! (v\!-\!\hat{k}\!-\!1\!)\right|\!, 0\right)\!\big| v\!=\!1,\!\cdots\!,2\hat{k}\!\!+\!\!1\right\},\\
\end{split}
\end{aligned}
\end{equation}
where $k$ and $\hat{k}$ control the resolution of the basis along each dimension ($C=2k+1$, $V=2\hat{k}+1$).This design maintains continuous differentiability while significantly reducing computational cost, as only a small number of basis functions are activated per coordinate. For simplicity, by combining (\ref{eq:H_theta2}),(\ref{eq:LCRpredict}) (\ref{eq:LCRnetwork}) and (\ref{eq:linear}), we denote the operation as:
\begin{equation}\label{eq:2DLI}
  \bar{\bm{H}}_\theta = \operatorname{2D-LInet}(\hat{\bm{p}}).
\end{equation}
where $\operatorname{2D-LInet}$ denotes the end-to-end learnable module for 2D learnable interpolation. Figure~\ref{fig:lcr} provides an overview of this framework.

\subsubsection{Rotation-consistent Convolutional Neural Network in VVBP domain}

While the proposed 2D continuous representation effectively compensates for discretization and interpolation errors along both the detector and projection-distance dimensions, it does not explicitly encode the structural variation pattern we observed in the VVBP tensors. We find that this variation can be intuitively characterized through convolutional operations. However, since VVBP tensors from different angles rotate with the same underlying structure, it is crucial to maintain rotational consistency within the convolutional neural network to ensure coherent and geometrically consistent reconstructions across all views.

To this end, we introduce a rotation-consistent CNN operating in the VVBP domain. Formally, the network is defined as:
\begin{equation}\label{eq:rotation}
   \hat{\bm{H}}_{\theta} = \operatorname{VVBPnet}(\bar{\bm{H}}_\theta),
\end{equation}
where $\bar{\bm{H}}_\theta$ represents the refined VVBP tensor obtained from the 2D continuous representation introduced in the previous subsection. To construct $\operatorname{VVBPnet}$, we design a projection-distance-guided weighted model that adaptively integrates features according to $d$. The operation can be formulated as:
\begin{equation}
\hat{\bm{H}}_{\theta} = D_\theta (\rho_1 \otimes \bar{\bm{H}}_{\theta}) + (1 - D_\theta) (\rho_2 \otimes \bar{\bm{H}}_{\theta}),
\end{equation}
where $\rho_1$ and $\rho_2$ represent two different rotation-consistent convolution kernels and $D_\theta=\{d\}_{x,y \in {\bm{H}_{\theta}}} \in \mathbf{R}^{h \times w}$ contains the projection-distance values for all positions. Here, $D_\theta$ acts as adaptive weighting map for combining multiple convolutions, effectively achieving a distance-aware refining process.

Then we construct rotation-consistent convolution bases for $\rho$. Following~\cite{weiler2018learning}, each convolution kernel $\rho$ is expressed as:
\begin{equation}
\rho(z, \theta) = \sum^N_{n=1} w_n \sigma_n(T_\theta \cdot z),\ \forall z \in \mathbf{R}^{2},
\end{equation}
where $\{w_n\}_{n=1}^N$ are learnable combination coefficients, and $\sigma_n(z)$ denotes the $n^{th}$ convolution basis, and $T_\theta$ is the rotation transformation matrix with rotation degree $\theta$, where
\begin{equation}
T_\theta = \left[ \begin{array}{cc}
    \cos \theta & -\sin \theta \\
    \sin & \cos \theta
\end{array}\right].
\end{equation}
It is worth noting that by sharing the same coefficients $w$ and the same convolution basis $\sigma$, the convolution kernel $\rho$ naturally exhibits rotation-consistent properties across all angles $\theta$, ensuring that the extracted features remain geometrically aligned in the VVBP domain. 

To formulate $\sigma_n$, we employ a bicubic series parametrization, which is a natural and straightforward way, and is defined as
\begin{equation}
\{\sigma(z_1 - (i - \lfloor \frac{p}{2} \rfloor)) * \sigma(z_2 - (j - \lfloor \frac{p}{2} \rfloor)) *  \Lambda(z)\ | \ i,j = 0,1,\cdots p-1\},
\end{equation}
where
\begin{equation}
\sigma(x) = \left\{
\begin{aligned}
&(a+2)|x|^3-(a+3)|x|^2+1 &|x|\leq1\\
&a|x|^3-5a|x|^2+8a|x|-4a &1<|x|<2\\
&0 &\text{otherwise}
\end{aligned}
\right..
\end{equation}
$\lfloor \cdot \rfloor$ represents the floor operator and the parameter $a = -0.5$. $\Lambda(z)$ is a radial mask function satisfying $\Lambda(z)=0$ if $\Vert z \Vert \geq (p+\frac{1}{2})$ and $\Lambda(z)=1$ otherwise. 

\begin{figure*}[t]
  \begin{center}
  \includegraphics[width = 0.85\textwidth]{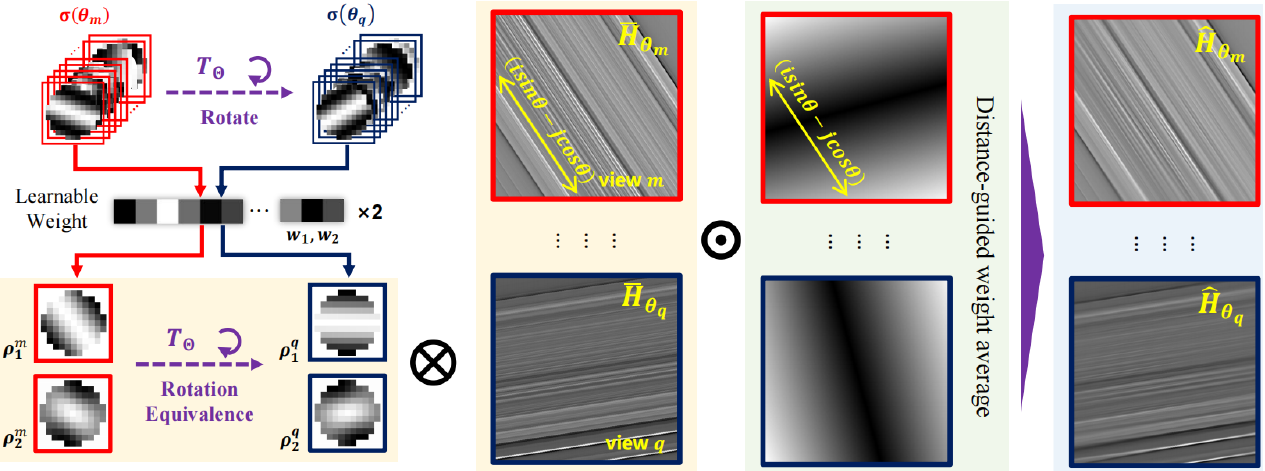}
   \caption{The archietecture of rotation-consistent convolutional neural network. Different rotation-consistent kernel basis ensure the rotation consistency of the learnable convolution kernel. Additionally, the distance-guided weighted average ensures that the convolution operations follow the ground truth trend, mitigating summing errors in the FBP process.}
   \label{fig:rot}
   \end{center}
\end{figure*}

Figure~\ref{fig:rot} illustrates the overall architecture of the proposed rotation-consistent convolutional module. By enforcing rotational coherence among VVBP tensors, the network achieves consistent feature aggregation across different projection views, effectively mitigating summation discretization errors in sparse-view CT reconstruction. Moreover, this design preserves the geometric and theoretical consistency of the backprojection process, preventing angular misalignments and ensuring stable reconstruction across all views.

\subsubsection{Unified Continuous CT Reconstruction Model}

Therefore, combining (\ref{eq:filter}), (\ref{eq:sum}), (\ref{eq:2DLI}) and (\ref{eq:rotation}), the entire reconstruction pipeline can be unified into a continuous and learnable CT reconstruction model:
\begin{equation}\label{eq:allModel}\begin{split}
  &I[i,j] = \frac{2\pi}{M}\sum_{m}\operatorname{VVBPNet}(\operatorname{LInet}(\hat{\bm{q}}\otimes \bm{p_{\theta_m}})).\\
  \end{split}
\end{equation}
In the following we call this network as \ourmodel{} (2D Learnable-Interpolation-based FBP). For simplicity, we rewrote (\ref{eq:allModel}) as 
\begin{equation}\label{simple}
                         \hat{\bm{I}} = \operatorname{2D-LInFBP}_w(\hat{\bm{p}}),
                       \end{equation} 
where $w$ is the learnable parameter of the network. Specifically, when directly using \ourmodel{} for CT image reconstruction, the training loss for each sample is:
\begin{equation}\label{eq:loss}
  \min_w \mathcal{L}\left( \operatorname{2D-LInFBP}_w(\hat{\bm{p}}), \bm{I}\right),
\end{equation}
where $\bm{I}$ is the reference image, $\mathcal{L}$ is a chosen loss function, and $w$ is the only parameter need to be learned. In practice, it is worth noting that \ourmodel{} can be seamlessly integrated into existing CT reconstruction pipelines by replacing the conventional backprojection module in a plug-and-play manner, enabling a fully learnable yet theoretically grounded reconstruction process.

\subsubsection{Fan-Beam CT Reconstruction}
In our experiments, we validate our method using the fan-beam projection geometry, which includes the fan-beam weights and a rectification of sampling positions. The backprojection process is an extension based on Equation~\ref{eq:bp}, and it can be expressed as follows:
\begin{equation}\label{4stage}
  \left\{ \begin{array}{cll}
  
            {p}^{\prime}_\theta(t) &=& {p}_\theta(t) \cdot \frac{D}{\sqrt{D^2 + t^2}},  \\
            \hat{p}^{\prime}_\theta(t) &=&  q\otimes p^{\prime}_\theta(t),  \\
             \tilde{H}^{\prime}_\theta(x,y) &=& \hat{p}^{\prime}_\theta(D \cdot \frac{x \cos \theta + y \sin \theta}{D - x \sin \theta + y \cos \theta}),\\
           \mu(x,y)^{\prime} &=& \frac{2\pi}{M} \sum_{m=1}^M  \frac{D^2}{(D-x \sin \theta + y \cos \theta)^2} \cdot \tilde{H}^{\prime}_{\theta_m}(x,y),
          \end{array}  \right.
\end{equation}
where $D$ represents the distance between the ray source and the rotation center.

\subsection{Theoretical Analysis of Summation-Induced Errors}
\subsubsection{Summation Error Bound of Traditional FBP and LInFBP}

In the analytical FBP formulation, the continuous integration over projection angles is typically approximated by a discrete summation over a finite number of views, as shown in (\ref{eq:sum}) and (\ref{eq:sum2}). This approximation introduces an angular summation-induced discretization error, denoted as $E_S(\theta)$ in Eq.~(\ref{eq:ef}).

According to the trapezoidal rule~\cite{suli2003introduction}, the integration error under an angular sampling interval $\Delta\theta$ can be upper bounded by:
\begin{equation}
|E_S(\theta)| \le \frac{C_\theta}{12} (\Delta\theta)^3,
\end{equation}
where $C_\theta$ is a constant depending on the second-order derivative of sinogram function $\varphi_\theta(x, y)$ with respect to $\theta$.
This bound indicates that the summation-induced reconstruction error increases quadratically with the angular interval $(\Delta\theta$ increases, which is inversely proportional to the number of views $N$. Consequently, under sparse-view conditions, the angular summation error will become the dominant source of reconstruction inaccuracy.

\subsubsection{Generalization Error Bound of the Learnable Summation Network}

To address the angular discretization issue, our proposed 2D-LInFBP framework explicitly learns to approximate the continuous angular integration for each $\bm{H}_{\theta}$. According to the machine learning theory~\cite{shalev2014understanding}, consistent with the analysis in (\ref{eq:generalization}), the generalization bound of 2D-LInFBP is influenced by the norm of the network parameters, the hypothesis space, and the number of training samples.

\subsubsection{Comparative Discussion}

By comparing the traditional trapezoidal integration error and the learnable formulation, we observe that when
\begin{equation}
\mathcal{L}_S(w) + \frac{2\rho B R }{\sqrt{m}} + c\sqrt{\frac{2\ln(\frac{2}{\delta})}{m}} \leq \frac{C_\theta}{12} (\Delta\theta)^3,
\end{equation}
the proposed \ourmodel{} theoretically achieves a lower upper-bound summation error than the traditional FBP method.
This result suggests that, given sufficient training data ($m$), appropriate network capacity ($B$) and limited input space ($R$), the proposed learnable model can effectively learn an accurate integration function, therefore bridging the gap between discrete summation and continuous projection integration.

In summary, the proposed unified framework addresses both backprojection-induced and summation-induced discretization errors, which are the two principal error sources in conventional FBP reconstruction. \ourmodel{} achieves a more faithful approximation to the continuous inverse Radon transform, substantially improving reconstruction accuracy under sparse-view conditions while preserving geometric and theoretical consistency.

\section{Experimental Setup}

\subsection{Dataset}
2016 NIH-AAPM-Mayo Clinic Low Dose CT Grand Challenge dataset~\cite{mccollough2016tu} consists of 5,351 CT slices from ten patient, which were acquired using the Siemens SOMATOM Definition AS+CT scanner. The patients were scanned from the chest to the abdomen under normal-dose radiation (120 kVp and 200 effective mAs) using a helical imaging geometry that can be rebinned into a fan-beam imaging geometry~\cite{noo1999single}. In our study, we select data from nine patients (4,791 slices) for training and data from the remaining patients (560 slices) for validation. The geometrical parameters for projections were the source-to-detector distance of 1058.6 mm, source-to-isocenter distance of 595 mm, image pixel of 512 $\times$ 512 with each space of 0.6641 $\times$ 0.6641 mm$^2$, detector bin number of 736, and detector bin width of 1.3696 mm.

We conduct experiments to assess the applicability of the proposed \ourmodel{} for various CT imaging problems, including sparse-view cases, low dose condition and the generalization under different datasets. Specifically, for the low dose situation, the dataset contains quater-dose data (120 kVp and 50 effective mAs) under several sparse-view conditions, obtained by adding simulated quantum and electronic noises into the corresponding normal-dose raw projection data~\cite{yu2012development}.

\subsection{Implementation Details}

Our model is implemented using the PyTorch~\cite{paszke2017automatic} framework and the Astra~\cite{van2015astra} toolbox. All experiments are conducted on a single NVIDIA GeForce RTX 3090 GPU. We use the RMSProp optimizer~\cite{hinton2012neural} with a learning rate of $2 \times 10^{-5}$ to update the network parameters. A standard `Ramp' filter is employed for the filtering step across all deep learning methods. And both `Ramp' and `Hann' filters are used in the comparative FBP methods, where we denote FBP with the Ramp filter as FBP-R and FBP with the Hann filter as FBP-H. The batch size is set to 1, while the momentum and weight decay are set to 0.9 and 0.0, respectively. The numbers of kernels used for the detector and distance dimensions are both set to 5. LInFBP~\cite{lin2025continuous} and the proposed \ourmodel{} is trained using the mean squared error (MSE) loss, which minimizes the discrepancy between the reconstructed image $I^*$ and the reference image $I$. The loss function is given by
\begin{equation}
    \mathcal{L}(I^*, I) = \Vert I^* - I \Vert^2_2.
\end{equation}

We compare our methods against traditional FBP with nearest and linear interpolation
strategy (Ne FBP and Li FBP), and the mainstream sparse-view model Deep Interp~\cite{guo2023efficient}, which uses a deep neural network to predict a sinogram with twice the number of views in order to approximate a full-view sinogram.

\section{Results}\label{sec:results}

\subsection{Sparse-view data reconstruction results}

We evaluate \ourmodel{} under 145 sparse-view cases with normal dose and low dose respectively, as shown in Fig.~\ref{fig:normaldose} and Fig.~\ref{fig:lowdose}. Our approach demonstrates superiority over the FBP using traditional nearest and linear interpolation method, and the LInFBP. Under both normal dose and low dose conditions, \ourmodel{} reconstructs highly accurate structure textures with negligible artifacts compared to the ground-truth. The qualitative comparison indicates the importance and effectiveness of accurate sampling in sparse-view FBP process. As demonstrated, \ourmodel{} is advantageous for practical applications, enabling high-accuracy image reconstruction under both normal and low dose levels.

\renewcommand{\tabcolsep}{2 pt}{
\begin{figure}[t!]
	\begin{center}
		\begin{tabular}{cccc}
			
			\includegraphics[width=0.23\linewidth]{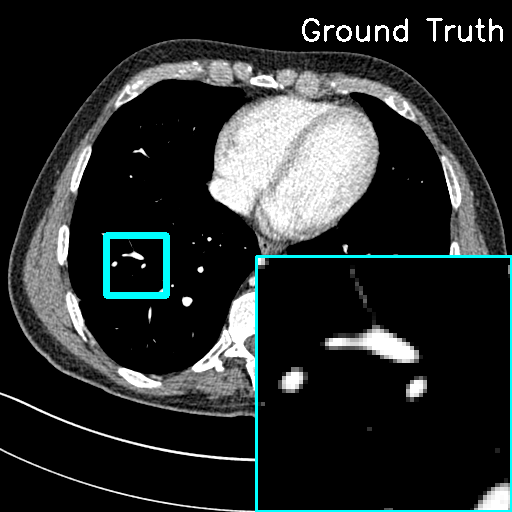}  & \includegraphics[width=0.23\linewidth]{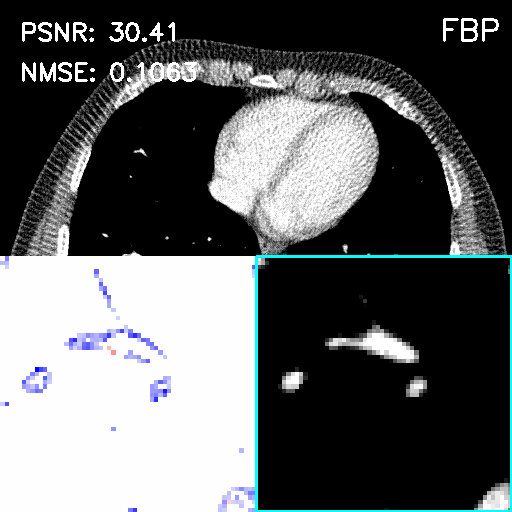}  & \includegraphics[width=0.23\linewidth]{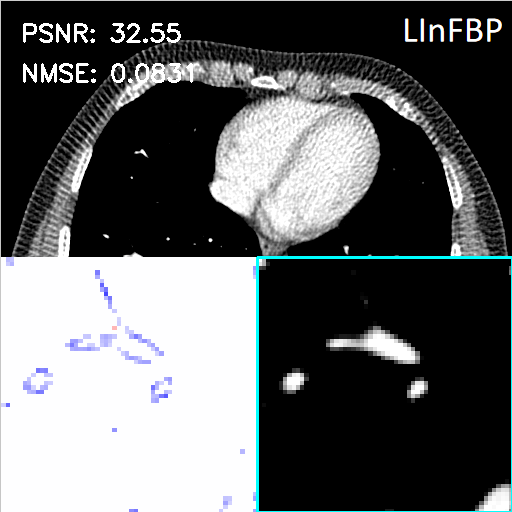}  &  \includegraphics[width=0.23\linewidth]{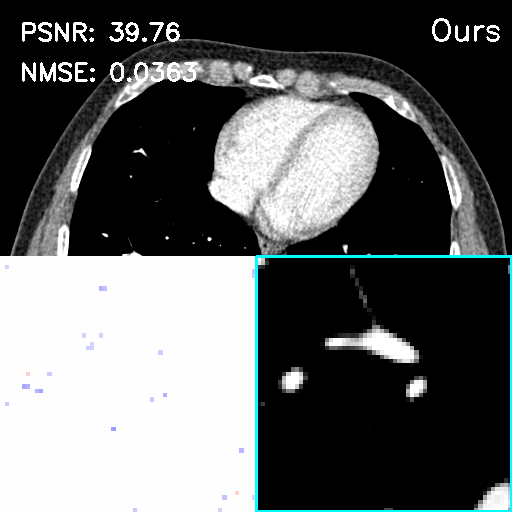} \\
   
			\includegraphics[width=0.23\linewidth]{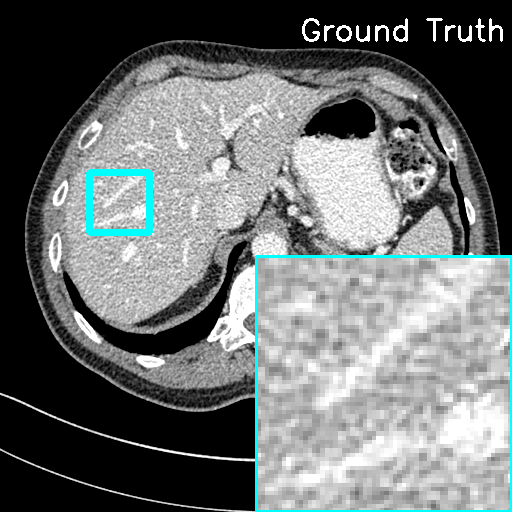}  & \includegraphics[width=0.23\linewidth]{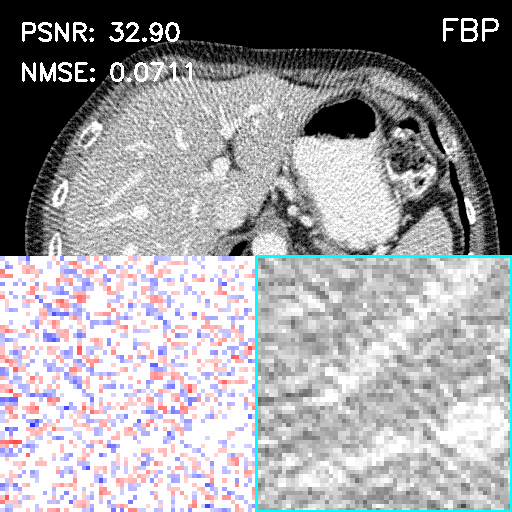}  & \includegraphics[width=0.23\linewidth]{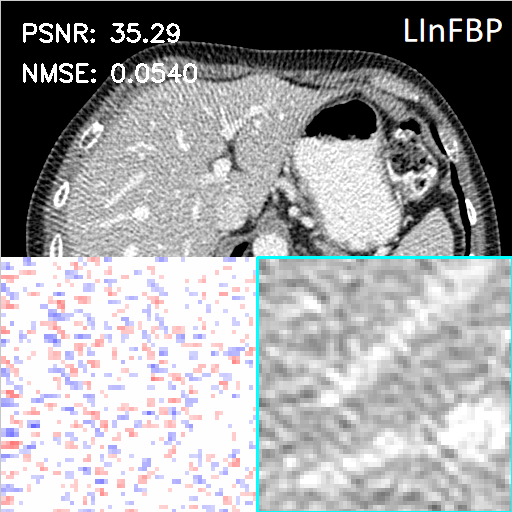}  &  \includegraphics[width=0.23\linewidth]{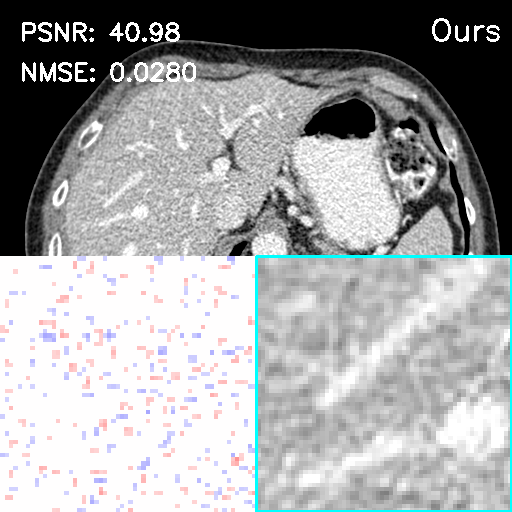} \\
   
			\includegraphics[width=0.23\linewidth]{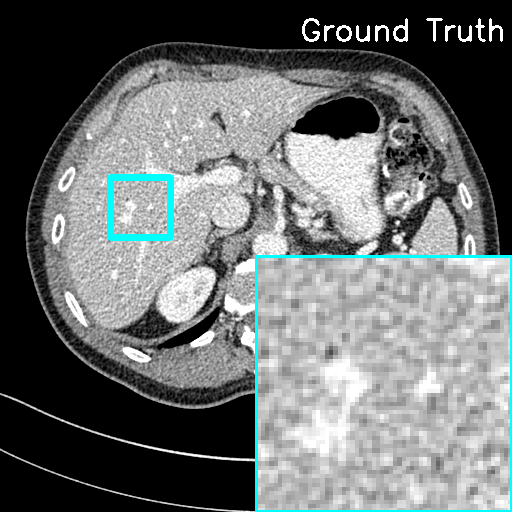}  & \includegraphics[width=0.23\linewidth]{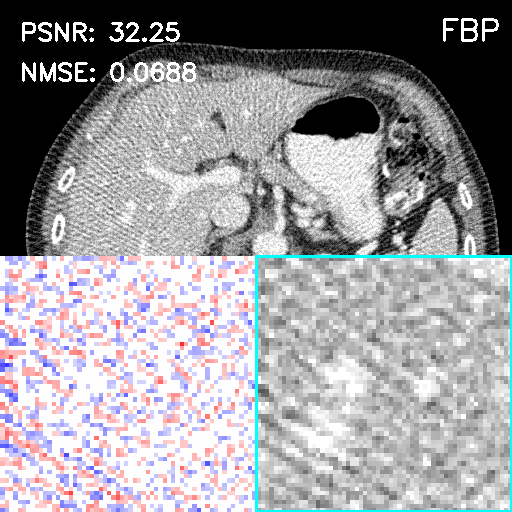}  & \includegraphics[width=0.23\linewidth]{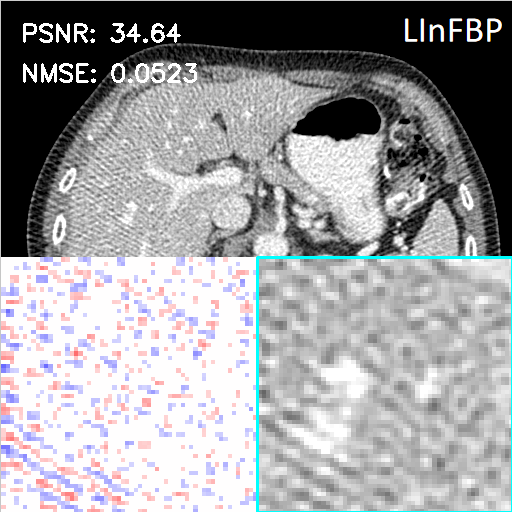}  &  \includegraphics[width=0.23\linewidth]{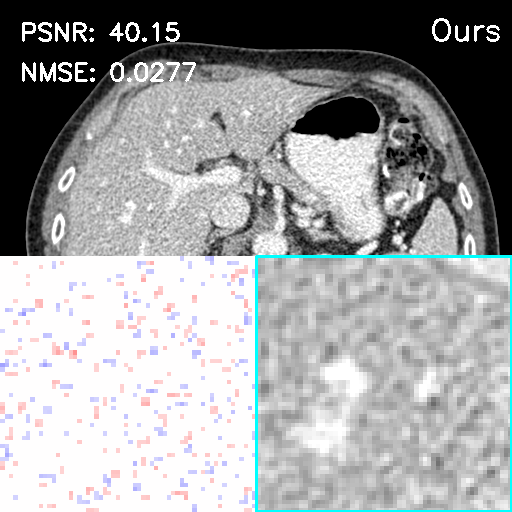} \\

		\end{tabular}
		\caption{Visual comparison of the representative images at quarter-view with normal-dose case. Zoomed-in ROIs and error images are indicated by the cyan boxes and the quantitative assessments are illustrated on the corresponding images. The display window is [-160,240] HU.}
		\label{fig:normaldose}
	\end{center}
\end{figure}}

\renewcommand{\tabcolsep}{2 pt}{
\begin{figure}[t!]
	\begin{center}
		\begin{tabular}{cccc}
			
			\includegraphics[width=0.23\linewidth]{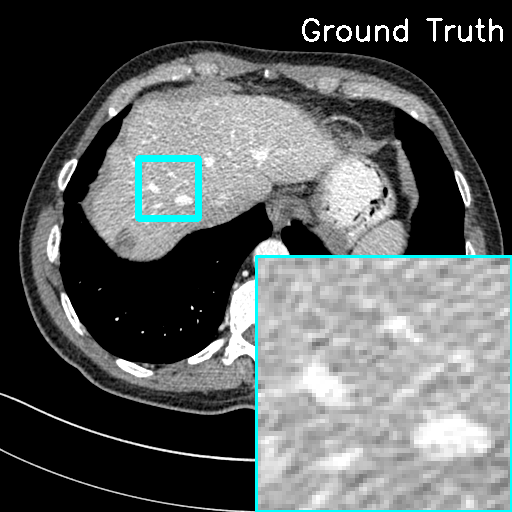}  & \includegraphics[width=0.23\linewidth]{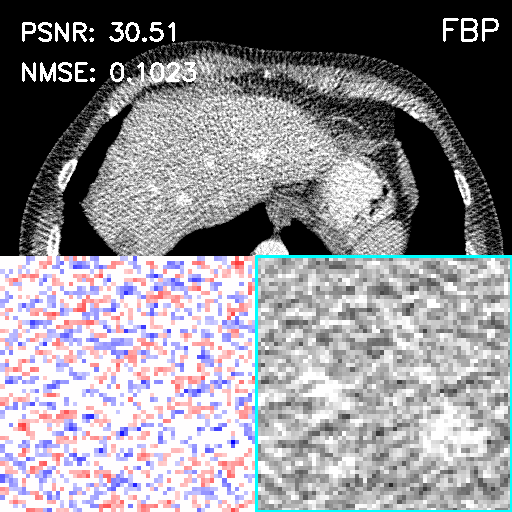}  & \includegraphics[width=0.23\linewidth]{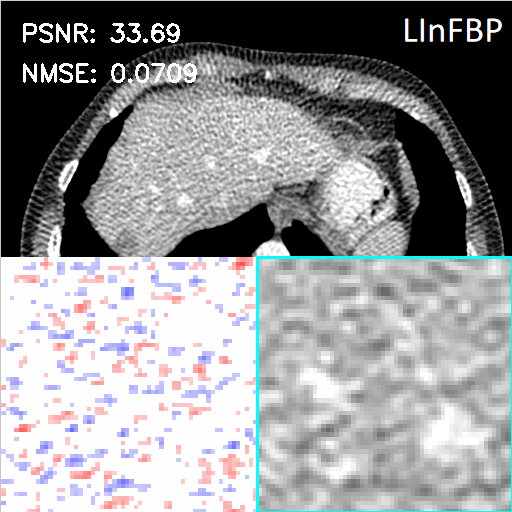}  &  \includegraphics[width=0.23\linewidth]{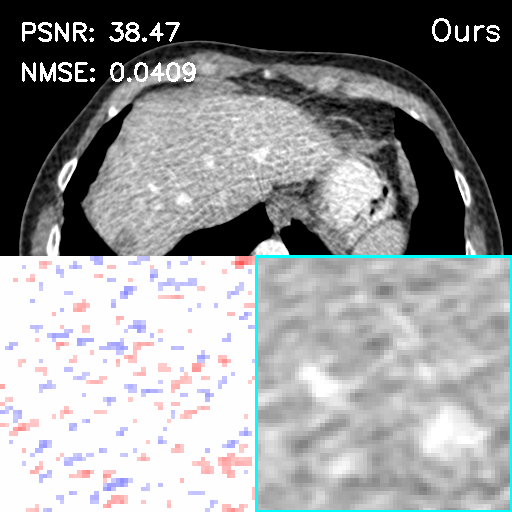} \\
   
			\includegraphics[width=0.23\linewidth]{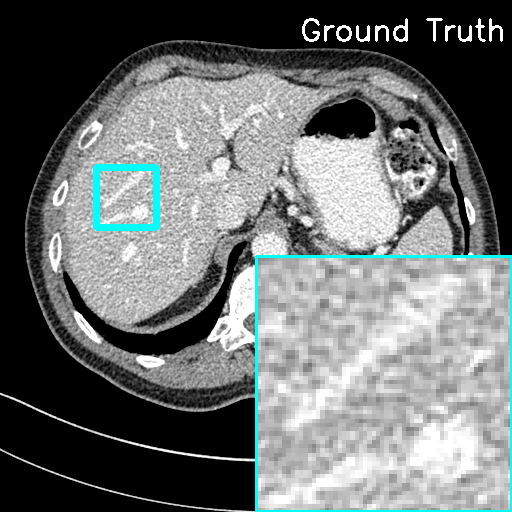}  & \includegraphics[width=0.23\linewidth]{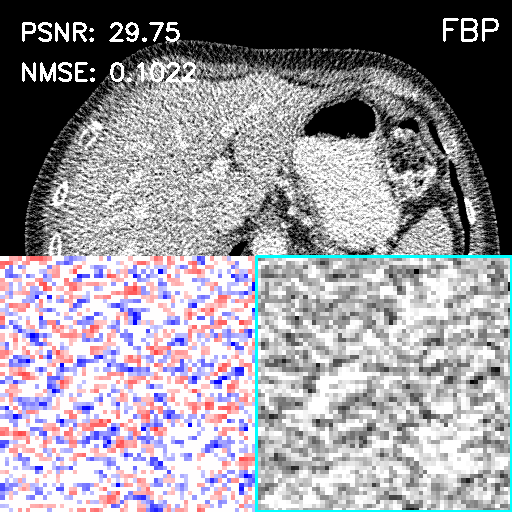}  & \includegraphics[width=0.23\linewidth]{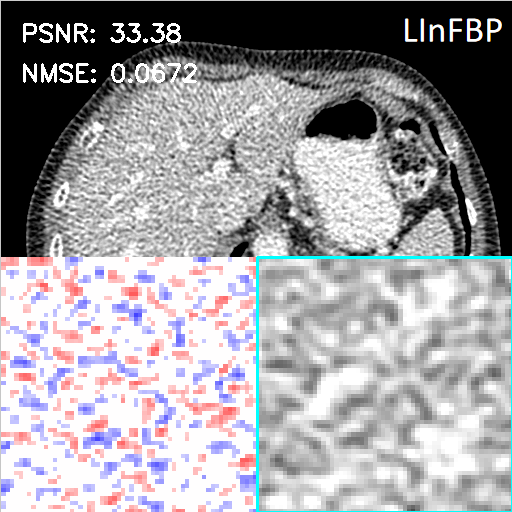}  &  \includegraphics[width=0.23\linewidth]{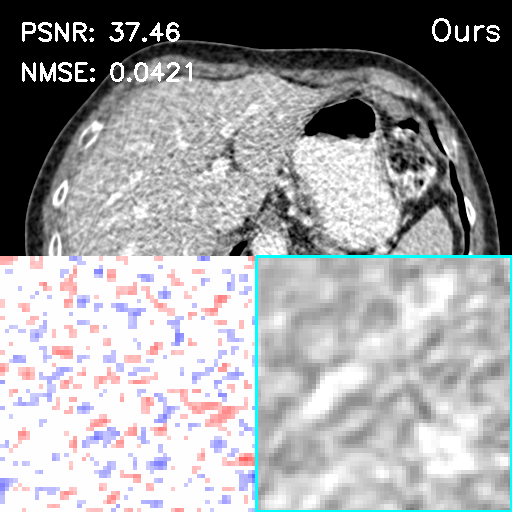} \\
   
			\includegraphics[width=0.23\linewidth]{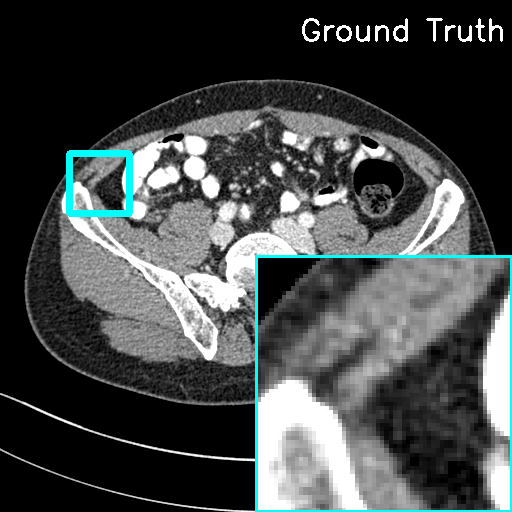}  & \includegraphics[width=0.23\linewidth]{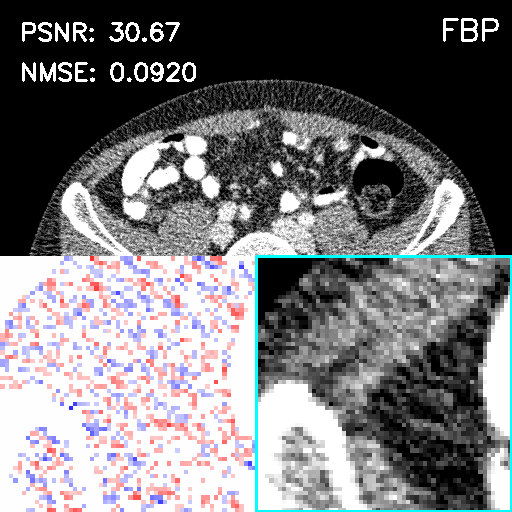}  & \includegraphics[width=0.23\linewidth]{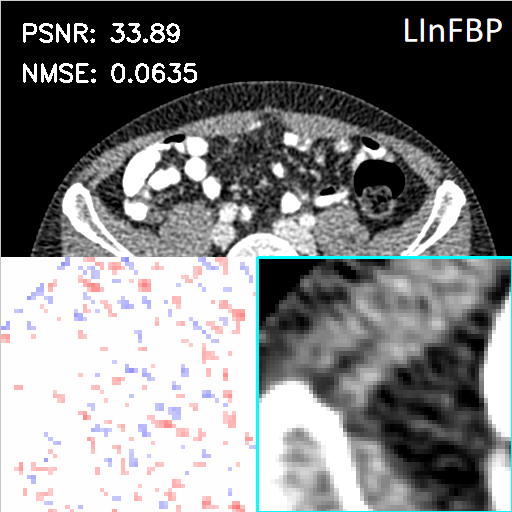}  &  \includegraphics[width=0.23\linewidth]{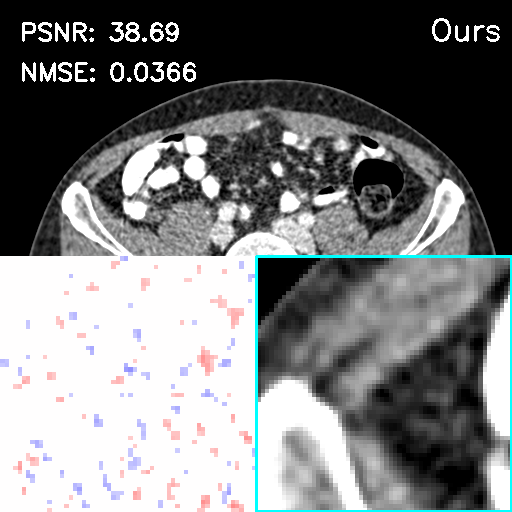} \\

		\end{tabular}
		\caption{Visual comparison of the representative images at quarter-view with low-dose case. Zoomed-in ROIs and error images are indicated by the cyan boxes and the quantitative assessments are illustrated on the corresponding images. The display window is [-160,240] HU.}
		\label{fig:lowdose}
	\end{center}
\end{figure}}

For quantitative evaluations, Table~\ref{tab:145_views} presents the average PSNR, NMSE and FSIM values of reconstructions for all testing samples under 145 view cases with normal dose and low dose conditions. \ourmodel{} consistently achieves higher PSNR scores, lower NMSE scores, and higher FSIM scores compared to the traditional FBP and LInFBP methods. The improvements in reconstruction quality can be attributed to the accurate Radon transform interpolation of sparse-views achieved by \ourmodel{}, which is consistent with the visual results.

\def\arraystretch{1.1}
\renewcommand{\tabcolsep}{6 pt}{
\begin{table}
\caption{Quantitative measures of the CT data reconstructions with 145 views under normal and low dose conditions.}
\label{tab:145_views}
\small
\begin{center}
\begin{tabular}{lccc}
\toprule[1pt]
Normal dose & PSNR & NMSE & FSIM \\
\midrule
 Ne FBP-R & 28.215$\pm$0.87 & 0.1275$\pm$0.015 & 0.8454$\pm$0.016 \\
 Li FBP-R & 29.048$\pm$0.86 & 0.1158$\pm$0.016 & 0.8517$\pm$0.016 \\
 Li FBP-H & 30.258$\pm$0.84 & 0.1008$\pm$0.012 & 0.8721$\pm$0.014 \\
 LInFBP~\cite{lin2025continuous} & 30.815$\pm$0.83 & 0.0945$\pm$0.011 & 0.8898$\pm$0.013 \\
 Deep Interp~\cite{guo2023efficient} & 35.560$\pm$0.99 & 0.0547$\pm$0.007 & 0.9707$\pm$0.006 \\
 \ourmodel{} & 37.441$\pm$0.97 & 0.0441$\pm$0.006 & 0.9754$\pm$0.005 \\
 \midrule
 \midrule
Low dose & PSNR & NMSE & FSIM \\
\midrule
 Ne FBP-R & 26.483$\pm$0.88 & 0.1551$\pm$0.012 & 0.8095$\pm$0.015 \\
 Li FBP-R & 27.626$\pm$0.86 & 0.1361$\pm$0.011 & 0.8195$\pm$0.015 \\
 Li FBP-H & 29.522$\pm$0.83 & 0.1095$\pm$0.011 & 0.8498$\pm$0.013 \\
LInFBP~\cite{lin2025continuous} & 30.443$\pm$0.82 & 0.0985$\pm$0.010 & 0.8830$\pm$0.012 \\
 \ourmodel{} & 35.483$\pm$0.89 & 0.0551$\pm$0.005 & 0.9651$\pm$0.005 \\
\bottomrule[1pt]
\end{tabular}
\end{center}
\end{table}}

We further evaluate the reconstruction performance of coronal and sagittal planes, which have been proven useful in confirming the diagnosis of diaphragmatic injury~\cite{killeen1999helical}. The qualitative results for the quarter-view with normal dose are shown in Figure~\ref{fig:cor}. The first two rows display the coronal reconstructions, while the second row shows the sagittal reconstructions. We provide zoomed-in ROIs and red arrows indicating the artifacts in the reconstructions. For the FBP and LInFBP methods, the reconstructions of both coronal and sagittal planes exhibit noticeable artifacts and loss of details compared to the ground truth. In contrast, our method effectively reconstructs accurate structural textures and negligible artifacts, showing high similarity to the ground truth. These visual results demonstrate that our model performs well not only in the transverse plane but also in the coronal and sagittal planes, providing greater flexibility and accuracy for diagnosis.

\renewcommand{\tabcolsep}{6 pt}{
\begin{figure}[t!]
	\begin{center}
		\begin{tabular}{cc}
			
			\includegraphics[width=0.40\linewidth]{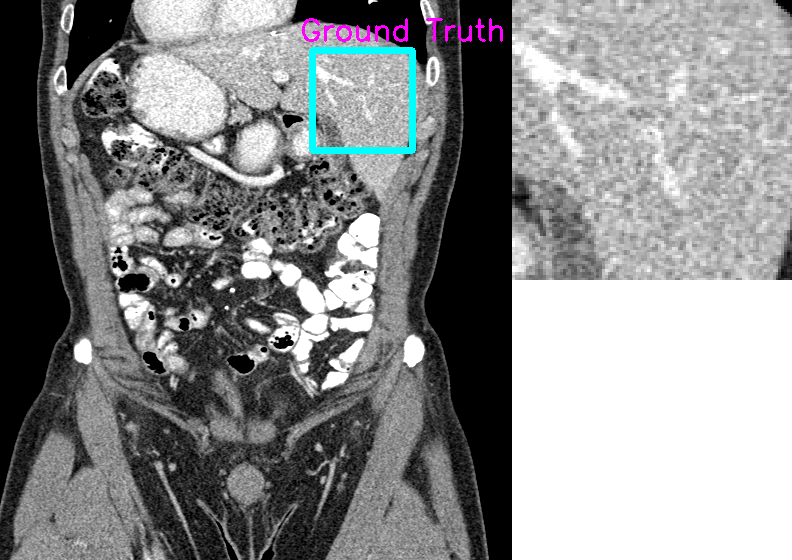}  & \includegraphics[width=0.40\linewidth]{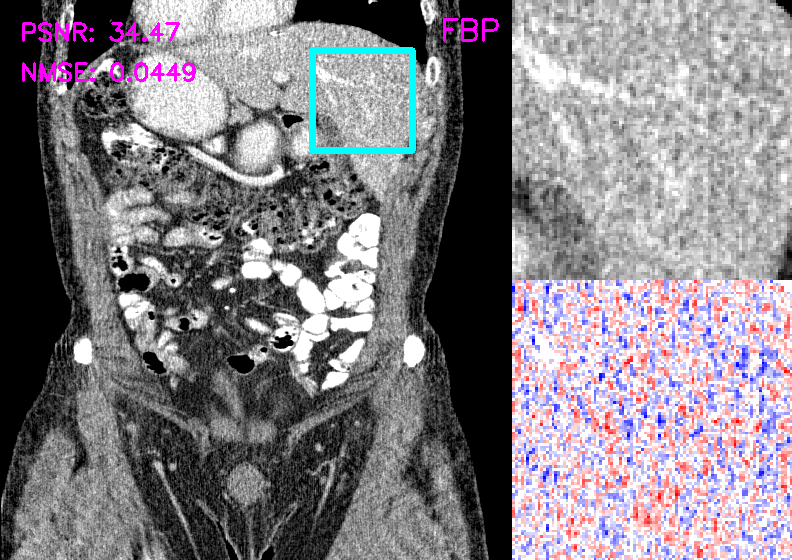}  \\
   
			\includegraphics[width=0.40\linewidth]{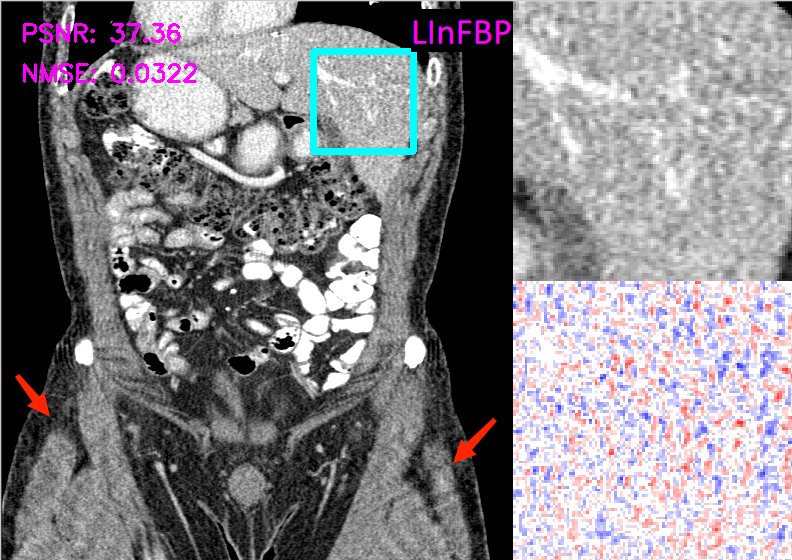}  & \includegraphics[width=0.40\linewidth]{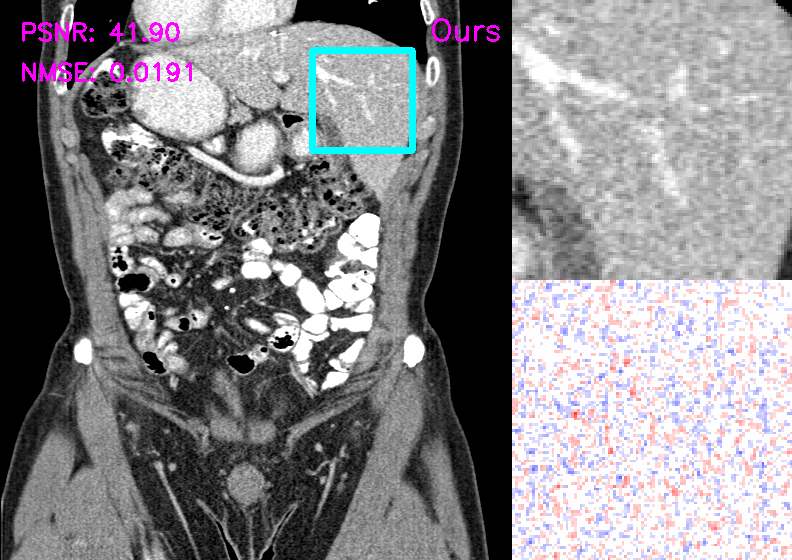} \\

            \includegraphics[width=0.40\linewidth]{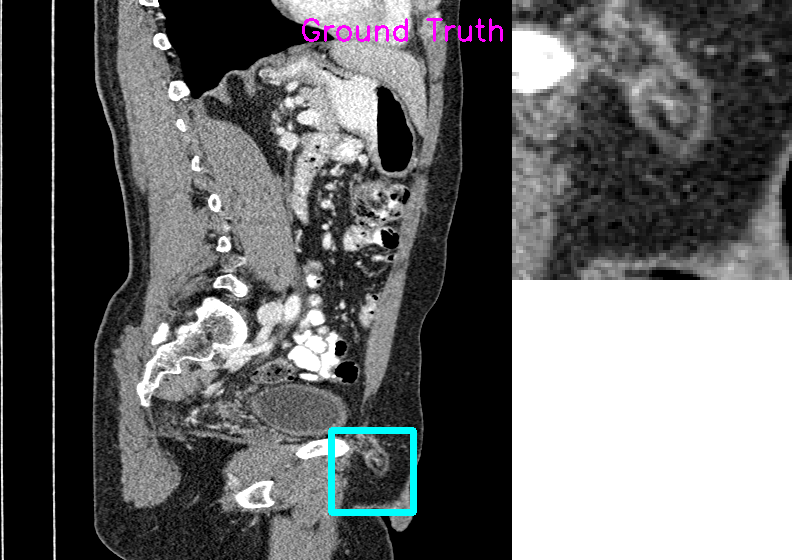}  & \includegraphics[width=0.40\linewidth]{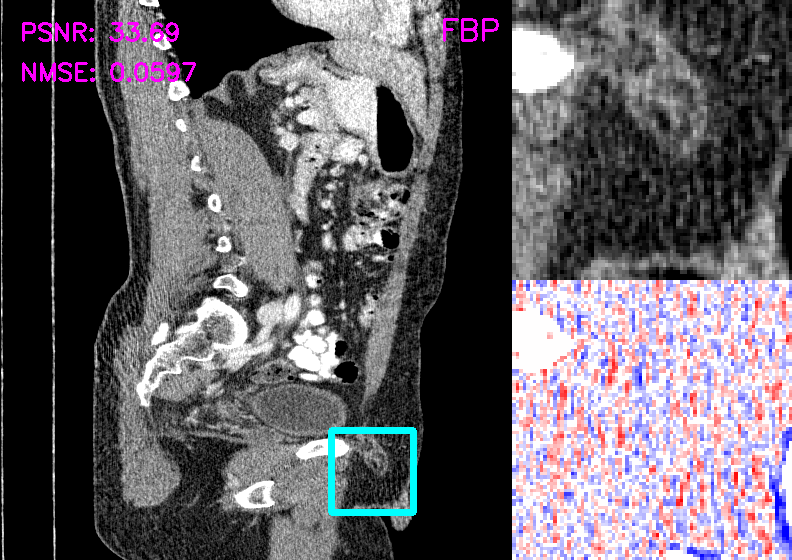}  \\
   
			\includegraphics[width=0.40\linewidth]{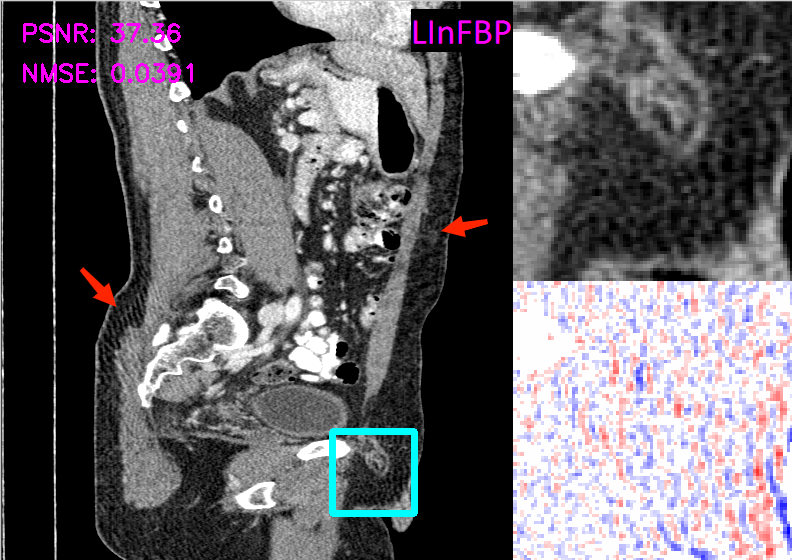}  & \includegraphics[width=0.40\linewidth]{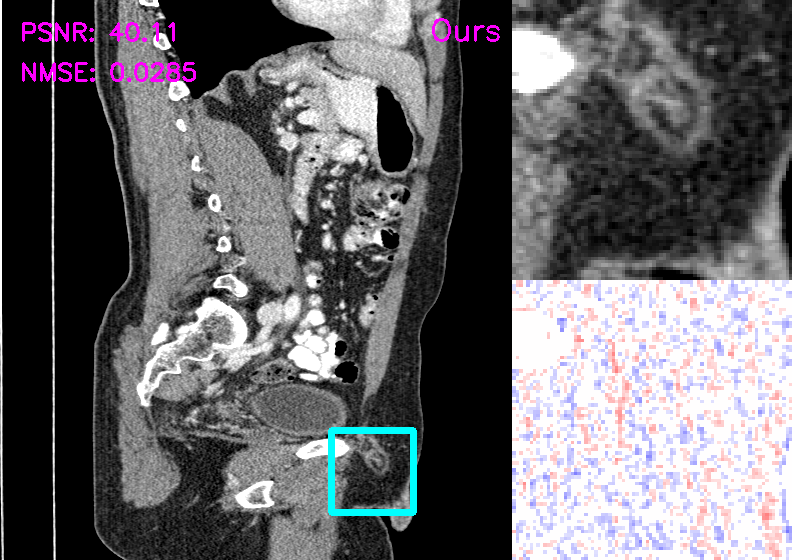} \\

		\end{tabular}
		\caption{Visual comparison of coronal (first two rows) and sagittal (last two rows) reconstructions at quarter-view with normal-dose case. Zoomed-in ROIs and error images are indicated by the cyan boxes and the artifacts in the reconstructions are highlighted using red arrows. The display window is [-160,240] HU.}
		\label{fig:cor}
	\end{center}
\end{figure}}

\subsection{Reconstruction results under more challenging sparse-view cases}

To evaluate the capability of \ourmodel{} for sparser view reconstructions, we assess its reconstruction performance under more sparse-view cases including of 36, 72 and 100 views. The visualizations are shown in Fig.~\ref{fig:sparse}, with the first, medium and last two rows show the three sparse-views respectively. Upon visual observations, some strip artifacts and distortions can be found in images reconstructed by the traditional FBP algorithm. Although these artifacts are mitigated in images reconstructed by the learnable LInFBP method, they still remain noticeable. \ourmodel{} effectively addresses this issue, producing high-quality reconstructions even in the challenging case of 36 views. This demonstrates the effectiveness of our approach for sparse-view CT reconstruction tasks.

\renewcommand{\tabcolsep}{2 pt}{
\begin{figure}[t!]
	\begin{center}
		\begin{tabular}{cccc}
			
			\includegraphics[width=0.23\linewidth]{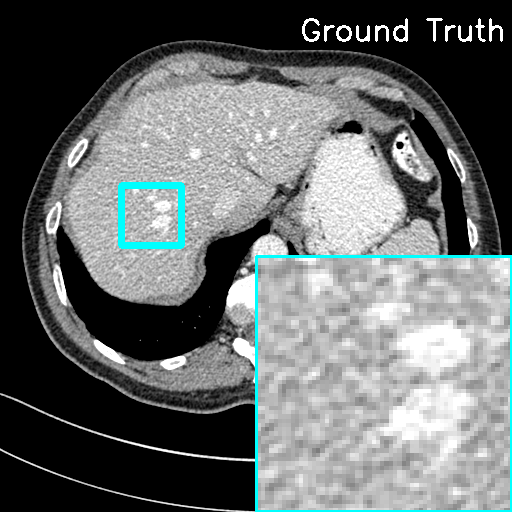}  & \includegraphics[width=0.23\linewidth]{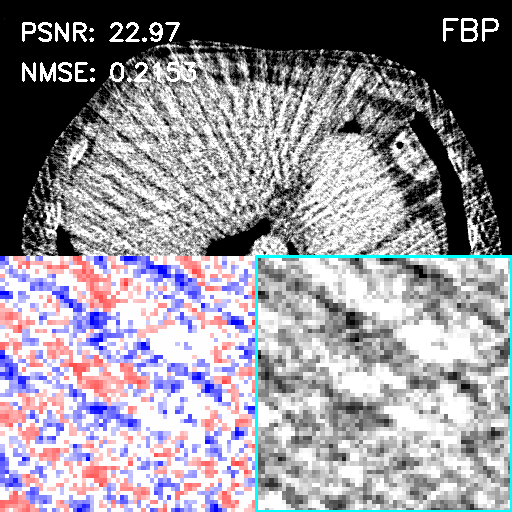}  & \includegraphics[width=0.23\linewidth]{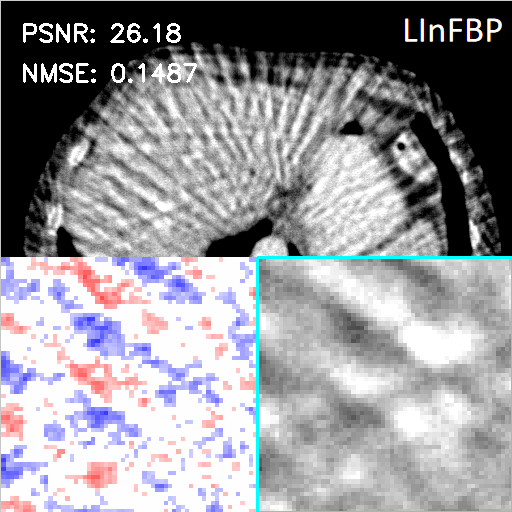}  &  \includegraphics[width=0.23\linewidth]{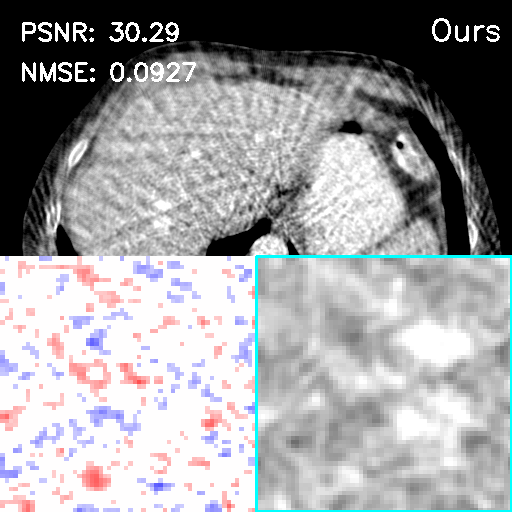} \\
   
			\includegraphics[width=0.23\linewidth]{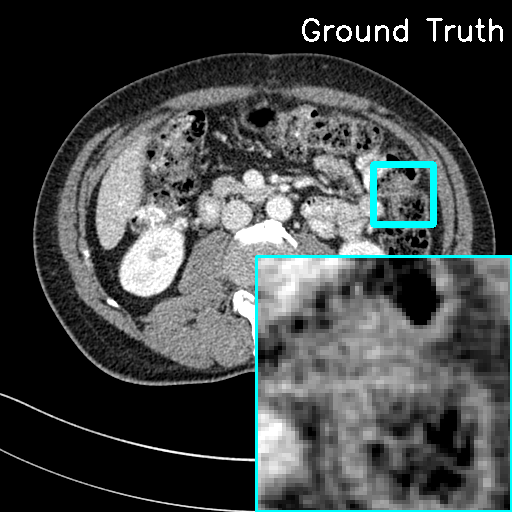}  & \includegraphics[width=0.23\linewidth]{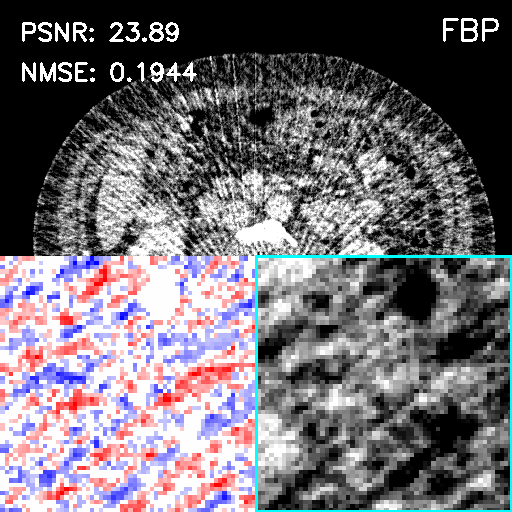}  & \includegraphics[width=0.23\linewidth]{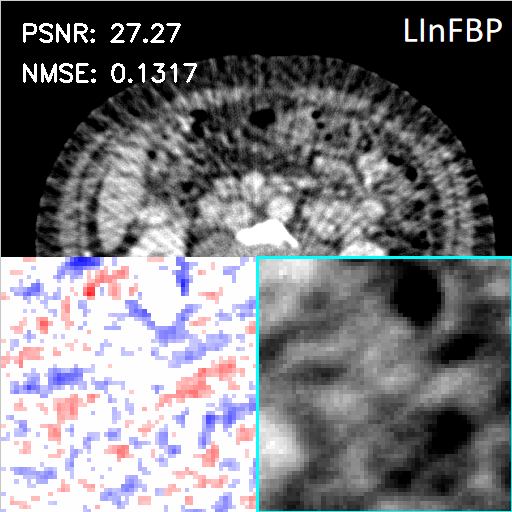}  &  \includegraphics[width=0.23\linewidth]{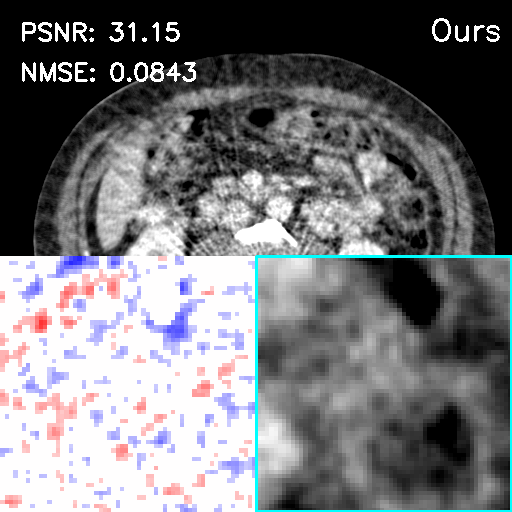} \\

            \includegraphics[width=0.23\linewidth]{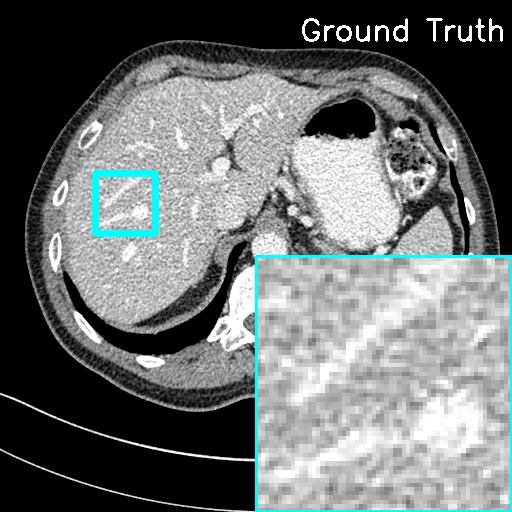}  & \includegraphics[width=0.23\linewidth]{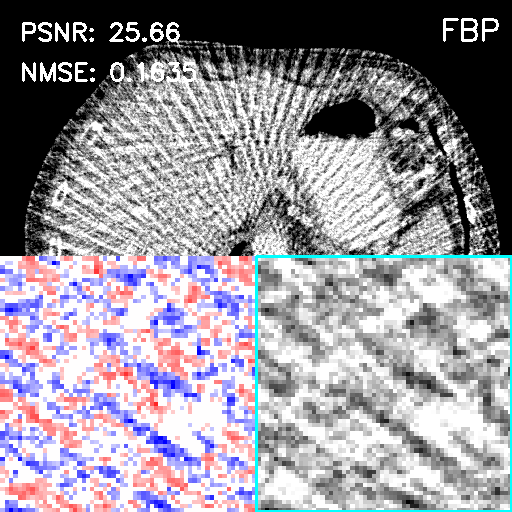}  & \includegraphics[width=0.23\linewidth]{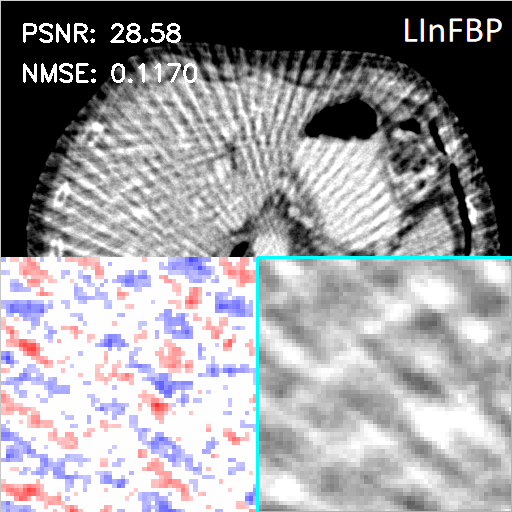}  &  \includegraphics[width=0.23\linewidth]{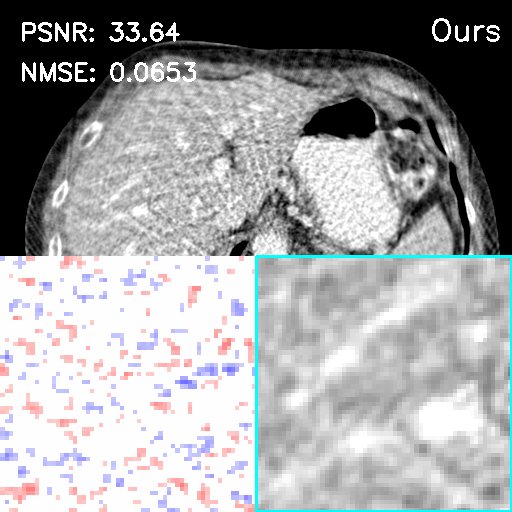} \\
   
			\includegraphics[width=0.23\linewidth]{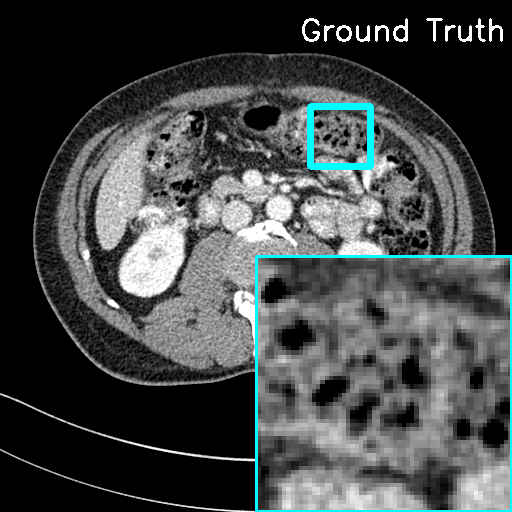}  & \includegraphics[width=0.23\linewidth]{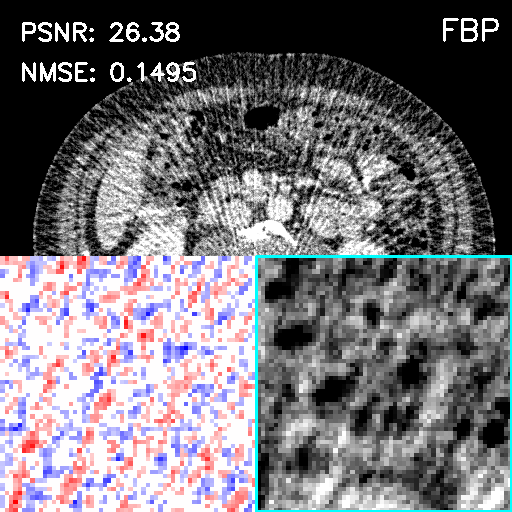}  & \includegraphics[width=0.23\linewidth]{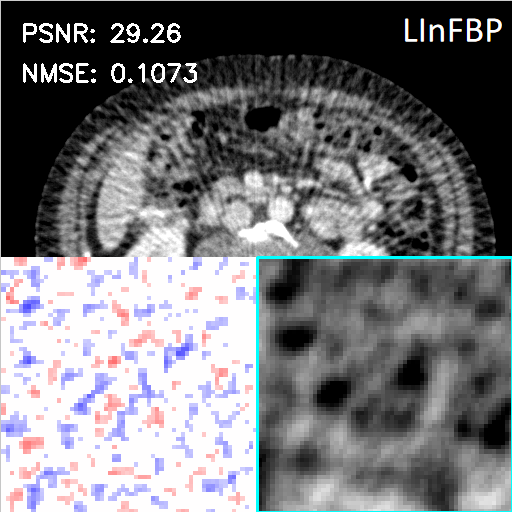}  &  \includegraphics[width=0.23\linewidth]{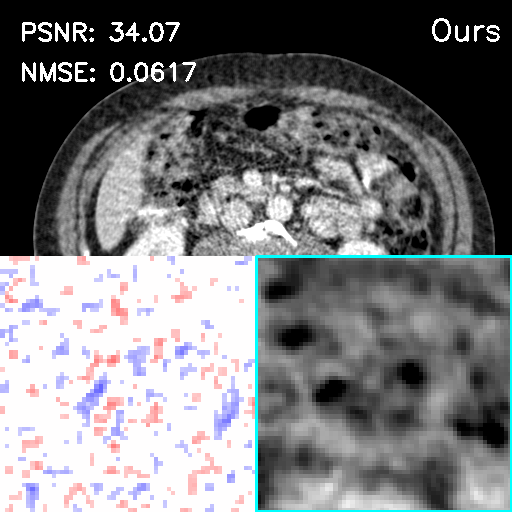} \\

            \includegraphics[width=0.23\linewidth]{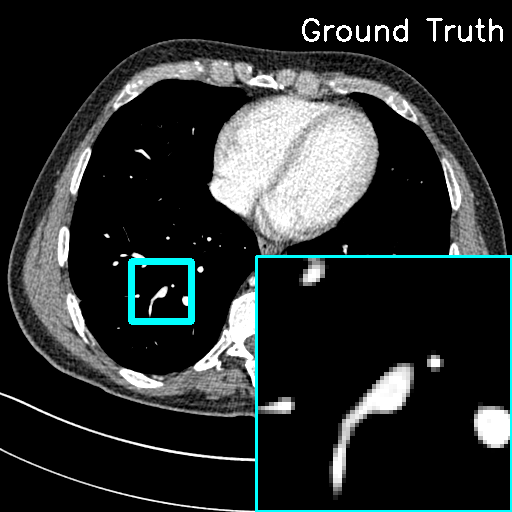}  & \includegraphics[width=0.23\linewidth]{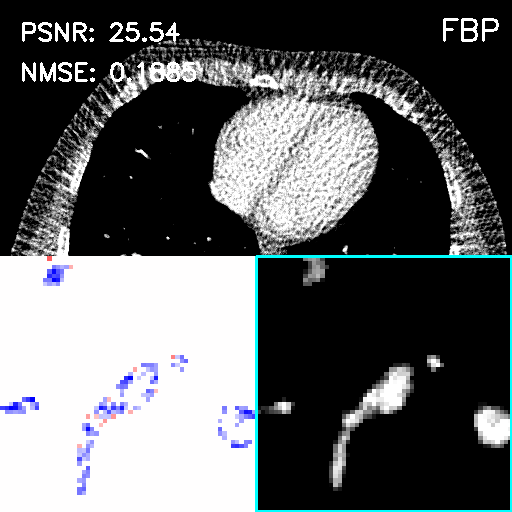}  & \includegraphics[width=0.23\linewidth]{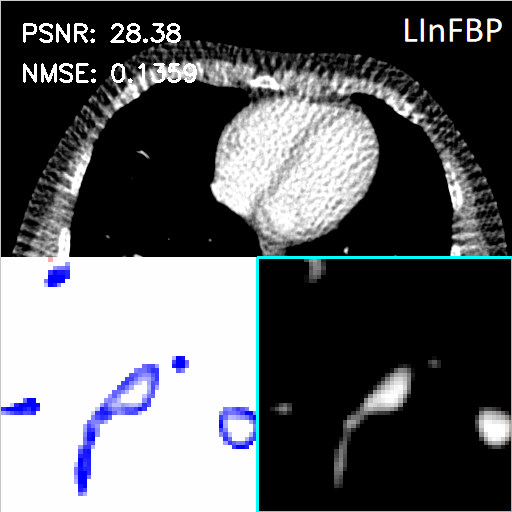}  &  \includegraphics[width=0.23\linewidth]{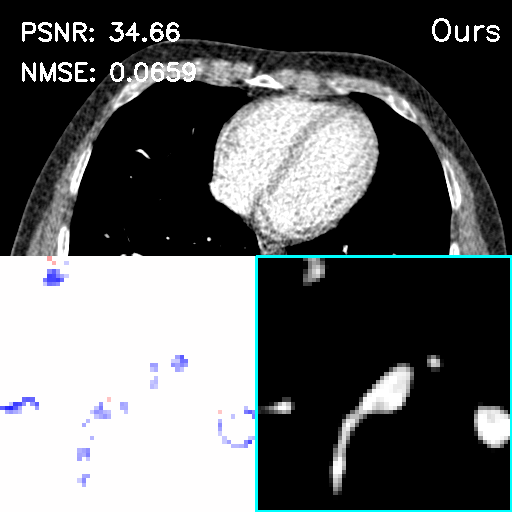} \\

            \includegraphics[width=0.23\linewidth]{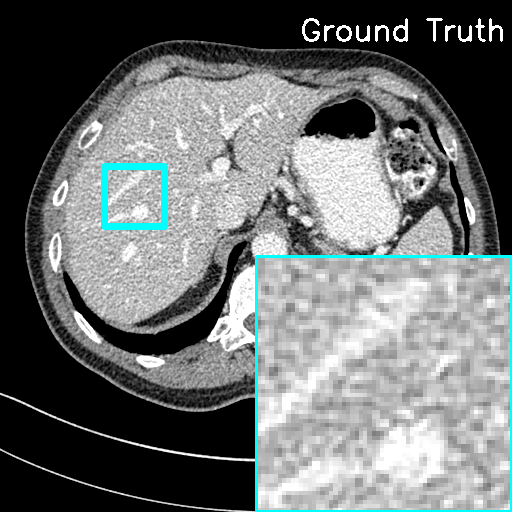}  & \includegraphics[width=0.23\linewidth]{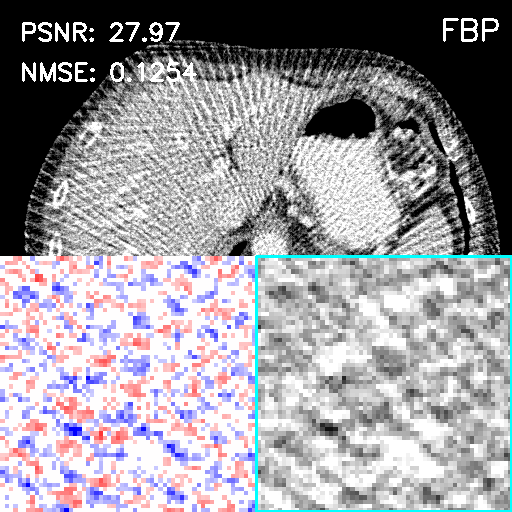}  & \includegraphics[width=0.23\linewidth]{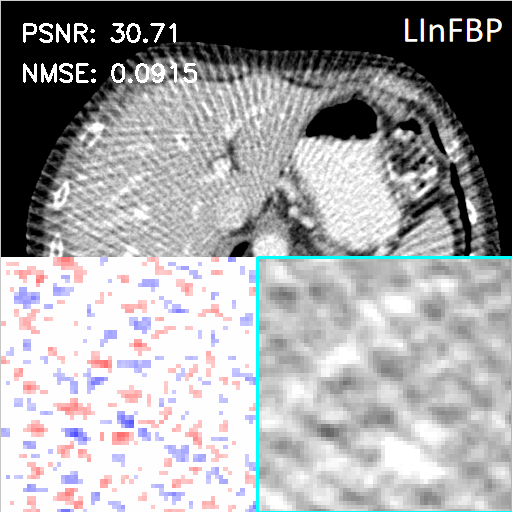}  &  \includegraphics[width=0.23\linewidth]{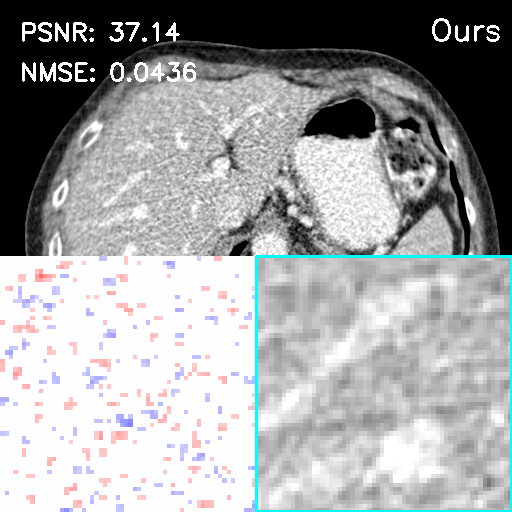} \\

		\end{tabular}
		\caption{Visual comparison of the representative images under more sparse-view conditions, including 72 views (first two rows), 100 views (medium two rows) and 145 views (last two rows). Zoomed-in ROIs and error images are indicated by the cyan boxes and the quantitative assessments are illustrated on the corresponding images. The display window is [-160,240] HU.}
		\label{fig:sparse}
	\end{center}
\end{figure}}

We further evaluate the quantitative results for more sparse-view cases, which results are shown in Table~\ref{tab:sparse_view}. It is observed that under all three challenging sparse-view conditions, \ourmodel{} stands out by effectively restoring the details, as evident from the superior measurement values when compared to traditional FBP and the LInFBP method.

\def\arraystretch{1.1}
\renewcommand{\tabcolsep}{5 pt}{
\begin{table}
\caption{Quantitative measures of the sparse-view data reconstructions with 36, 72 and 100 views under normal dose conditions.}
\label{tab:sparse_view}
\small
\begin{center}
\begin{tabular}{lccc}
\toprule[1pt]
36 views & PSNR & NMSE & FSIM \\
\midrule
 Ne FBP-R & 19.682$\pm$0.94 & 0.3410$\pm$0.044 & 0.6288$\pm$0.021 \\
 Li FBP-R & 20.151$\pm$0.94 & 0.3231$\pm$0.042 & 0.6372$\pm$0.021 \\
 Li FBP-H & 21.102$\pm$0.94 & 0.2896$\pm$0.038 & 0.6684$\pm$0.021 \\
 LInFBP~\cite{lin2025continuous} & 23.379$\pm$0.93 & 0.2227$\pm$0.028 & 0.7642$\pm$0.019 \\
 Deep Interp~\cite{guo2023efficient} & 24.829$\pm$0.85 & 0.1884$\pm$0.023 & 0.7775$\pm$0.021 \\
 \ourmodel{} & 26.637$\pm$0.84 & 0.1528$\pm$0.017 & 0.8695$\pm$0.014 \\
 \midrule
 \midrule
72 views & PSNR & NMSE & FSIM \\
\midrule
 Ne FBP-R & 23.746$\pm$0.88 & 0.2135$\pm$0.027 & 0.7296$\pm$0.021 \\
 Li FBP-R & 24.354$\pm$0.88 & 0.1991$\pm$0.026 & 0.7373$\pm$0.021 \\
 Li FBP-H & 25.462$\pm$0.86 & 0.1753$\pm$0.022 & 0.7656$\pm$0.020 \\
 LInFBP~\cite{lin2025continuous} & 26.998$\pm$0.83 & 0.1468$\pm$0.018 & 0.8259$\pm$0.016 \\
 Deep Interp~\cite{guo2023efficient} & 29.825$\pm$0.91 & 0.1061$\pm$0.014 & 0.9091$\pm$0.015 \\
 \ourmodel{} & 30.949$\pm$0.87 & 0.0931$\pm$0.012 & 0.9146$\pm$0.011 \\
 \midrule
 \midrule
100 views & PSNR & NMSE & FSIM \\
\midrule
 Ne FBP-R & 25.893$\pm$0.89 & 0.1667$\pm$0.021 & 0.7843$\pm$0.021 \\
 Li FBP-R & 26.586$\pm$0.89 & 0.1540$\pm$0.020 & 0.7914$\pm$0.020 \\
 Li FBP-H & 27.709$\pm$0.88 & 0.1353$\pm$0.017 & 0.8164$\pm$0.019 \\
 LInFBP~\cite{lin2025continuous} & 28.721$\pm$0.84 & 0.1203$\pm$0.014 & 0.8554$\pm$0.015 \\
 Deep Interp~\cite{guo2023efficient} & 32.713$\pm$0.98 & 0.0762$\pm$0.011 & 0.9378$\pm$0.011 \\
 \ourmodel{} & 33.798$\pm$0.93 & 0.0671$\pm$0.009 & 0.9480$\pm$0.008 \\
\bottomrule[1pt]
\end{tabular}
\end{center}
\end{table}}

For low-dose conditions, our method continues to demonstrate outstanding reconstruction capabilities. The results for the 100-view low dose case are shown in Figure~\ref{fig:100views}. While the traditional FBP and LInFBP methods exhibit artifacts and noise, our method produces significantly higher quality reconstructions. Table~\ref{tab:100_ld} presents the quantitative results under low dose conditions for three different sparse-views: 72, 100, and 145 views. Our method consistently shows superior reconstruction performance, proving its effectiveness and robustness in sparse-view scenarios.

\renewcommand{\tabcolsep}{2 pt}{
\begin{figure}[t!]
	\begin{center}
		\begin{tabular}{cccc}
			
			\includegraphics[width=0.23\linewidth]{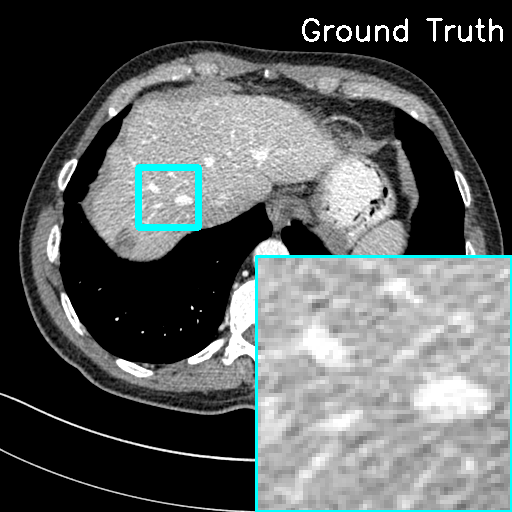}  & \includegraphics[width=0.23\linewidth]{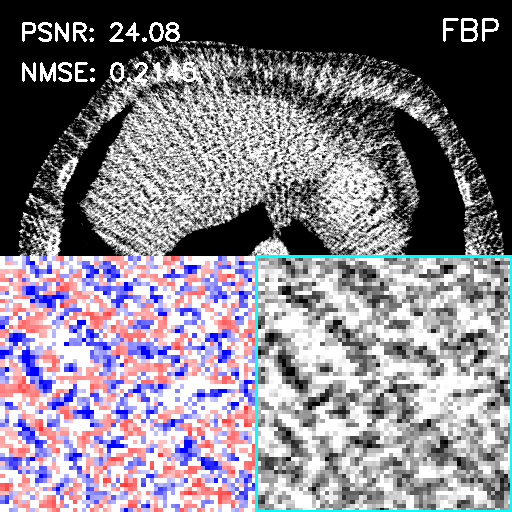}  & \includegraphics[width=0.23\linewidth]{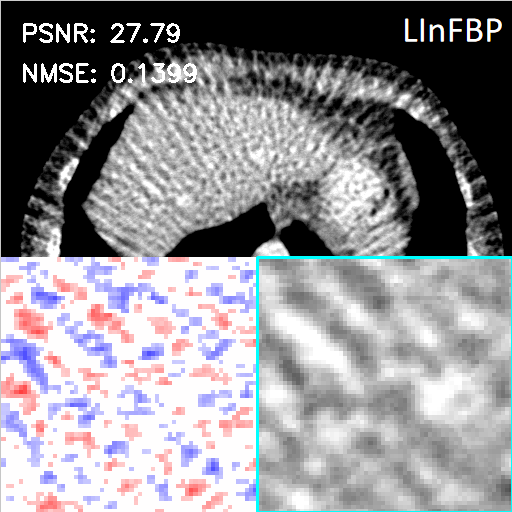}  &  \includegraphics[width=0.23\linewidth]{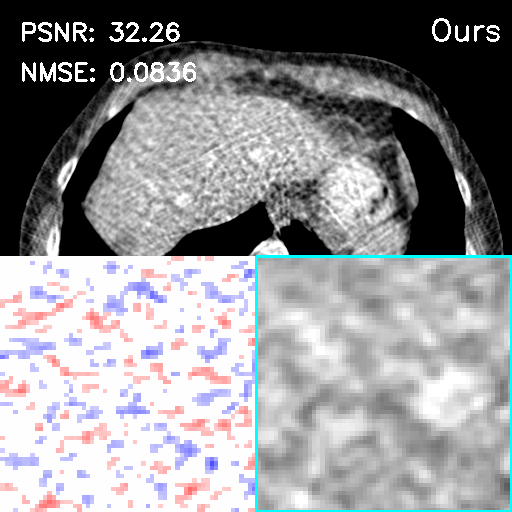} \\
   
			\includegraphics[width=0.23\linewidth]{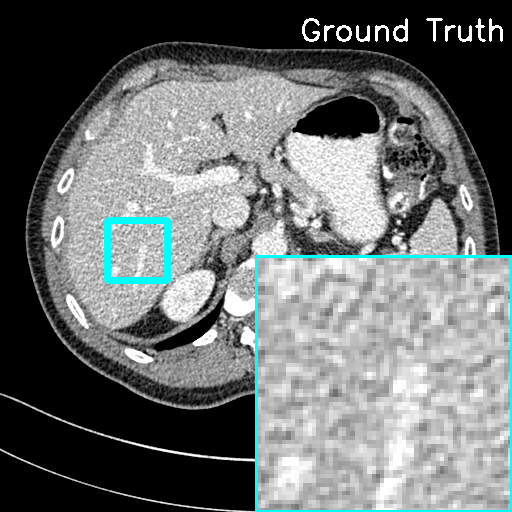}  & \includegraphics[width=0.23\linewidth]{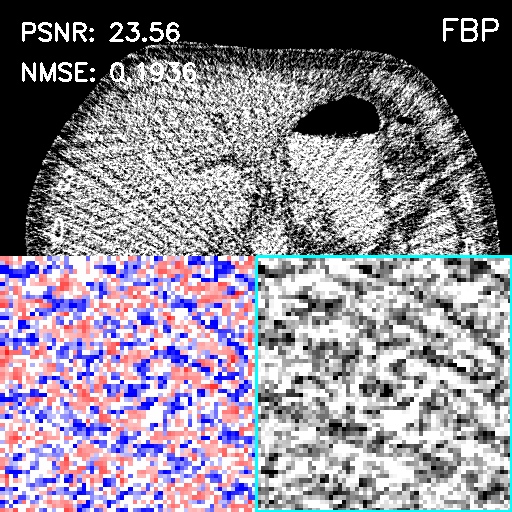}  & \includegraphics[width=0.23\linewidth]{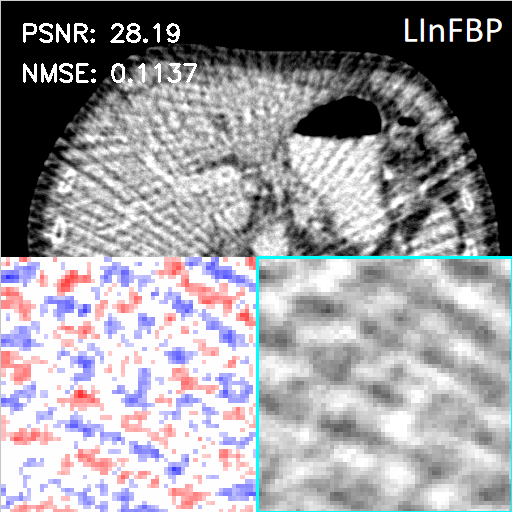}  &  \includegraphics[width=0.23\linewidth]{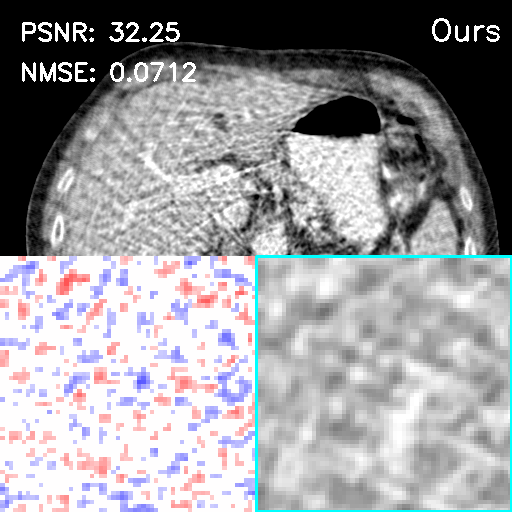} \\

            \includegraphics[width=0.23\linewidth]{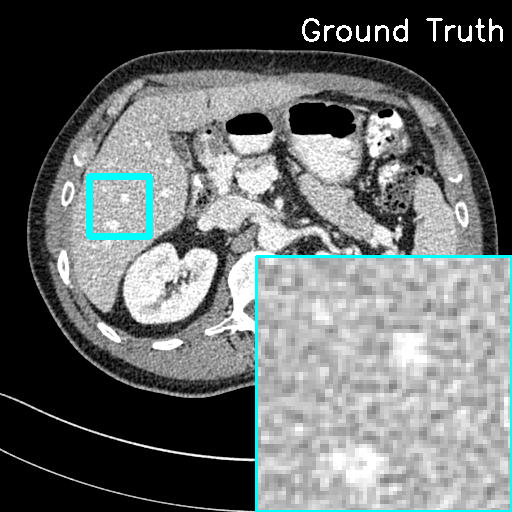}  & \includegraphics[width=0.23\linewidth]{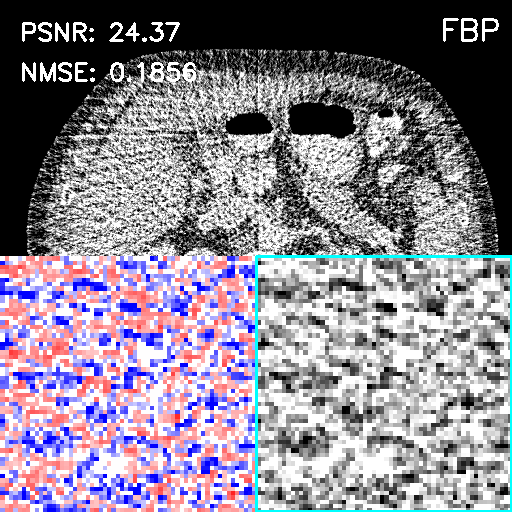}  & \includegraphics[width=0.23\linewidth]{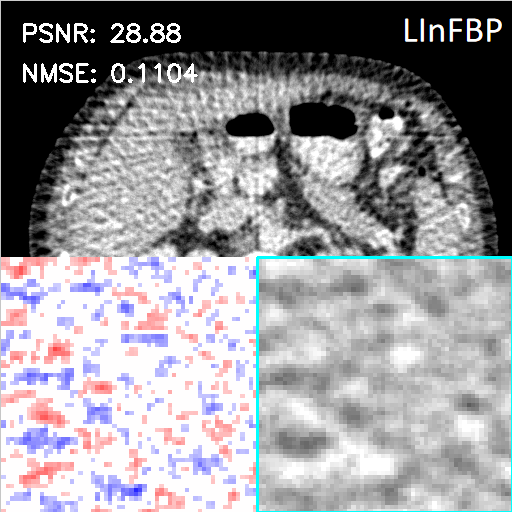}  &  \includegraphics[width=0.23\linewidth]{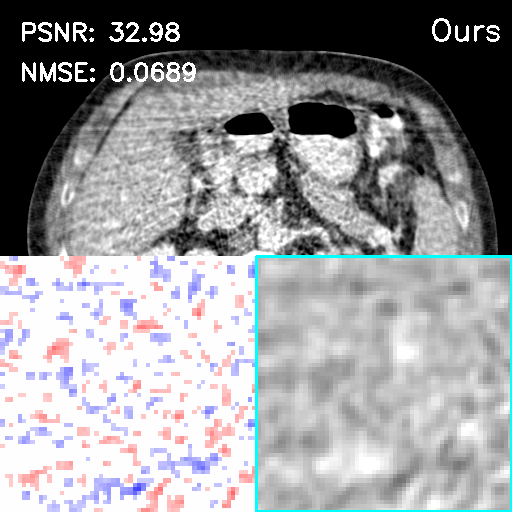} \\

		\end{tabular}
		\caption{Visual comparison of the representative images under 100 sparse-view with low-dose condition. Zoomed-in ROIs and error images are indicated by the cyan boxes and the quantitative assessments are illustrated on the corresponding images. The display window is [-160,240] HU.}
		\label{fig:100views}
	\end{center}
\end{figure}}

\def\arraystretch{1.1}
\renewcommand{\tabcolsep}{6 pt}{
\begin{table}
\caption{Quantitative measures of the sparse-view data reconstructions with 36, 72, and 100 views under low dose conditions.}
\label{tab:100_ld}
\small
\begin{center}
\begin{tabular}{lccc}
\toprule[1pt]
ld 36 views & PSNR & NMSE & FSIM \\
\midrule
 Ne FBP-R & 18.772$\pm$0.90 & 0.3777$\pm$0.040 & 0.5992$\pm$0.018 \\
 Li FBP-R & 19.502$\pm$0.91 & 0.3475$\pm$0.039 & 0.6112$\pm$0.018 \\
 Li FBP-H & 20.855$\pm$0.92 & 0.2977$\pm$0.037 & 0.6499$\pm$0.019 \\
 LInFBP & 23.223$\pm$0.94 & 0.2267$\pm$0.028 & 0.7564$\pm$0.018 \\
 \ourmodel{} & 26.419$\pm$0.84 & 0.1567$\pm$0.018 & 0.8654$\pm$0.014 \\
 \midrule
 \midrule
ld 72 views & PSNR & NMSE & FSIM \\
\midrule
 Ne FBP-R & 22.551$\pm$0.85 & 0.2443$\pm$0.024 & 0.6981$\pm$0.017 \\
 Li FBP-R & 23.453$\pm$0.84 & 0.2203$\pm$0.023 & 0.7092$\pm$0.017 \\
 Li FBP-H & 25.064$\pm$0.83 & 0.1832$\pm$0.021 & 0.7454$\pm$0.017 \\
 LInFBP & 26.837$\pm$0.83 & 0.1495$\pm$0.018 & 0.8175$\pm$0.016 \\
 \ourmodel{} & 30.844$\pm$0.88 & 0.0942$\pm$0.011 & 0.9131$\pm$0.011 \\
 \midrule
 \midrule
ld 100 views & PSNR & NMSE & FSIM \\
\midrule
 Ne FBP-R & 24.458$\pm$0.86 & 0.1960$\pm$0.018 & 0.7508$\pm$0.018 \\
 Li FBP-R & 25.464$\pm$0.85 & 0.1747$\pm$0.017 & 0.7614$\pm$0.017 \\
 Li FBP-H & 27.181$\pm$0.84 & 0.1435$\pm$0.016 & 0.7950$\pm$0.017 \\
 LInFBP & 28.506$\pm$0.84 & 0.1233$\pm$0.014 & 0.8478$\pm$0.015 \\
 \ourmodel{} & 32.977$\pm$0.88 & 0.0737$\pm$0.009 & 0.9396$\pm$0.008 \\
\bottomrule[1pt]
\end{tabular}
\end{center}
\end{table}}

\subsection{Combination with State-of-the-art Methods}

In this section, we evaluate the performance of our proposed method, \ourmodel{}, in combination with state-of-the-art methods for CT image reconstruction to validate its `plug-and-play' capability. Specifically, we integrate our approach with three methods, iRadonMap~\cite{he2020radon}, DICDNet~\cite{wang2021dicdnet} and REDCNN~\cite{chen2017low}, under the sparse-view data reconstructions with 100 and 146 views. Specifically, we replace the sinusoidal backprojection layer in iRadonMap with our sparse continuous backprojection (\ourmodel{}) module. Similarly, we replace the traditional FBP module of DICDNet and REDCNN with \ourmodel{}. The overall quantitative results are presented in Table~\ref{tab:combination}. As evident from the measurements, our method consistently improves the performance of each model when combined with it. This confirms that \ourmodel{} effectively enhances the accuracy of the sparse-view radon transform, thereby improving the reconstruction ability of existing methods.

For clearer comparisons, we further present the qualitative reconstruction performance of iRadonMap, DICDNet, and REDCNN combined with \ourmodel{} against their combinations with FBP and LInFBP under 100 and 146 views. The visualizations are shown in Fig.~\ref{fig:sota100} and Fig.~\ref{fig:sota146}. Visual inspection indicates that the state-of-the-art models combined with \ourmodel{} achieve better reconstruction accuracy than when combined with FBP and LInFBP. The residual images further demonstrate that \ourmodel{} results in higher similarity and spatial resolution compared to the ground truth.

\def\arraystretch{1.1}
\renewcommand{\tabcolsep}{10 pt}{
\begin{table}
\caption{Quantitative comparison of the combination with state-of-the-art methods under the sparse-view scanning condition with 100 and 146 views.}
\label{tab:combination}
\small
\begin{center}
\begin{tabular}{lccc}
\toprule[1pt]
100 & PSNR & NMSE & FSIM \\
\midrule
 iRadonMap + FBP & 38.159 & 0.0407 & 0.9724 \\
 iRadonMap + LInFBP & 38.455 & 0.0393 & 0.9712  \\
 iRadonMap + \ourmodel{} & 39.654 & 0.0342 & 0.9773 \\
 DICDNet + FBP & 37.221 & 0.0454 & 0.9623 \\
 DICDNet + LInFBP & 37.813 & 0.0423 & 0.9674 \\
 DICDNet + \ourmodel{} & 38.763 & 0.0379 & 0.9717 \\
 REDCNN + FBP & 37.641 & 0.0431 & 0.9702 \\
 REDCNN + LInFBP & 38.120 & 0.0408 & 0.9713 \\
 REDCNN + \ourmodel{} & 39.075 & 0.0365 & 0.9756 \\
 \midrule
 \midrule
 146 & PSNR & NMSE & FSIM \\
\midrule
 iRadonMap + FBP & 39.672 & 0.0341 & 0.9796 \\
 iRadonMap + LInFBP & 40.842 & 0.0336 & 0.9796 \\
 iRadonMap + \ourmodel{} & 41.354 & 0.0281 & 0.9846 \\
 DICDNet + FBP & 38.894 & 0.0374 & 0.9733 \\
 DICDNet + LInFBP & 39.519 & 0.0347 & 0.9759 \\
 DICDNet + \ourmodel{} & 40.690 & 0.0303 & 0.9813 \\
 REDCNN + FBP & 39.382 & 0.0353 & 0.9797 \\
 REDCNN + LInFBP & 40.155 & 0.0322 & 0.9809 \\
 REDCNN + \ourmodel{} & 41.044 & 0.0291 & 0.9836 \\
\bottomrule[1pt]
\end{tabular}
\end{center}
\end{table}}

\renewcommand{\tabcolsep}{2 pt}{
\begin{figure}[t!]
	\begin{center}
		\begin{tabular}{cccc}
			
			\includegraphics[width=0.23\linewidth]{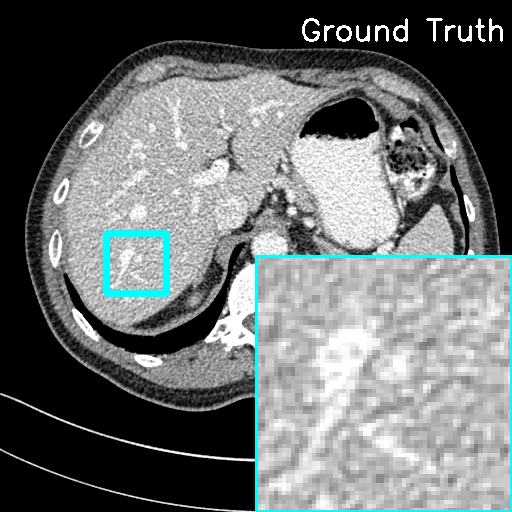}  & \includegraphics[width=0.23\linewidth]{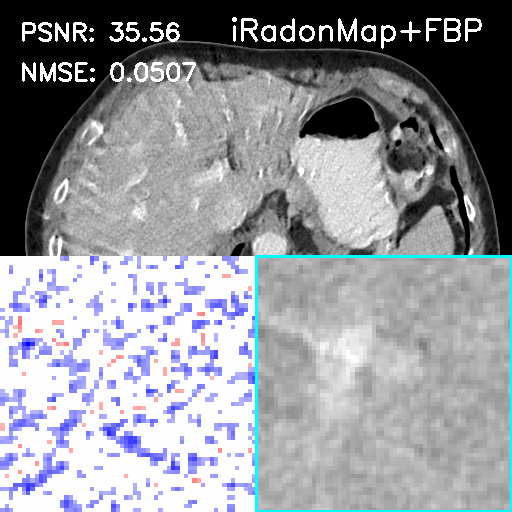}  & \includegraphics[width=0.23\linewidth]{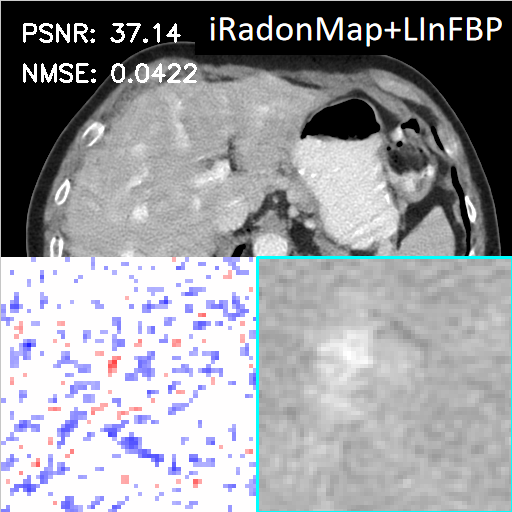}  & \includegraphics[width=0.23\linewidth]{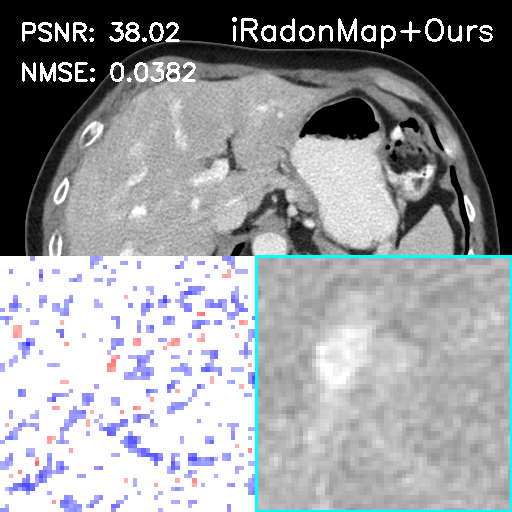} \\
			 & \includegraphics[width=0.23\linewidth]{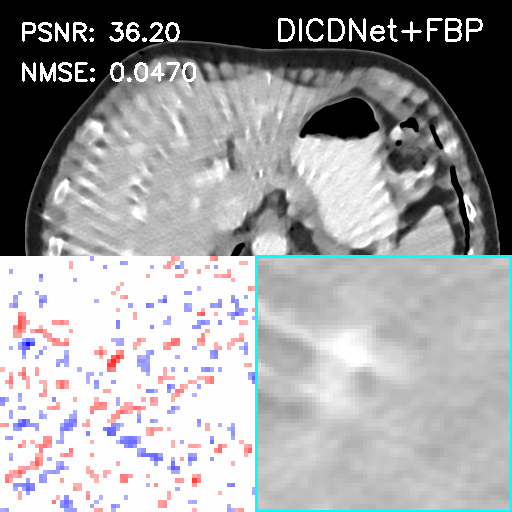} &  \includegraphics[width=0.23\linewidth]{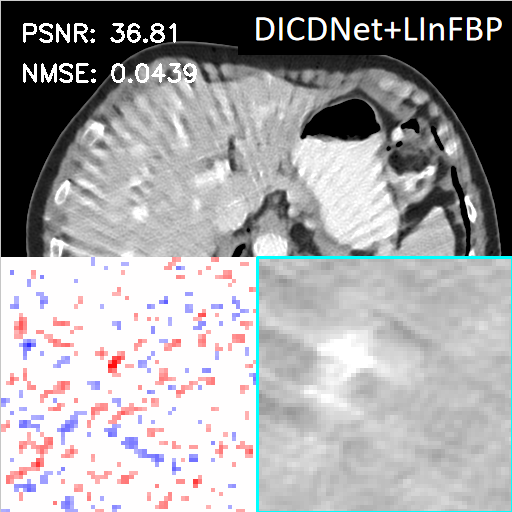} & \includegraphics[width=0.23\linewidth]{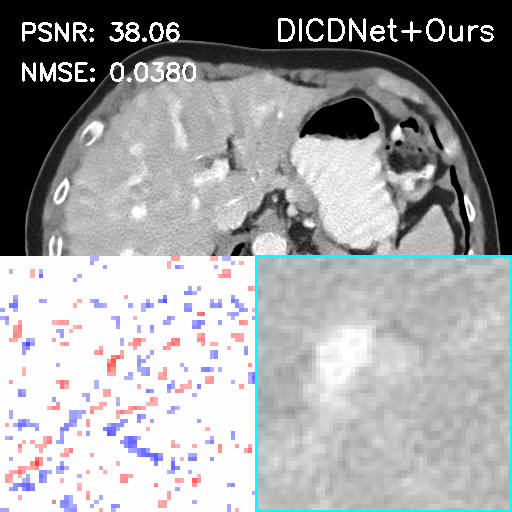} \\
			& \includegraphics[width=0.23\linewidth]{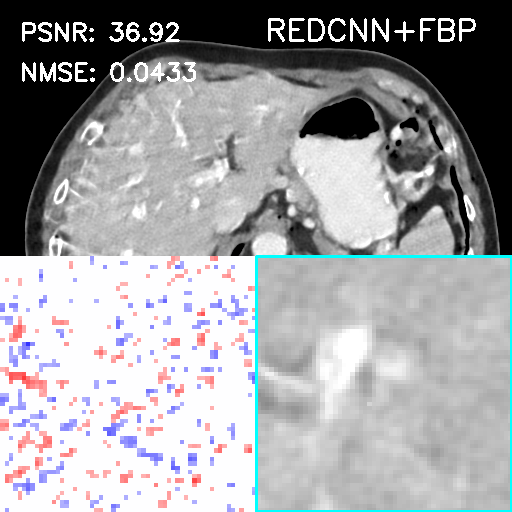} &  \includegraphics[width=0.23\linewidth]{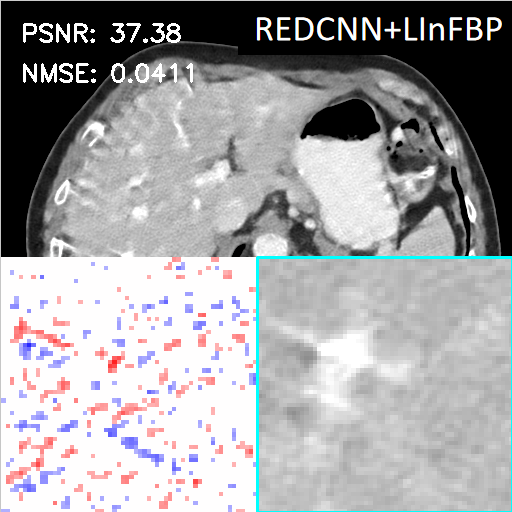} & \includegraphics[width=0.23\linewidth]{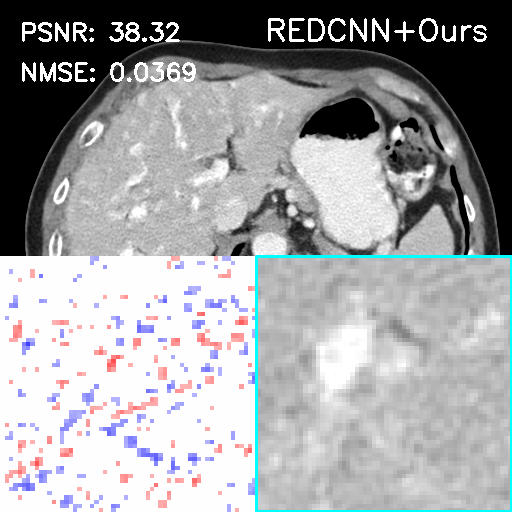} \\

		\end{tabular}
		\caption{Reconstruction performances of combining with SoTAs under 100 views. The first, second and third row present the reconstruction results of iRadonMap~\cite{he2020radon}, DICDNet~\cite{wang2021dicdnet} and REDCNN~\cite{chen2017low} respectively. Zoom-in ROIs and the corresponding error images for closer examination are included in the lower right and left corners respectively. The display window is [-160,240] HU.}
		\label{fig:sota100}
	\end{center}
\end{figure}}

\renewcommand{\tabcolsep}{2 pt}{
\begin{figure}[t!]
	\begin{center}
		\begin{tabular}{cccc}
			
			\includegraphics[width=0.23\linewidth]{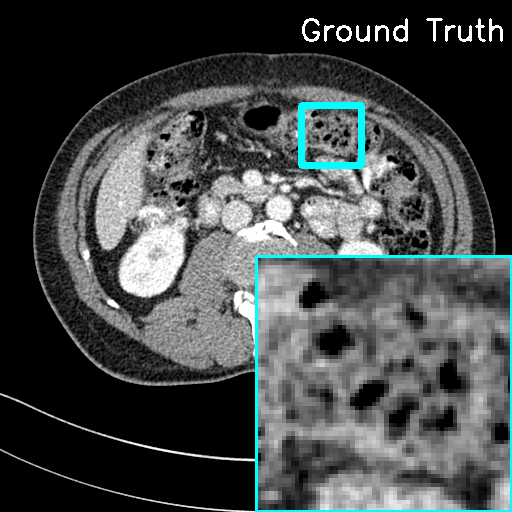}  & \includegraphics[width=0.23\linewidth]{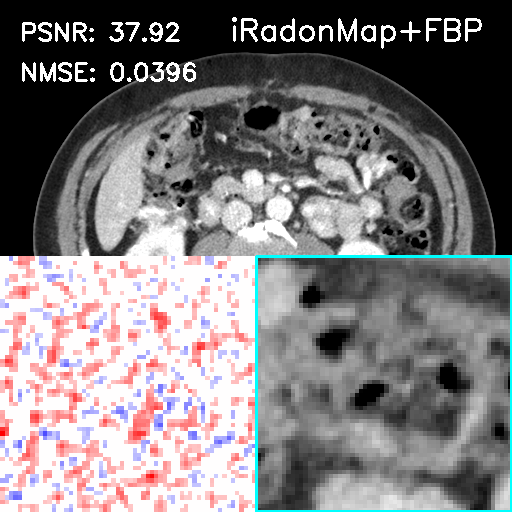}  & \includegraphics[width=0.23\linewidth]{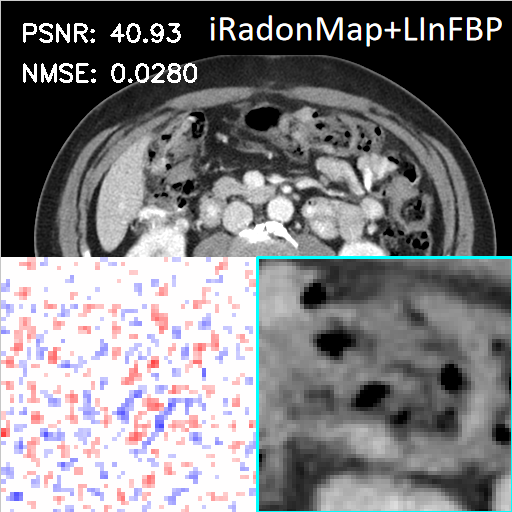}  & \includegraphics[width=0.23\linewidth]{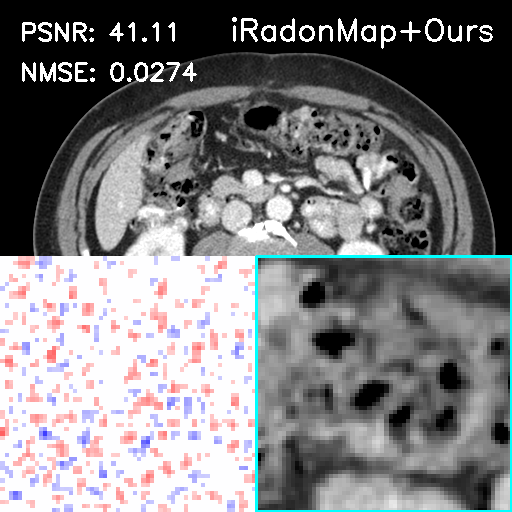} \\
			 & \includegraphics[width=0.23\linewidth]{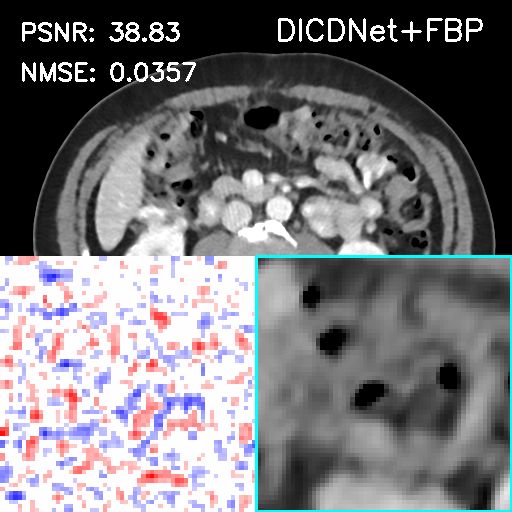} &  \includegraphics[width=0.23\linewidth]{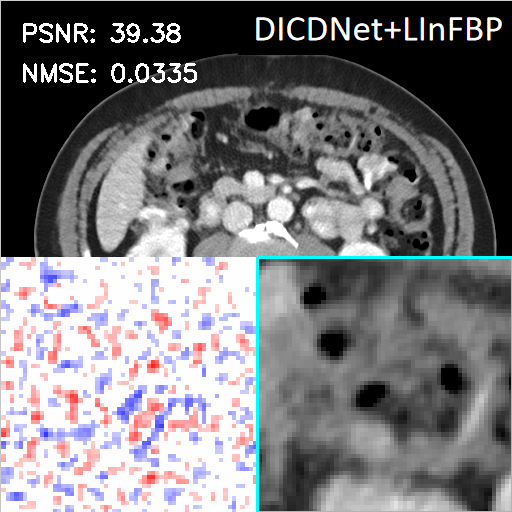} & \includegraphics[width=0.23\linewidth]{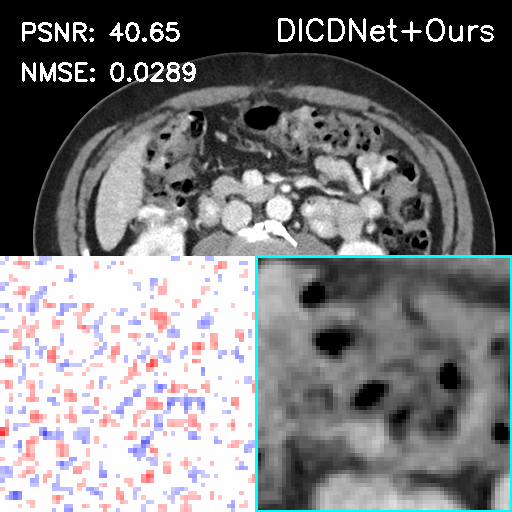} \\
			& \includegraphics[width=0.23\linewidth]{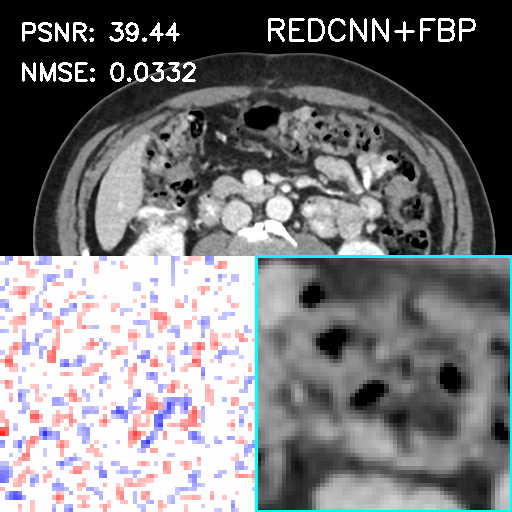} &  \includegraphics[width=0.23\linewidth]{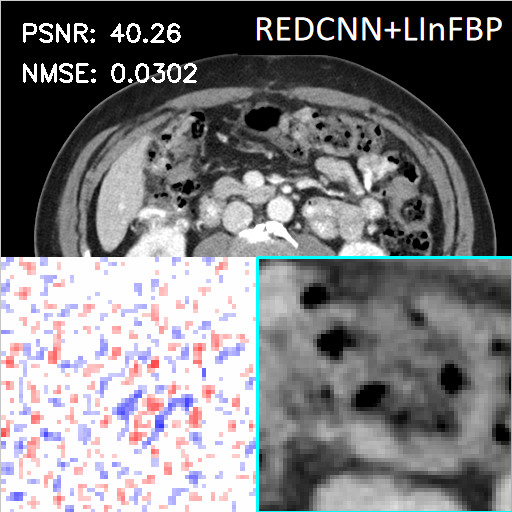} & \includegraphics[width=0.23\linewidth]{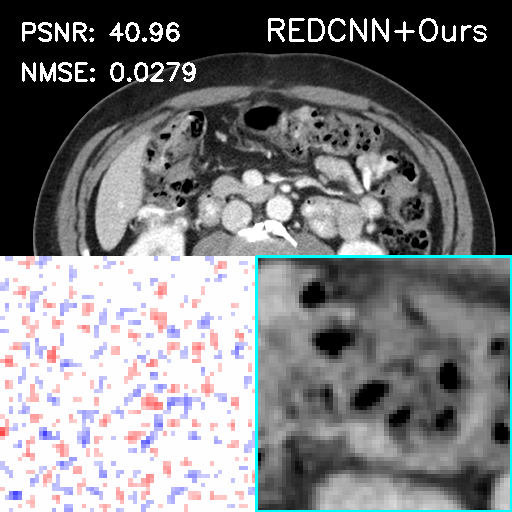} \\

		\end{tabular}
		\caption{Reconstruction performances of combining with SoTAs under 146 views. The display window is [-160,240] HU.}
		\label{fig:sota146}
	\end{center}
\end{figure}}

\subsection{Results on LoDoPaB dataset}\label{sec:lodo}

We further evaluate our method on other dataset, \textit{i.e.,} LoDoPaB-CT~\cite{leuschner2021lodopab}, with a different geometrical parameter set. The LoDoPaB-CT dataset, derived from LIDC / IDRI scans, includes more than 40,000 human chest CT images. We used the standard dataset split, which comprises 35,820 training pairs, 3,522 validation pairs, and 3,553 test pairs. The geometrical parameters for sparse-view projection include the source-to-detector distance of 988 mm, source-to-isocenter distance of 560 mm, detector bin number of 612 with bin width of 1.05 mm, projection view number of 100 and 270, the image pixel number 362 $\times$ 362 with spacing of 0.6836 $\times$ 0.6836 mm$^2$.

\def\arraystretch{1.1}
\renewcommand{\tabcolsep}{6 pt}{
\begin{table}
\caption{Quantitative measures of reconstructions with quarter-view and sparser-view cases in LoDoPaB-CT dataset.}
\label{tab:lodo}
\small
\begin{center}
\begin{tabular}{lccc}
\toprule[1pt]
270 views & PSNR & NMSE & FSIM \\
\midrule
 Ne FBP-R & 31.253$\pm$3.43 & 0.0952$\pm$0.040 & 0.9191$\pm$0.032 \\
 Li FBP-R & 33.914$\pm$3.40 & 0.0702$\pm$0.030 & 0.9385$\pm$0.022 \\
 Li FBP-H & 35.084$\pm$3.85 & 0.0633$\pm$0.033 & 0.9419$\pm$0.034 \\
 LInFBP & 35.918$\pm$3.82 & 0.0575$\pm$0.029 & 0.9473$\pm$0.023 \\
 \ourmodel{} & 38.796$\pm$4.86 & 0.0442$\pm$0.031 & 0.9657$\pm$0.026 \\
 \midrule
 \midrule
 100 views & PSNR & NMSE & FSIM \\
\midrule
 Ne FBP-R & 26.192$\pm$3.16 & 0.1713$\pm$0.071 & 0.7951$\pm$0.042 \\
 Li FBP-R & 27.222$\pm$2.69 & 0.1491$\pm$0.049 & 0.8226$\pm$0.035 \\
 Li FBP-H & 28.471$\pm$2.36 & 0.1276$\pm$0.035 & 0.8646$\pm$0.030 \\
 LInFBP & 29.148$\pm$2.42 & 0.1181$\pm$0.0334 & 0.8895$\pm$0.029 \\
 \ourmodel{} & 31.738$\pm$2.98 & 0.0899$\pm$0.0342 & 0.9154$\pm$0.033 \\
\bottomrule[1pt]
\end{tabular}
\end{center}
\end{table}}

Figure~\ref{fig:lodo} presents three reconstruction cases from the LoDoPaB-CT dataset under quarter-view conditions, with zoomed-in images for closer examination on the right. Visual inspection reveals that images reconstructed by the FBP algorithm contain artifacts and distortions, whereas our method generates finer results. Table~\ref{tab:lodo} lists the quantitative measurements of reconstructions for all test samples in LoDoPaB-CT, demonstrating the promising performance of our proposed \ourmodel{}. These results are consistent with the visual observations. Notably, under both quarter-view and sparser-view conditions, our method achieves significant accuracy gains compared to the traditional FBP and recent LInFBP methods.

\renewcommand{\tabcolsep}{2 pt}{
\begin{figure}[t!]
	\begin{center}
		\begin{tabular}{cccc}
			
			\includegraphics[width=0.23\linewidth]{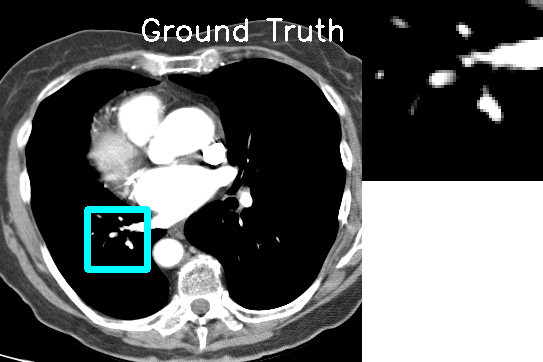}  & \includegraphics[width=0.23\linewidth]{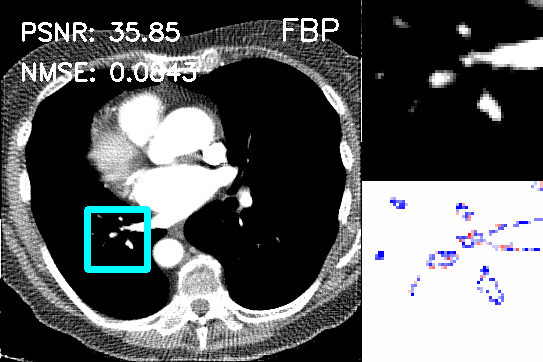}  & \includegraphics[width=0.23\linewidth]{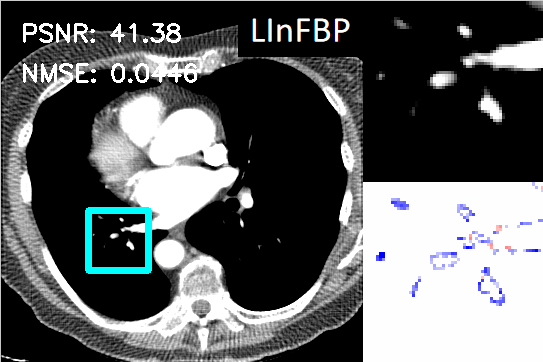}  & \includegraphics[width=0.23\linewidth]{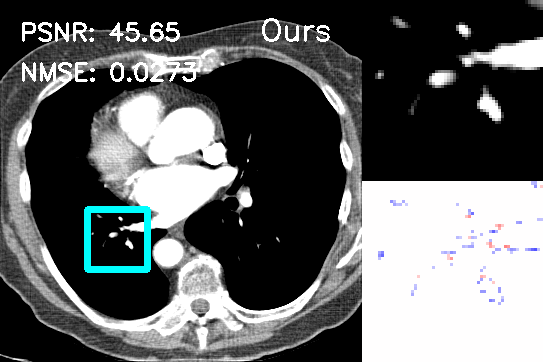} \\
            \includegraphics[width=0.23\linewidth]{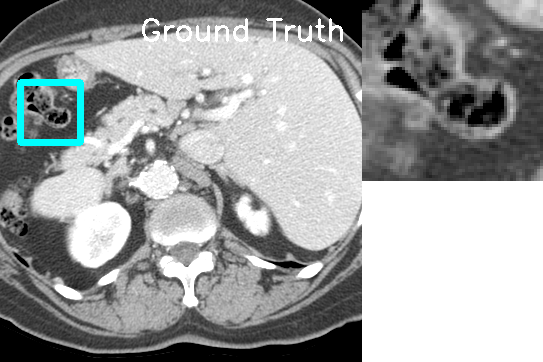}  & \includegraphics[width=0.23\linewidth]{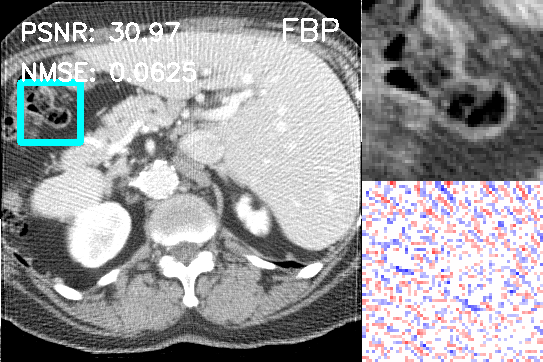}  & \includegraphics[width=0.23\linewidth]{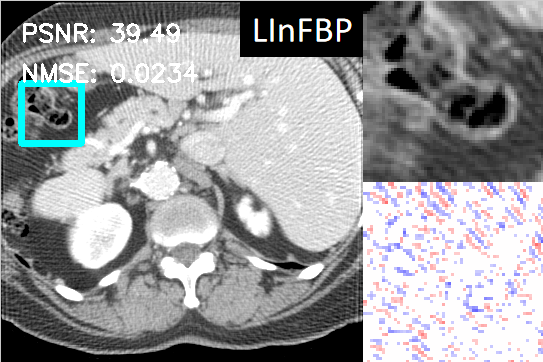}  & \includegraphics[width=0.23\linewidth]{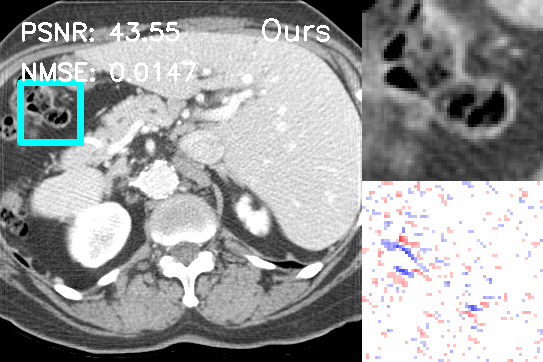} \\
		\includegraphics[width=0.23\linewidth]{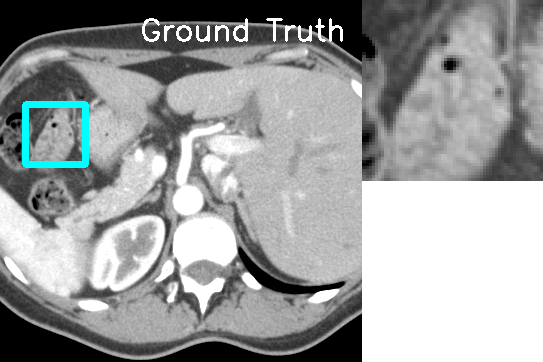}  & \includegraphics[width=0.23\linewidth]{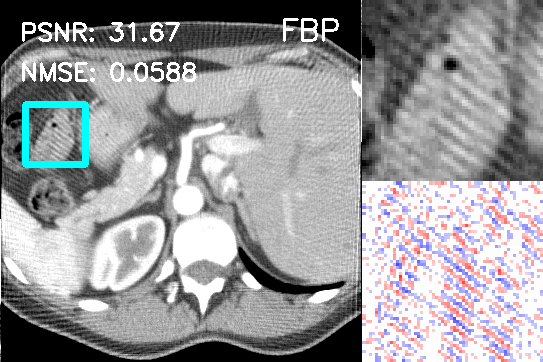}  & \includegraphics[width=0.23\linewidth]{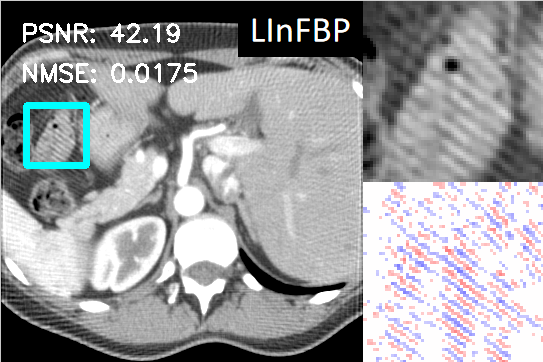}  & \includegraphics[width=0.23\linewidth]{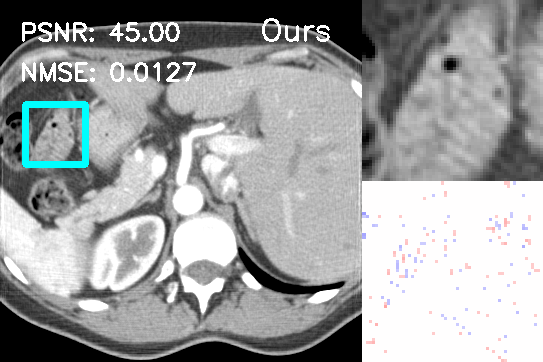} \\
			
		\end{tabular}
		\caption{Reconstruction performances in LoDoPaB-CT dataset under 270 views. The display window is [-160,240] HU.}
		\label{fig:lodo}
	\end{center}
\end{figure}}

\subsection{Generalization capability of the proposed \ourmodel{}}\label{sec:generation}

1) Cross-domain results: In this section, we evaluate the reconstruction performance and generalization capability of \ourmodel{} on cross-domain scenarios, where the CT image sources differ between the training and testing datasets. Specifically, in this study, the Spectral CT dataset~\cite{zeng2020full} is used as the testing set. The qualitative reconstruction performances are shown in Fig~\ref{fig:generalization}. It can be seen that the proposed \ourmodel{} achieve higher fidelity reconstructions with clear tissue depiction, effectively preserving lesion details. The quantitative results are also shown in Table~\ref{tab:different}, which align with the visual inspection findings. Our method consistently achieves high CT reconstruction accuracy, demonstrating its strong generalization capability to be directly applied to CT data from different domains without the need for retraining.

\renewcommand{\tabcolsep}{2 pt}{
\begin{figure}[t!]
	\begin{center}
		\begin{tabular}{cccc}
			
			\includegraphics[width=0.23\linewidth]{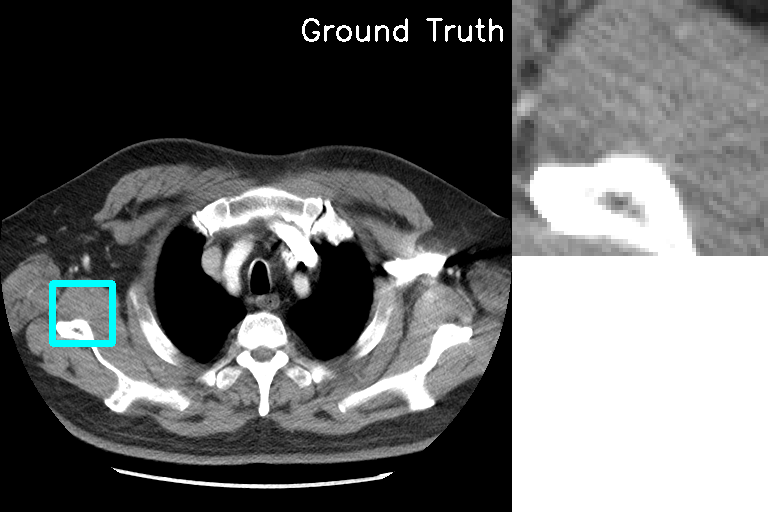}  & \includegraphics[width=0.23\linewidth]{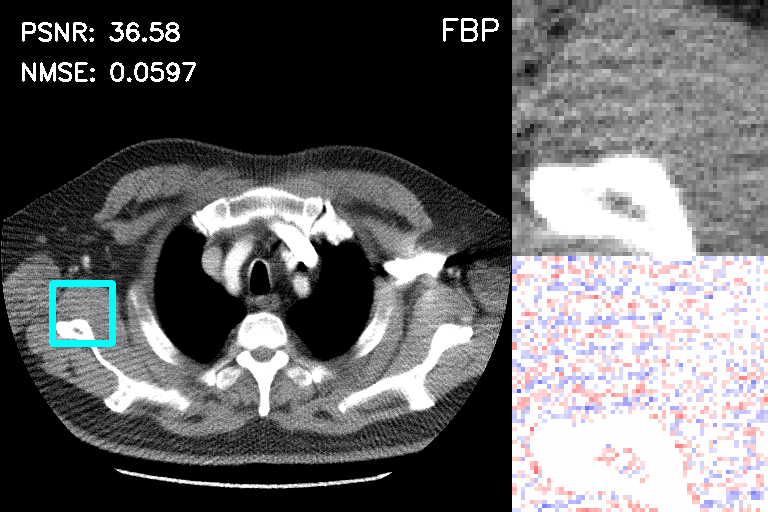}  & \includegraphics[width=0.23\linewidth]{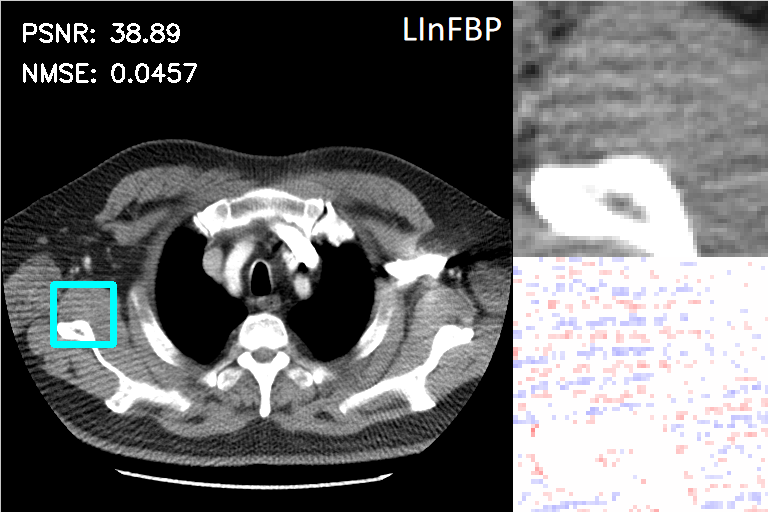}  & \includegraphics[width=0.23\linewidth]{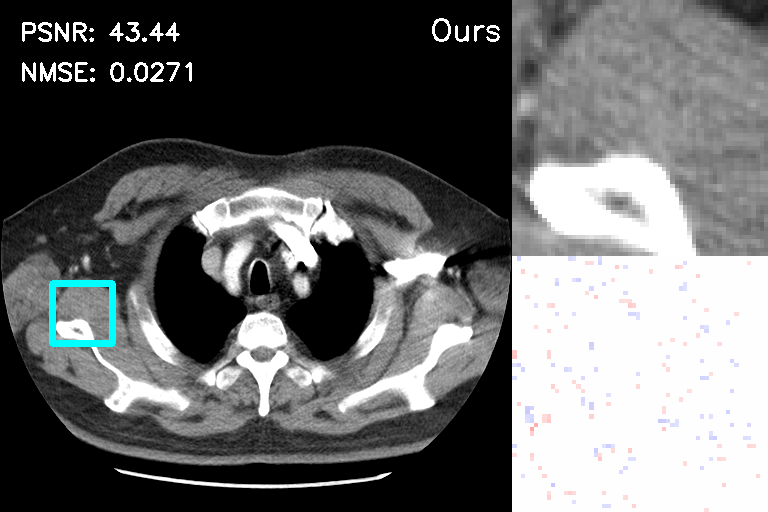} \\
			 \includegraphics[width=0.23\linewidth]{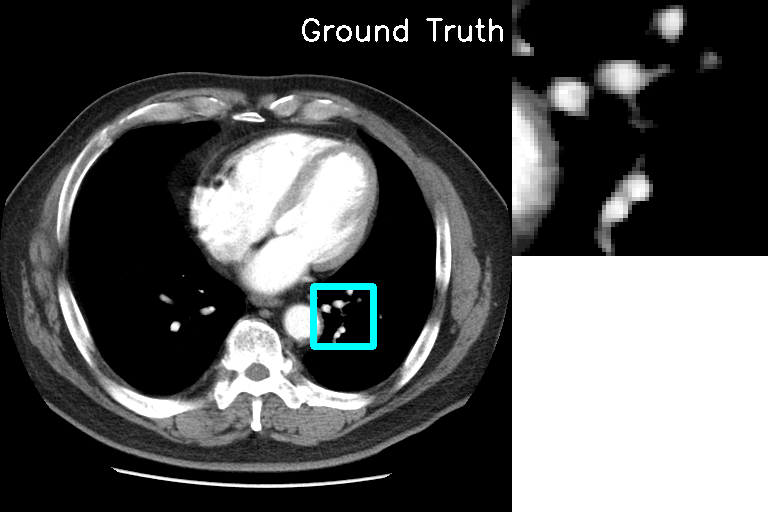} & \includegraphics[width=0.23\linewidth]{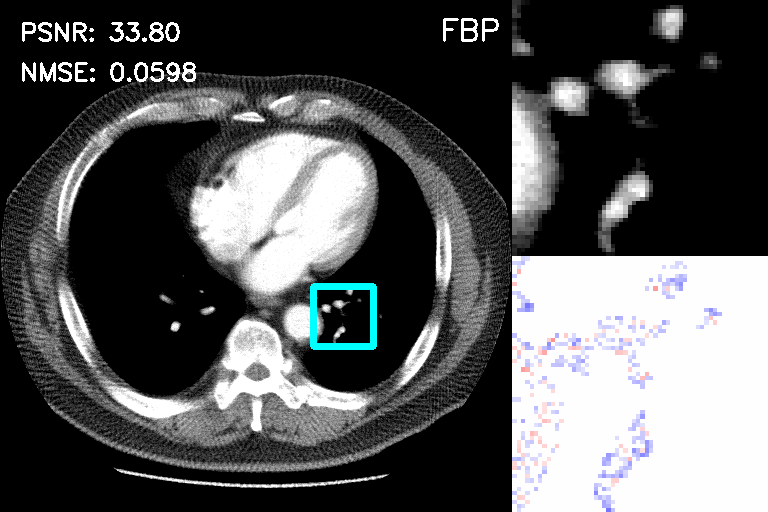} &  \includegraphics[width=0.23\linewidth]{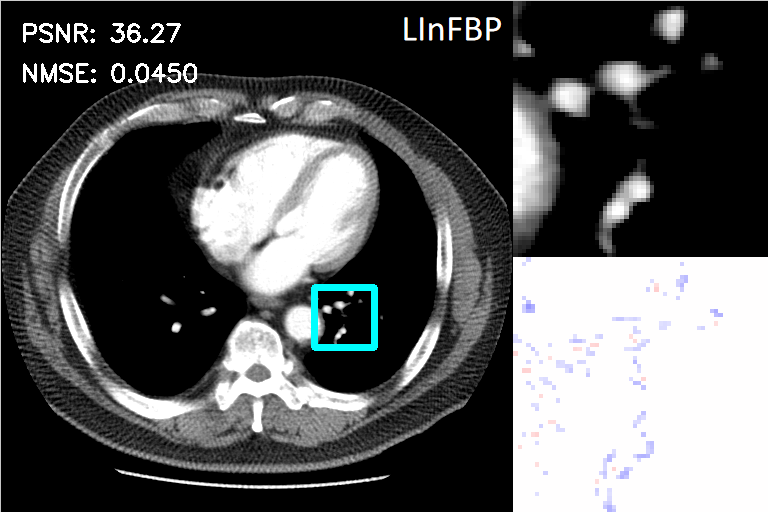} & \includegraphics[width=0.23\linewidth]{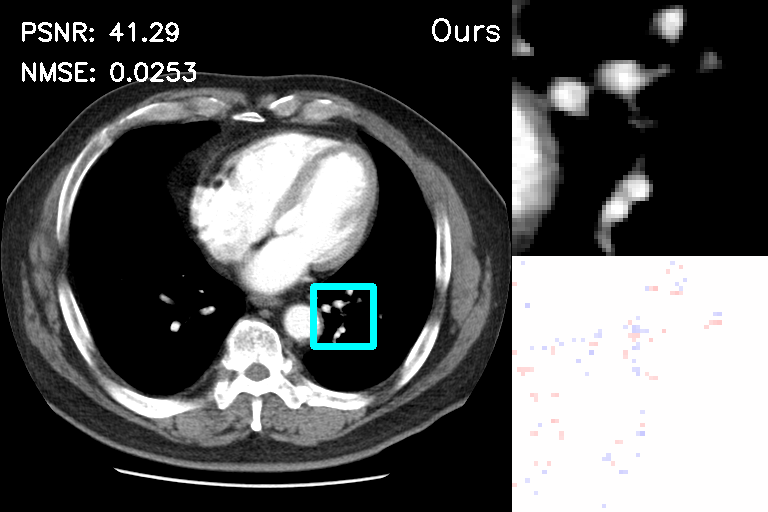} \\
			\includegraphics[width=0.23\linewidth]{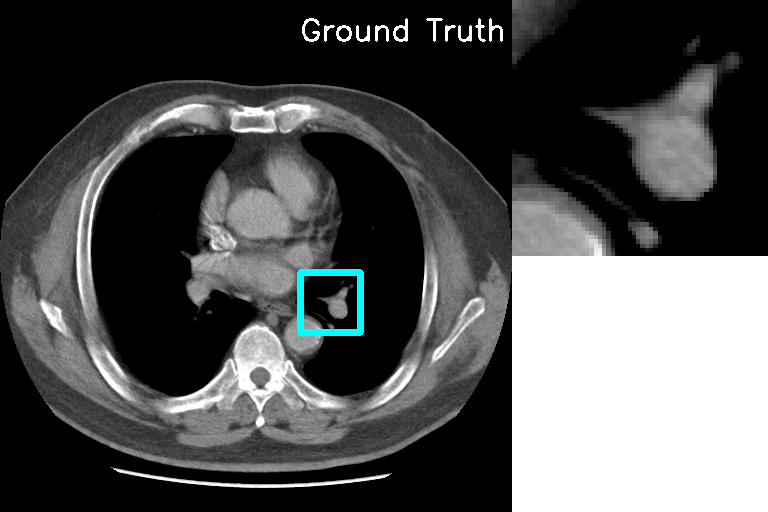}  & \includegraphics[width=0.23\linewidth]{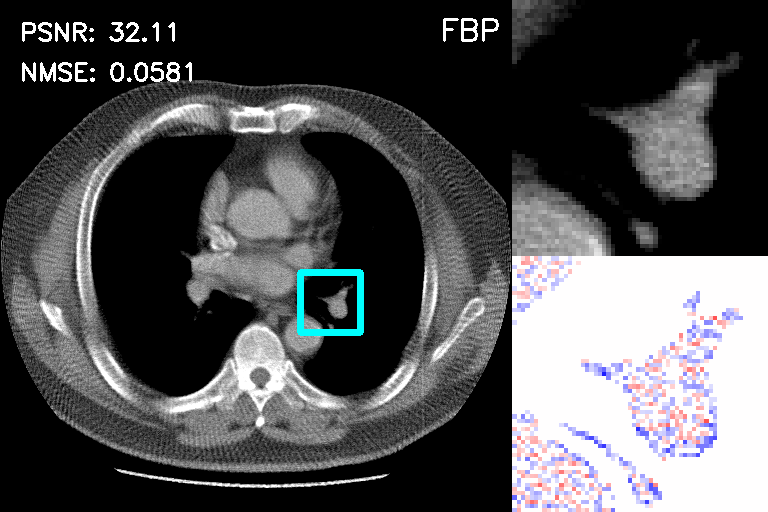}  & \includegraphics[width=0.23\linewidth]{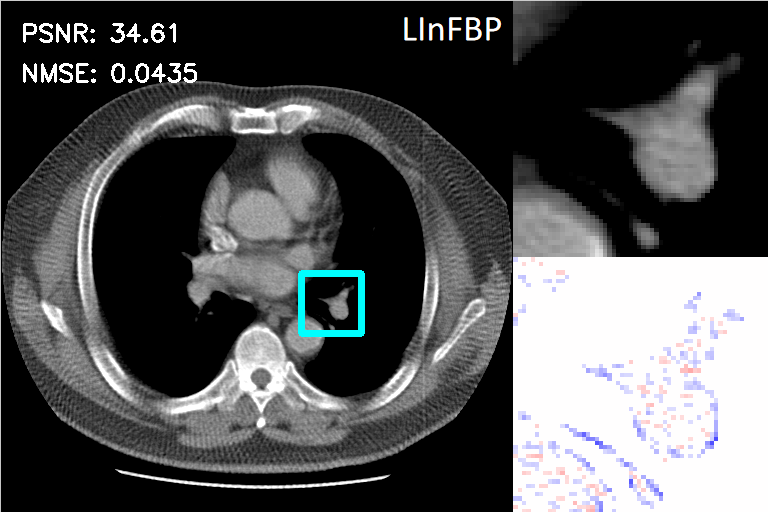}  & \includegraphics[width=0.23\linewidth]{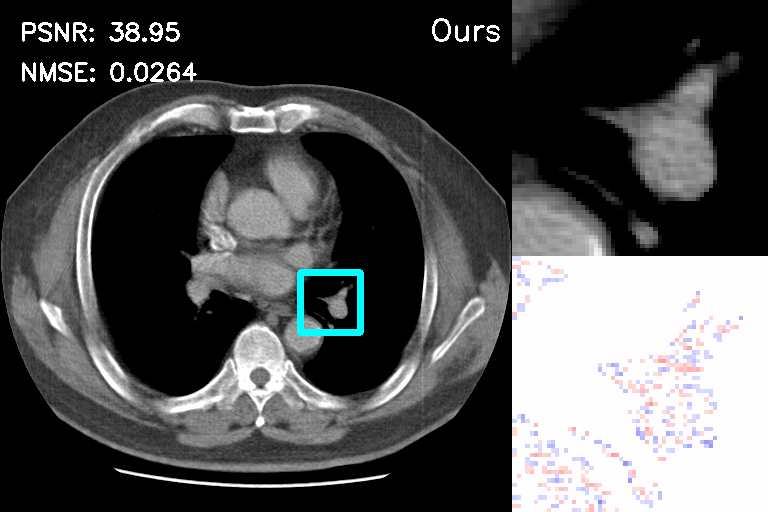} \\
			 \includegraphics[width=0.23\linewidth]{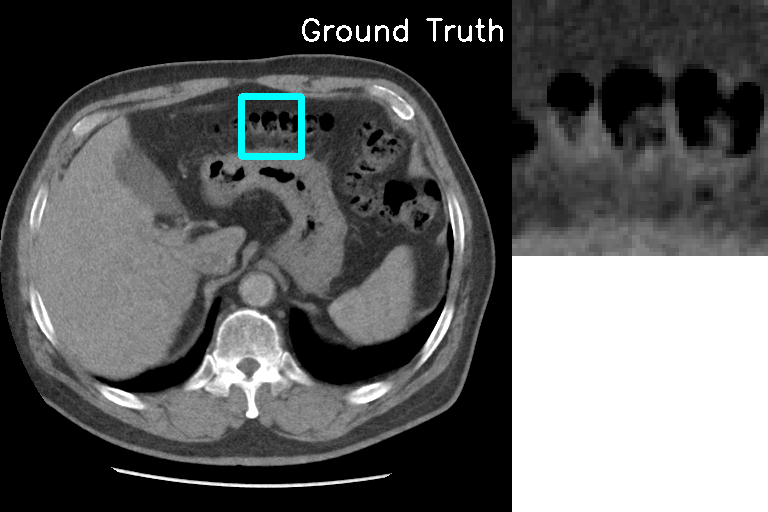} & \includegraphics[width=0.23\linewidth]{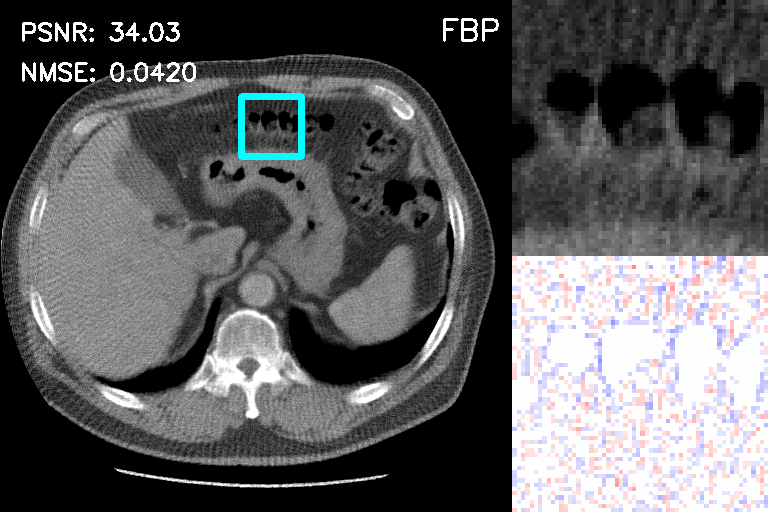} &  \includegraphics[width=0.23\linewidth]{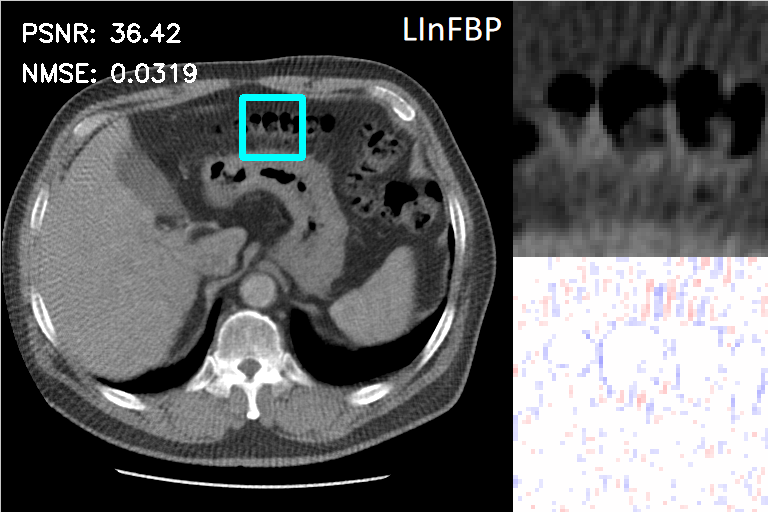} & \includegraphics[width=0.23\linewidth]{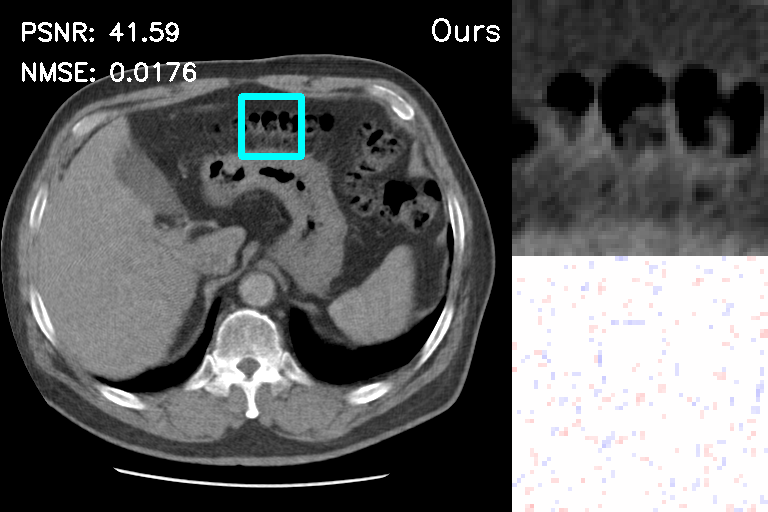} \\

		\end{tabular}
		\caption{Reconstruction performances under cross-domain cases. The first two rows show the reconstructions with 70 kev while the last two rows show those with 130 kev. Zoomed-in ROIs are indicated by the cyan boxes and the quantitative assessments are illustrated on the corresponding images. The display window is [-160,240] HU.}
		\label{fig:generalization}
	\end{center}
\end{figure}}

\def\arraystretch{1.1}
\renewcommand{\tabcolsep}{6 pt}{
\begin{table}
\caption{Quantitative measures of reconstructions with quarter-view under cross-domain cases.}
\label{tab:different}
\small
\begin{center}
\begin{tabular}{lccc}
\toprule[1pt]
70 kev & PSNR & NMSE & FSIM \\
\midrule
 FBP & 34.403$\pm$1.40 & 0.0704$\pm$0.013 & 0.9584$\pm$0.011 \\
 LInFBP & 36.497$\pm$1.46 & 0.0554$\pm$0.011 & 0.9665$\pm$0.010 \\
 \ourmodel{} & 43.738$\pm$1.50 & 0.0241$\pm$0.005 & 0.9965$\pm$0.001 \\
 \midrule
 \midrule
130 kev & PSNR & NMSE & FSIM \\
\midrule
 FBP & 33.263$\pm$2.09 & 0.0712$\pm$0.013 & 0.9510$\pm$0.017 \\
 LInFBP & 35.342$\pm$2.15 & 0.0524$\pm$0.011 & 0.9608$\pm$0.014 \\
 \ourmodel{} & 42.135$\pm$2.15 & 0.0240$\pm$0.005 & 0.9955$\pm$0.002 \\
\bottomrule[1pt]
\end{tabular}
\end{center}
\end{table}}

2) Simulation results: Fig.~\ref{fig:simulated} presents the reconstruction results of simulated phantoms with 270 views by models trained on the Mayo dataset. Our model demonstrates superior performance compared to LInFBP and traditional FBP, exhibiting fewer noise-induced artifacts and better reconstruction performance. Additionally, we provide the TTF and NPS curves for different methods at the white circle in the image. It is evident from the TTF curves that our model achieves better spatial resolution compared to LInFBP and traditional FBP methods. Regarding the NPS results, the noise level of our model is markedly lower than the other two methods. These findings reveal that the proposed model not only enhances spatial resolution but also reduces noise-induced artifacts, demonstrating its effective generalization capability.

\renewcommand{\tabcolsep}{2 pt}{
\begin{figure}[t!]
	\begin{center}
		\begin{tabular}{cccc}
			
	\includegraphics[width=0.23\linewidth]{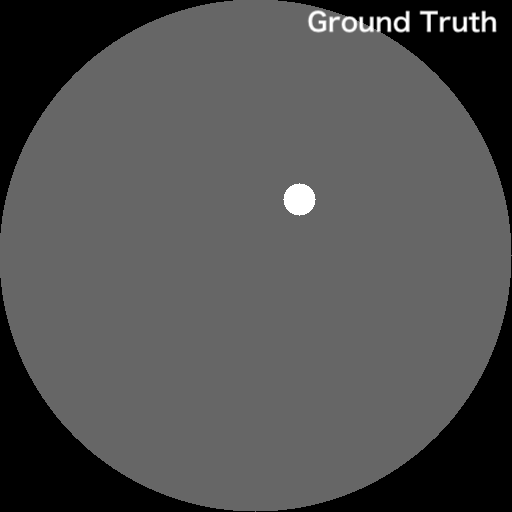}  & \includegraphics[width=0.23\linewidth]{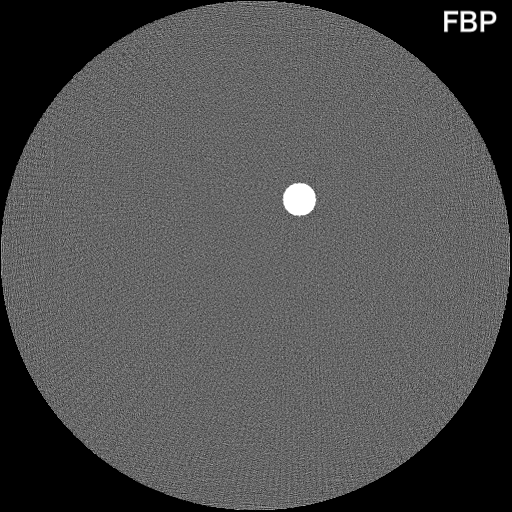}  & \includegraphics[width=0.23\linewidth]{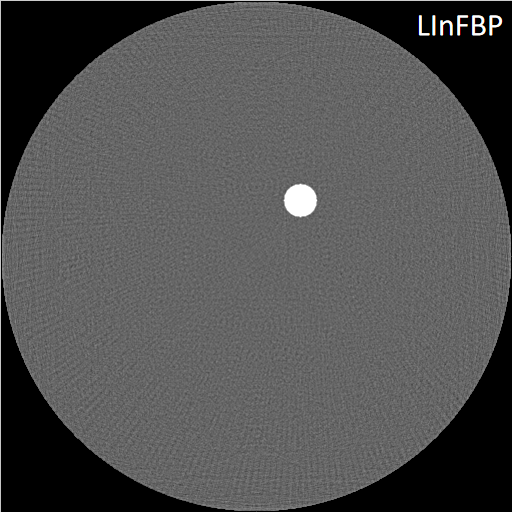}  & \includegraphics[width=0.23\linewidth]{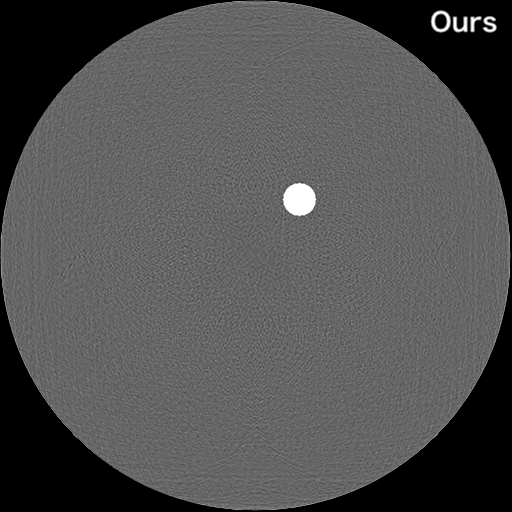} \\
			 \multicolumn{2}{c}{\includegraphics[width=0.43\linewidth]{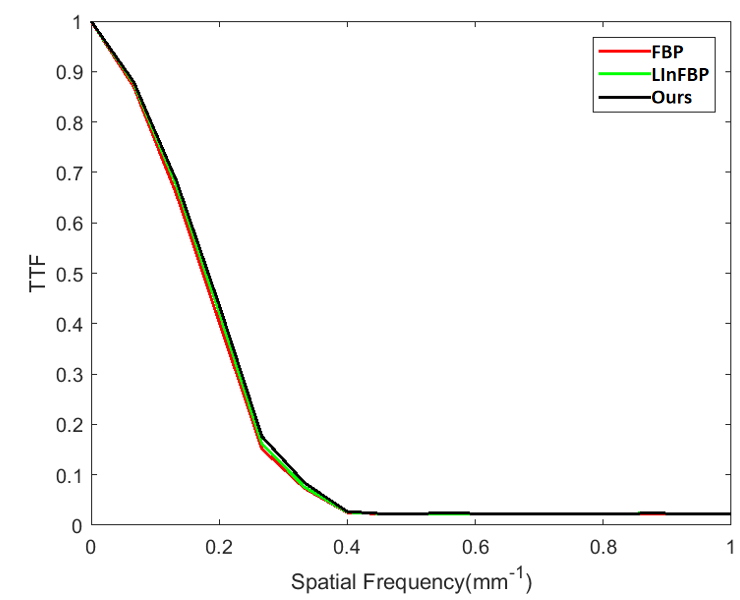}} & \multicolumn{2}{c}{\includegraphics[width=0.43\linewidth]{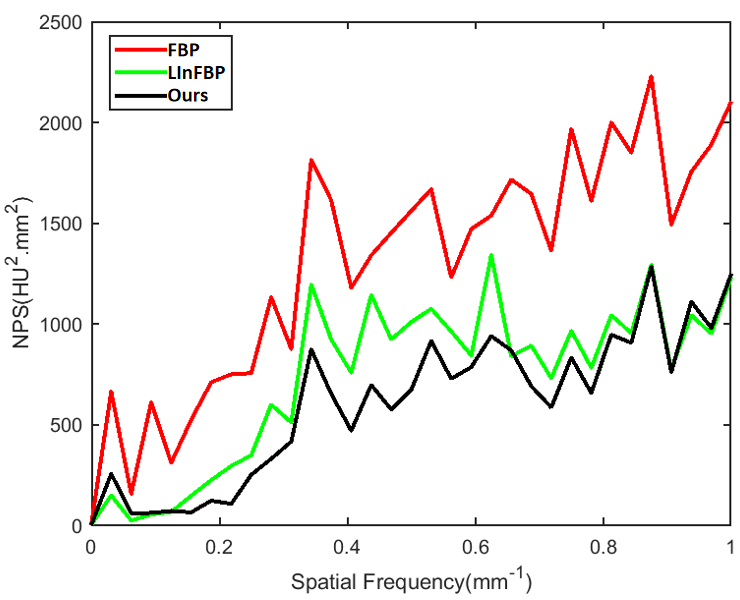}} \\
			\includegraphics[width=0.23\linewidth]{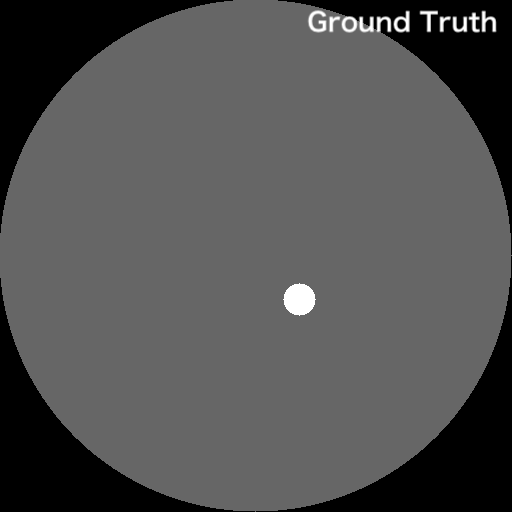}  & \includegraphics[width=0.23\linewidth]{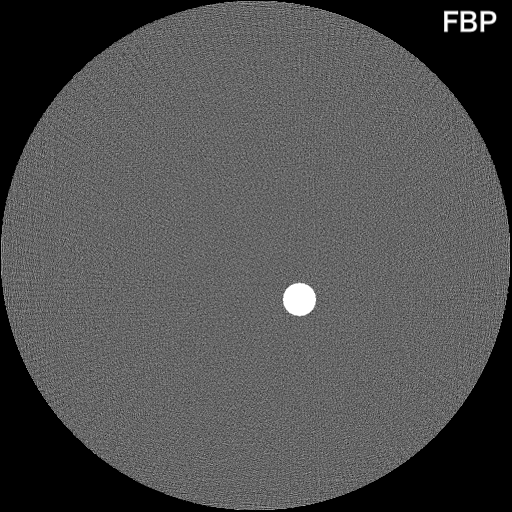}  & \includegraphics[width=0.23\linewidth]{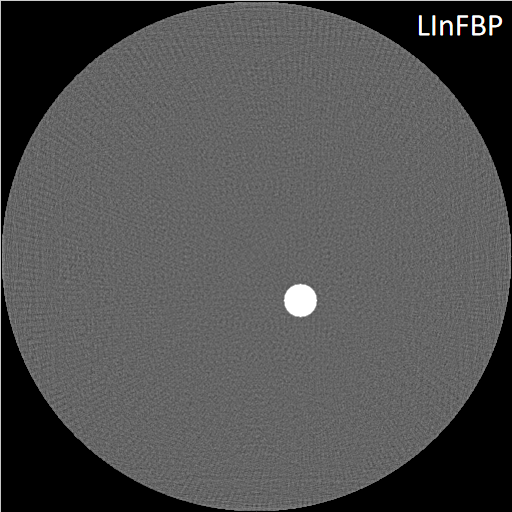}  & \includegraphics[width=0.23\linewidth]{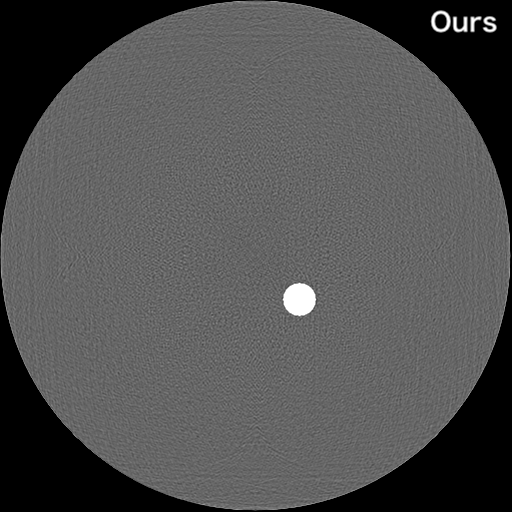} \\
			 \multicolumn{2}{c}{\includegraphics[width=0.43\linewidth]{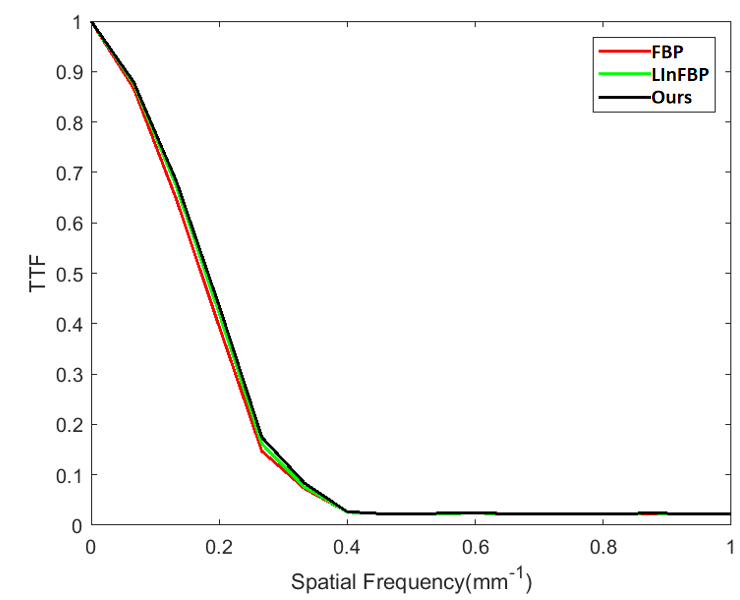}} & \multicolumn{2}{c}{\includegraphics[width=0.43\linewidth]{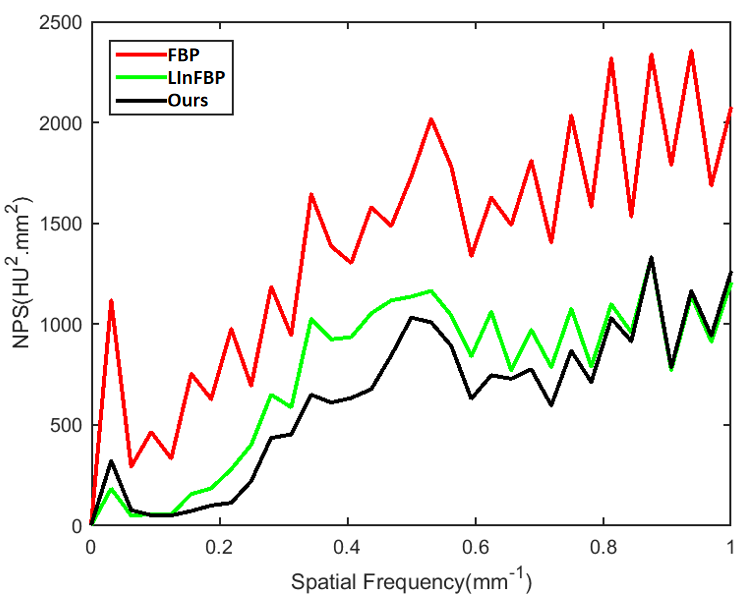}} \\

		\end{tabular}
		\caption{Reconstruction performances under simulated phantoms. The first and third rows show the ground truth and reconstructions of FBP, LInFBP and \ourmodel{} under 270 views. The second and fourth rows show the TTF and NPS curves located at the white circle.}
		\label{fig:simulated}
	\end{center}
\end{figure}}

\subsection{Running Cost Evaluation}\label{sec:costs}

Table~\ref{tab:costs} reports a comparison of model parameters, the floating point operations (FLOPs) and the corresponding memory cost computed on constructing one CT image under 100 views. Specifically, the deep learning based interpolation method~\cite{guo2023efficient} incurs a high memory cost because the number of views quadruples during its VVBP process. And it's worth noting that although \ourmodel{} incurs some additional computational costs compared to traditional FBP, and the recent LInFBP method, this increase in FLOPs is negligible compared to mainstream deep learning methods. This indicates that our method possesses good practicality and flexible plug-and-play capability.

\def\arraystretch{1.1}
\renewcommand{\tabcolsep}{2 pt}{
\begin{table}
\caption{Comparison of model parameters, GFLOPs and memory cost.}
\label{tab:costs}
\small
\begin{center}
\begin{tabular}{lccc}
\toprule[1pt]
 Method & Param (k) & GFLOPs (G) & Memory (GB) \\
\midrule
 FBP & 0 & 53 & 1001 \\
 LInFBP~\cite{lin2025continuous} & 0.83 & 407 & 2301 \\
 Deep Interp~\cite{guo2023efficient} & 1.47 & 426 & 4002 \\
 \ourmodel{} & 7.13 & 3980 & 3201 \\
\midrule
 iRadonMap + FBP & 826.4 & 346,131 & 1104 \\
 iRadonMap + LInFBP & 827.3 & 346,485 & 2304 \\
 iRadonMap + \ourmodel{} & 833.6 & 350,058 & 3204 \\
 DICDNet + FBP & 1268.7 & 690,051 & 1180 \\
 DICDNet + LInFBP & 1269.6 & 690,405 & 2380 \\
 DICDNet + \ourmodel{} & 1275.9 & 693,977 & 3207 \\
 REDCNN + FBP & 1848.9 & 1,034,788 & 7337 \\
 REDCNN + LInFBP & 1849.7 & 1,035,142 & 8537 \\
 REDCNN + \ourmodel{} & 1856.0 & 1,038,715 & 9037 \\
\bottomrule[1pt]
\end{tabular}
\end{center}
\end{table}}

\subsection{Performance on Downstream Segmentation Tasks}\label{sec:downstream}

\begin{figure}[t]
  \begin{center}
  \includegraphics[width = 0.48\textwidth]{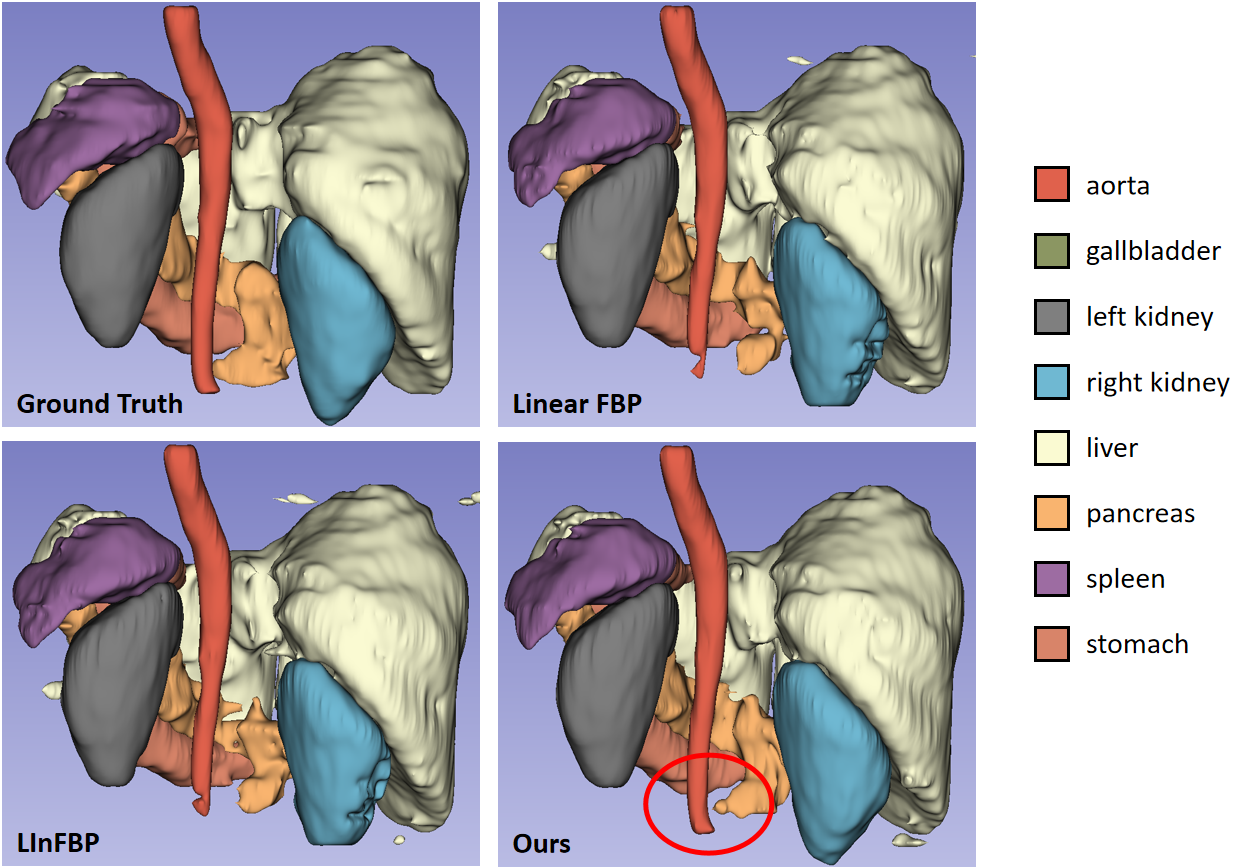}
   \caption{Downstream segmentation results of images reconstructed by different approaches.}
   \label{fig:seg}
   \end{center}
\end{figure}

To further evaluate the practical effectiveness of the reconstructed images, we examine their performance on a downstream medical image segmentation task. As illustrated in Figure~\ref{fig:seg}, we compare segmentation results based on images reconstructed by traditional FBP, LInFBP, and our proposed method under sparse-view conditions. For the segmentation network, we adopt TransUNet~\cite{chen2021transunet}, a widely used architecture and has shown strong performance in recent medical image segmentation benchmarks. Visual comparisons reveal that reconstructions from FBP and LInFBP suffer from noticeable artifacts, which negatively impact segmentation accuracy. In particular, TransUNet tends to under-segment certain organ regions, as indicated by the red circles in the figure. In contrast, our method produces reconstructions with fewer artifacts and better-preserved anatomical structures, leading to segmentation outputs that more closely align with the ground truth, which is consistent with the quantitative metrics shown in the top-right corner of each result. These results demonstrate the effectiveness of our approach in enhancing downstream medical tasks such as organ segmentation, and demonstrate its robustness and practical utility in real-world clinical imaging scenarios.

\section{Conclusion}\label{sec:conclusion}
In this paper, we propose a unified learnable continuous reconstruction framework that fundamentally rethinks the discretization of conventional FBP. a novel 2D continuous representation framework to address both interpolation and summation errors in sparse-view FBP-based CT reconstruction. By analyzing the structural differences in VVBP tensors between sparse and full views, we introduce a distance-aware rotation-equivariant module to guide the VVBP representation and ensure consistent improvement across views. Furthermore, we extend the traditional detector-based interpolation to a joint detector–distance space, enabling the construction of 2D continuous sinograms that reduce interpolation errors in both backprojection and summation stages. Extensive experiments demonstrate that our approach significantly improves reconstruction quality over conventional FBP and learning-based baselines under various sparse-view conditions. 

Starting from a theoretical analysis of backprojection-induced errors, we demonstrated that the reconstruction in FBP is inherently limited by discrete sampling in both the detector and angular domains.
To overcome this, we first introduced LInFBP, a learnable interpolation-based FBP that replaces fixed interpolation with a continuous, data-driven representation, effectively reducing discretization and interpolation errors.

Building upon this foundation, we further extended the concept to a 2D learnable continuous representation, which models both the detector and projection-distance dimensions simultaneously, enabling accurate and continuous approximation of the backprojection process.
To maintain geometric and rotational consistency across projection angles, we proposed a rotation-consistent convolutional neural network in the VVBP domain, ensuring coherent feature aggregation and preserving the theoretical correctness of the reconstruction geometry.
By integrating all components into an end-to-end differentiable model, we formulated the 2D-LInFBP, which can be seamlessly incorporated into existing CT reconstruction pipelines in a plug-and-play manner.

Extensive experiments demonstrate that the proposed framework achieves significant improvements in reconstruction accuracy, especially in sparse-view and low-dose scenarios, while maintaining interpretability and physical consistency with traditional analytical models.
In the future, we plan to extend this learnable continuous framework to 3D cone-beam geometries and explore its integration with model-based iterative reconstruction and implicit neural representations for further generalization and efficiency.

\ifCLASSOPTIONcompsoc
\section*{Acknowledgments}
\else
  \section*{Acknowledgment}
\fi

This work is funded by the National Natural Science Foundation of China (62076195, 62206271, 62376070, 12226004 and 61721002), the Fundamental Research Funds for the Central Universities (AUGA5710011522), the Guangdong Basic and Applied Basic Research Foundation (2020B1515130004), and the Shenzhen Key Technical Projects under Grant (JSGG20220831105801004, CJGJZD2022051714160501, and JCYJ20220818101406014).
\ifCLASSOPTIONcaptionsoff
  \newpage
\fi

\bibliographystyle{IEEEtran}
\bibliography{bib}

\end{document}